\pdfoutput=1
\documentclass{article}
\usepackage{iclr2027_conference,times}  %

\usepackage{amsmath,amsfonts,bm}

\def\eqref#1{equation~\ref{#1}}

\def\1{\bm{1}}

\DeclareMathAlphabet{\mathsfit}{\encodingdefault}{\sfdefault}{m}{sl}
\SetMathAlphabet{\mathsfit}{bold}{\encodingdefault}{\sfdefault}{bx}{n}

\usepackage[utf8]{inputenc}
\usepackage[T1]{fontenc}
\usepackage{booktabs,graphicx,amsmath,amssymb,amsthm,mathtools,xcolor,url}
\usepackage{multirow}
\usepackage{array}     %
\usepackage{colortbl}
\definecolor{unprunedbg}{HTML}{EDEEF0}
\definecolor{oursbg}{HTML}{E3EFDA}
\newif\ifunprunedrow
\newif\ifoursrow
\newcommand{\unprunedstyle}{\ifunprunedrow\cellcolor{unprunedbg}\fi\ifoursrow\cellcolor{oursbg}\fi}
\newcolumntype{L}{>{\unprunedstyle}l}\newcolumntype{R}{>{\unprunedstyle}r}\newcolumntype{C}{>{\unprunedstyle}c}
\usepackage{placeins}   %
\usepackage{fancyvrb}  %
\usepackage{enumitem}   %
\usepackage{hyperref}
\hypersetup{hidelinks}

\newcommand{\dlz}{d_0}%

\newtheorem{proposition}{Proposition}
\newtheorem{corollary}{Corollary}
\newtheorem{observation}{Observation}

\newcounter{algobox}

\newcommand{\std}[1]{\,\raisebox{-0.45ex}{\fontsize{4.5}{5}\selectfont\textpm#1}}  %
\definecolor{rbblue}{HTML}{1A4FC4}
\newcommand{\rbtext}[1]{{#1}}

\title{In-Context Learning as a Rehearsal of \\Recovery for Depth Pruning}
\author{Geewook Kim \\
NAVER CLOUD AI \\
\texttt{gwkim.rsrch@gmail.com} \\
\And
Sangdoo Yun \\
NAVER AI Lab \\
\texttt{oodgnas@gmail.com}
}

\iclrfinalcopy

\begin{document}
\maketitle
\suppressfloats[t]

\begin{abstract}
Depth pruning removes whole transformer blocks and then repairs the model.
Existing criteria choose the blocks by the damage a removal does before repair.
But they cannot tell which of two equally damaging removals repair will undo,
because that depends on whether the remaining layers can still learn.
Repairing and testing every candidate is out of reach (removing $9$ of $36$ layers alone leaves $94$ million sets), so practice falls back on heuristics such as dropping a contiguous block of late layers.
We instead find a better set with a few forward passes, drawing on the view that in-context learning is an implicit weight update.
We therefore score a removal by how much it hurts the model's in-context learning ability.
Over 1.6K prune-and-repair runs on five language models, we find that this probe helps predict post-repair quality better than present-damage scores alone, and more so with demonstrations than without, as our view expects.
The same runs show why the choice matters.
At a fixed budget, the set of removed layers changes post-repair quality far more
than the choice among published criteria, and no single position is safe
on every backbone.
At $25\%$ removal our method has the best five-model average under both repair objectives, even ahead of a baseline that briefly fine-tunes every candidate, for a few percent of pipeline cost.
We also extend the study to vision--language models, where most prior depth pruning cuts only the language tower.
We find that how the budget is split between the two towers decides which capabilities survive repair.
\end{abstract}

\section{Introduction}
\label{sec:intro}

\begin{figure}[t]\centering
\includegraphics[width=\linewidth]{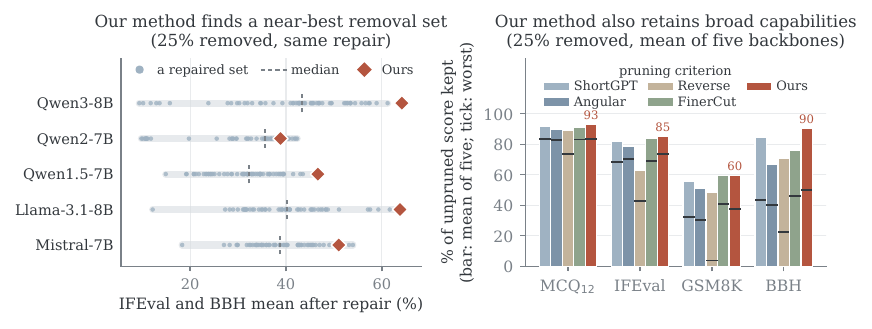}
\caption{\textbf{Which layers go matters more than which published criterion
picks them, and our probe finds sets that repair well.} All runs remove
$25\%$ of the layers and use the same repair.
\textbf{Left}: post-repair quality of the $52$--$65$ contiguous-block and random
sets repaired per backbone (one run each), and of our selection (diamond, mean
of three seeds). \textbf{Right}: share of the unpruned score kept after repair,
five-backbone mean (bars) and worst backbone (ticks). Our method has the best
mean on every axis. More details are in Appendix~\ref{app:ceiling} and
Table~\ref{tab:main}.}
\label{fig:teaser}
\end{figure}

Large language models are increasingly expected to run on phones, robots and
other edge devices, where memory and latency are fixed by hardware chosen long
before the model. A trained model must then be shrunk to fit. Depth pruning
(or layer pruning), which removes whole transformer blocks, is the simplest way
to do so in practice. It needs no architectural change, it reduces compute and
memory together \citep{lu2024reassessing}, and unlike unstructured sparsity or
width pruning it speeds up generation on standard kernels \citep{song2024sleb,
kim2024shortened}.

The pruned model is then repaired by fine-tuning \citep{kim2024shortened,
gromov2024unreasonable, lu2024reassessing}, and the repaired model is the one deployed. Yet almost every criterion for choosing the blocks scores the damage
to the \emph{unrepaired} model. We instead ask whether repair will be able to
undo a removal. A line of work interprets in-context learning as an
implicit weight update, in which demonstrations in the prompt change a model's
predictions as gradient steps on them would \citep{vonoswald2023transformers,
dai2023why, akyurek2023what}. If so, a pruned model that can still learn a new
rule from its prompt should be easy to repair. Testing this takes a few forward
passes, about 3\% of a prune-and-repair run (Appendix~\ref{app:protocol}).

\citet{lu2024reassessing} argue that nothing needs to be measured, since, after
fine-tuning, removing the last layers beats elaborate criteria. Across more
than 1.6K prune-and-repair runs on five backbones, however, we find no fixed
position that is safe on every model. The safe block lies deep on four backbones
and shallow on the fifth (\S\ref{sec:landscape}), and with budget, repair and
backbone fixed, post-repair quality varies far more across removal sets than
across criteria (Figure~\ref{fig:teaser}). Which layers to remove must therefore
be measured. Repairing every candidate, as DarwinLM
\citep{tang2025darwinlm} does for width pruning, costs
a training run each, and depth pruning has combinatorially many candidates.

\textbf{Our proposal.} We treat in-context learning as a rehearsal of the
repair (Figure~\ref{fig:pipeline}). A removal that breaks learning from the
prompt should be hard to repair, and scores computed without demonstrations
cannot see this difference (\S\ref{sec:theory}). Our probe therefore measures
learnability, as a stand-in for recoverability, with in-context tasks
that cannot be answered without their demonstrations. While the model reads the
demonstrations, the probe compares its next-token distributions with and
without a layer, by Jensen--Shannon divergence. It needs only forward
passes, yet it raises the five-backbone average by about 2 points over the
strongest baseline under either repair objective (\S\ref{sec:results}).

\paragraph{Contributions.}
\begin{itemize}[leftmargin=1.2em,itemsep=2pt,topsep=2pt]
\item \textbf{Finding: a pruned model that can still learn from its prompt
recovers better after repair.} Over 1.6K prune-and-repair runs on nearly 800
removal sets of five language models, the probe score of the removed layers
predicts post-repair quality better than every present-damage score we
measured, and better with demonstrations than without (\S\ref{sec:damage}).
\item \textbf{Method: a layer selector that needs no training, only forward
passes.} Any present-damage score can propose candidates (block influence by
default), and our probe chooses among them (\S\ref{sec:method}).
At $25\%$ removal it has the best five-backbone average under both repair
objectives, ahead of our depth port of DarwinLM, which briefly fine-tunes every
candidate (\S\ref{sec:results}). We plan to open-source our code (Reproducibility
statement).
\item \textbf{Extension: pruning the vision encoder and the language model
together.} Most prior depth pruning of vision--language models removes only
language-model layers \citep{ma2025shortlvlm}. When the selection can take layers
from both, the split of the budget decides which capabilities survive repair.
Removing only language-model layers loses most of the grounding. Our probe sets
the split from the measurement and keeps the best grounding at both sizes
(\S\ref{sec:vlm}).
\end{itemize}

\section{Related work}
\label{sec:related}

\paragraph{Pruning criteria and recovery.}
Pruning removes weights \citep{frantar2023sparsegpt, sun2024wanda}, structures
\citep{michel2019sixteen, ma2023llmpruner, ashkboos2024slicegpt, xia2024sheared,
muralidharan2024compact}, sub-blocks \citep{zhong2024blockpruner} or whole
blocks \citep{sajjad2023effect, fan2020layerdrop, siddiqui2024deeper}, and
merging or replacing blocks changes the architecture instead
(\citealp{yang2024laco, chen2025streamlining}; Appendix~\ref{app:related}).
\rbtext{Sheared LLaMA, Minitron and Flextron \citep{xia2024sheared,
muralidharan2024compact, sreenivas2024minitron, cai2024flextron} combine pruning
with distillation or continued pre-training on billions of tokens.
\citet{sreenivas2024minitron} also find that removing whole blocks speeds up
generation more than pruning width, and our own timing agrees (Appendix~\ref{app:related}).}
The criteria of Table~\ref{tab:positioning} differ in their statistic, but all
measure damage to the unrepaired model. This is a weak guide. A model can look
intact while specific capabilities are gone \citep{jaiswal2024compressing},
and across tens of thousands of retrained vision networks the loss before
retraining barely predicts accuracy after it \citep{feng2024oracle}.
\citet{lu2024reassessing} skip the measurement instead: after fine-tuning,
removing the deepest layers beats elaborate criteria. Their rule fixes the
position, whereas ours measures it, since the safe position moves with the
backbone (\S\ref{sec:landscape}). Two works estimate recovery by optimising
each candidate. PRACTISE \citep{wang2023practise} fits adaptors around a
dropped CNN block and calls the remaining error its \emph{recoverability}, and
DarwinLM \citep{tang2025darwinlm} briefly fine-tunes each width-pruned
candidate. We ask their question with forward passes, and a depth port of
DarwinLM is a baseline (Appendix~\ref{app:ta}). All these criteria assume one
stack of identical blocks, which \S\ref{sec:vlm} drops.

\begin{table}[t]\centering\small\setlength{\tabcolsep}{3.5pt}
\begin{tabular}{@{}l l l l@{}}
\toprule
Criterion & Predicts & Training & Score \\
\midrule
ShortGPT \citep{men2025shortgpt}         & damage before repair & none          & $1-\cos\bigl(h_{u-1},h_u\bigr)$ \\
Angular \citep{gromov2024unreasonable}   & damage before repair & none          & $\arccos\langle \hat h_{u-1},\hat h_{u+T-1}\rangle$ \\
SLEB \citep{song2024sleb}                & damage before repair & none          & $\mathrm{PPL}(f_{-S})$, re-scored \\
Shortened LLaMA \citep{kim2024shortened} & damage before repair & none          & Taylor saliency or PPL \\
FinerCut \citep{zhang2024finercut}       & damage before repair & none          & $\mathrm{JS}\bigl(p_{f}\,\|\,p_{f_{-S}}\bigr)$, re-scored \\
Reassessing \citep{lu2024reassessing}    & ---                  & none          & none: the last $T$ layers \\
DarwinLM \citep{tang2025darwinlm}        & recovery             & per candidate & KL after a short fine-tune \\
\midrule
\textbf{Ours} (Eq.~\ref{eq:probe})         & recovery             & none          & $d_k$: JS with demonstrations \\
\bottomrule
\end{tabular}
\caption{\textbf{What each pruning criterion predicts.} \emph{Predicts}: what the score stands in for. \emph{Training}: what is trained to choose the layers. \emph{Score}: $T$ is the number of layers to remove, $h_u$ the hidden state after layer $u$ and $\hat h_u$ its unit-norm version. Damage scores are computed without demonstrations, so they cannot order candidates by what repair restores (Observation~\ref{cor:blind} in Appendix~\ref{app:theory}; \S\ref{sec:damage}). DarwinLM trains every candidate. Our probe predicts recovery from in-context learning, without training.}
\label{tab:positioning}
\end{table}

\paragraph{\rbtext{Zero-cost proxies.}}
\rbtext{Zero-cost proxies estimate how well a network will do after training from
a single cheap pass, using activation patterns \citep{mellor2021naswot}, gradient saliency
\citep{lee2019snip}, searched formulas \citep{dong2024lpzero, dong2024prunerzero}
or gradient traces \citep{malettira2026tracenas}. None of them uses
demonstrations. On the removal sets of \S\ref{sec:damage}, our probe predicts
repaired quality better than these proxies, both on average and on the worst
backbone (Appendix~\ref{app:zcproxy}).}

\paragraph{In-context learning as implicit optimisation.}
In-context learning \citep{brown2020language} has been interpreted as implicit
Bayesian inference \citep{xie2022explanation} and as implicit gradient descent,
which is exact for linear attention \citep{vonoswald2023transformers} and
argued for softmax transformers and pretrained LMs \citep{akyurek2023what,
dai2023why}. Parts of the mechanism have been located, from induction heads to
task and function vectors \citep{olsson2022induction, hendel2023task,
todd2024function}. How far the gradient-descent view holds is debated
\citep{shen2023pretrained, deutch2024incontext}, as is whether models learn new
rules in context or recall old ones \citep{min2022rethinking, wei2023larger,
wei2023symbol, wu2024reasoning}. Our probe's rules are new or counterfactual,
so they cannot be recalled, only learned in context.

\section{Method}

\subsection{ICL for depth-pruning layer selection}
\label{sec:theory}

\paragraph{Preliminary.}
A pruned model is usually repaired by fine-tuning, i.e., gradient descent on its
remaining weights \citep{kim2024shortened, gromov2024unreasonable}. A
line of work interprets in-context learning (ICL) as implicit optimisation \citep{vonoswald2023transformers, akyurek2023what, dai2023why}. Let $f(x \mid D;\, W)$ denote the output of a model with weights $W$
on an input $x$ whose prompt contains demonstrations $D$. The view states
that
\begin{equation}\label{eq:decomp}
  f(x \mid D;\, W) \;=\; f\bigl(x \mid \varnothing;\, W + \Delta W(D)\bigr),
\end{equation}
where $\varnothing$ denotes a prompt without demonstrations and $\Delta W(D)$ is
the update induced by $D$, with $\Delta W(\varnothing)=0$. For linear
attention it holds exactly, since one head can implement one step of gradient
descent on the in-context least-squares loss
(\citealp{vonoswald2023transformers}; Proposition~\ref{prop:icl-gd}). For large
language models it remains a debated hypothesis \citep{dai2023why,
shen2023pretrained, deutch2024incontext}. Section~\ref{sec:damage}
tests its prediction that the signal needs demonstrations
(Appendix~\ref{app:theory}).

\paragraph{Our method.}
Let $f_{-S}$ denote the original model $f$ with the layer set $S$ removed, before
any repair. Eq.~\ref{eq:decomp} suggests viewing in-context learning as a
rehearsal of repair\rbtext{, which we use as a metaphor}. \rbtext{We treat this view as a hypothesis.
It predicts that a probe with demonstrations carries information about recovery
that present-damage scores lack, which we test in \S\ref{sec:damage}.} If the layers that turn demonstrations into $\Delta W(D)$
are also those that a few gradient steps rely on, a pruned model that still
learns from its prompt should be easy to repair, and a removal that breaks this
learning should be hard to undo. Existing criteria differ in their statistic, from the perplexity used by SLEB
\citep{song2024sleb} and the output divergence of FinerCut
\citep{zhang2024finercut} to the hidden-state similarity of ShortGPT
\citep{men2025shortgpt} and angular distance \citep{gromov2024unreasonable}.
All of them, however, measure it on prompts without demonstrations, such as
plain text or questions asked without examples
(Appendix~\ref{app:baseline-sanity}). Their scores therefore depend only on
$f_{-S}(\cdot \mid \varnothing;\, W)$, where the implicit update vanishes. Two
layer sets whose removal changes the model identically on such prompts receive
the same score, however differently the two pruned models learn in context
(Observation~\ref{cor:blind}).

We instead measure the Jensen--Shannon (JS) divergence between the two models
with demonstrations in the prompt. Let $D_k$ be a prompt
with $k$ demonstrations of a task followed by a query, and $y$ its correct
answer. We feed both models the same prompt and answer prefix, and
write $p_f$ and $p_{f_{-S}}$ for their next-token distributions at each token
of $y$. We define
\begin{equation}\label{eq:probe}
  d_k(S)\;=\;\mathbb{E}\,
  \mathrm{JS}\bigl(p_{f}(\cdot\mid D_k)\;\big\|\;p_{f_{-S}}(\cdot\mid D_k)\bigr),
\end{equation}
where the expectation is over answer tokens and probe items. With $k=0$ and ordinary instructions, $d_0$ is the output divergence of FinerCut
\citep{zhang2024finercut} computed on our prompts, and it ranks the layers for
our FinerCut baseline (\S\ref{sec:setup}). It captures only damage to what the
model does without demonstrations. With $k>0$ we use tasks the unpruned model cannot solve without the demonstrations
(Table~\ref{tab:probegate}), so its answer must come from learning in context. Then $d_k$ measures how much a removal damages
that learning (Corollary~\ref{cor:probe}). We call $d_k$ the
\emph{ICL probe}. A small $d_k(S)$ means that $f_{-S}$ still learns the task
from its demonstrations, so $S$ is a good candidate for removal.

\subsection{Implementation}
\label{sec:method}

\begin{figure}[t]\centering
\begin{minipage}[b]{0.62\linewidth}\centering
\includegraphics[width=\linewidth]{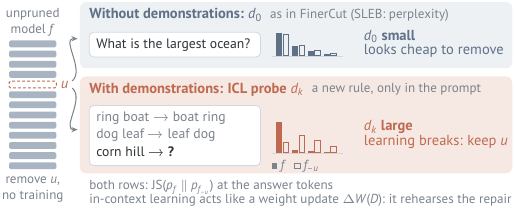}
\end{minipage}\hfill
\begin{minipage}[b]{0.355\linewidth}\scriptsize\renewcommand{\arraystretch}{1.0}%
\refstepcounter{algobox}\label{alg:rule}%
\hrule height .8pt\vspace{2pt}
\noindent\textbf{Algorithm~\thealgobox}\ \ ICL-probe layer selection\par
\vspace{2pt}\hrule height .4pt\vspace{2pt}
\noindent\begin{tabular}{@{}r@{\ }l@{}}
   & \textbf{Input:} model $f$, budget $T$, probe items \\
1: & $c(u) \leftarrow$ present damage of every $u$ \\
   & \quad default: $\mathrm{BI}(u) = 1-\cos(h_{u-1},h_u)$ \\
2: & $\mathcal{P} \leftarrow$ the $2T$ layers of smallest $c$ \\
3: & $\ell(u) \leftarrow d_k(\{u\})$ for $u \in \mathcal{P}$ \hfill (Eq.~\ref{eq:probe}) \\
4: & $S^\star \leftarrow$ the $T$ layers of $\mathcal{P}$ of smallest $\ell$ \\
5: & remove $S^\star$; repair once; \textbf{return} \\
\end{tabular}\par
\vspace{2pt}\hrule height .4pt\vspace{2pt}
\noindent{\fontsize{6}{7}\selectfont Two towers (\S\ref{sec:vlm}): $\mathcal{P}$ takes $T$ layers from each tower, and lines 1--4 run once per removed layer, taking one layer each time, with no repair in between. Settings: Appendix~\ref{app:protocol}.}
\end{minipage}
\caption{\textbf{Our method.} \emph{Left}: a layer $u$ is removed from the
model $f$, and $f$ and $f_{-u}$ are compared by the JS divergence of their next-token distributions at the answer. Without demonstrations ($d_0$, FinerCut's statistic) it can look cheap. With demonstrations of a new rule, the ICL probe $d_k$ (Eq.~\ref{eq:probe}) asks whether the rest of the model can still learn it. \emph{Right}: our implementation
(\S\ref{sec:method}).}
\label{fig:pipeline}
\end{figure}

\paragraph{Candidates, then probe.}
A removal should keep what the model already does, and it should leave the
remaining layers able to learn in context. Present-damage criteria such as
block influence measure the first, and our probe measures the second. We
therefore combine them in two steps (Algorithm~\ref{alg:rule}). To remove $T$
layers, a present-damage score $c$ first proposes the $2T$ layers with the
smallest $c$. Each candidate $u$ is then scored by its probe damage $\ell(u) = d_k(\{u\})$
on the unpruned model, and the $T$ with the smallest damage are removed
together and repaired once:
\begin{equation}\label{eq:rule}
  \mathcal{P} = \mathcal{L}_{2T}(c),
  \qquad
  S^\star = \mathcal{L}_T\bigl(\ell \,\big|\, \mathcal{P}\bigr),
\end{equation}
where $\mathcal{L}_m(g\mid A)$ denotes the $m$ elements of $A$ with the smallest $g$
(all layers when $A$ is omitted), so $S^\star$ minimises $\sum_{u\in S}\ell(u)$
over the $T$-subsets of $\mathcal{P}$ (Appendix~\ref{app:sumjoint} probes whole
sets instead). \rbtext{The pool also blocks output-side damage that the probe cannot see.} The pool width $2T$ is the method's only hyper-parameter. It only has to leave the
probe a choice, so we set it once, to twice the budget, and did not tune it. Our default $c$ is block influence
\citep{men2025shortgpt}, computed as in its paper
(Appendix~\ref{app:baseline-sanity}). Ranking by this default alone is
ShortGPT, which is thus our ablation (Table~\ref{tab:ablate}).
With candidates from angular distance or $d_0$, or with no candidate step,
results stay within a few points of this default
(Appendix~\ref{app:pool}).

\begin{figure}[t]\centering
\includegraphics[width=0.95\linewidth]{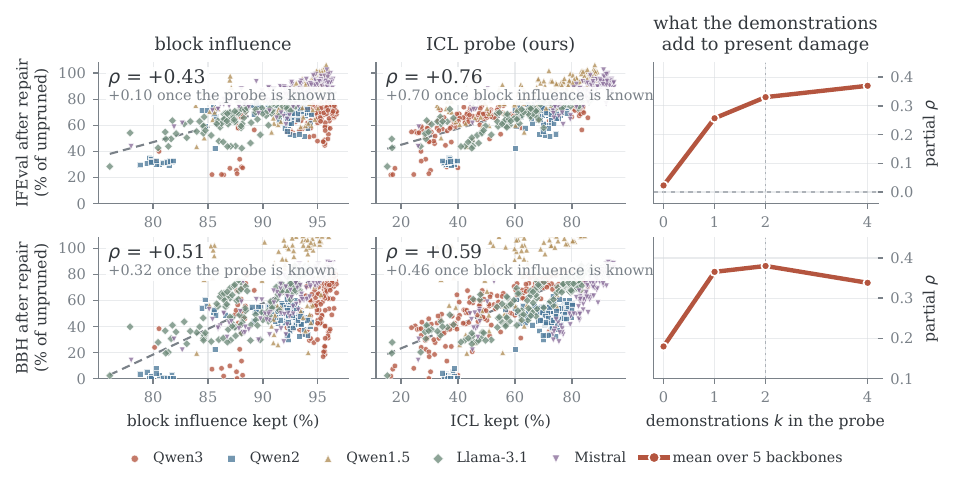}
\caption{\textbf{Learnability predicts recovery better than present damage.}
All $797$ repaired sets at $25\%$.
\emph{Left, middle}: the mean BI of the removed layers and their summed probe score $S$ (Eq.~\ref{eq:rule}), before repair, as the share kept ($100(1-\text{mean BI})$, $100\,e^{-S}$).
\emph{Right}: once BI is known, the probe's correlation with recovery
rises when demonstrations are added ($k>0$; contiguous and random sets,
five-backbone mean; dotted: our $k{=}2$). More in Appendices~\ref{app:ksweep}
and~\ref{app:mapbbh}.}
\label{fig:damage}
\end{figure}

\begin{figure}[t]\centering
\includegraphics[width=\linewidth]{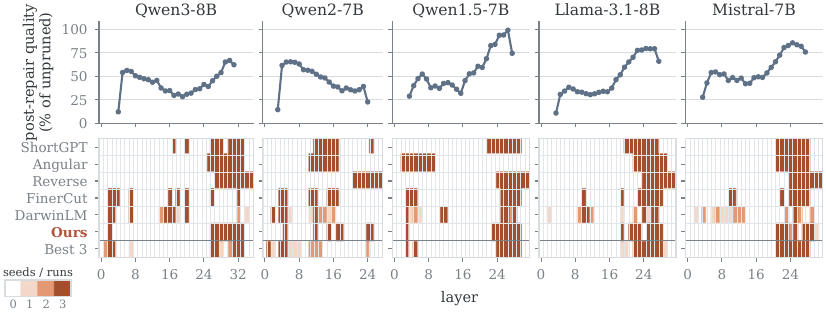}
\caption{\textbf{Ours removes layers that repair well.} \emph{Top}: we remove
and repair every contiguous block of $25\%$ of the layers, one point per block
at its middle layer, scored by the post-repair mean of IFEval, GSM8K and BBH.
\textbf{The best location differs by backbone.} \emph{Bottom}: layers each criterion
removed (colour: seeds, of three). The last row shows the 3 best on that mean of over 1K runs repaired once at $25\%$ ($191$--$211$ per backbone).}
\label{fig:landmap}\label{fig:landscape}\label{fig:heatall}
\end{figure}

\paragraph{Probe tasks and cost.}
For language models we use seven task families with new or counterfactual
rules, such as swapping a word pair (Figure~\ref{fig:pipeline}). A family is
admitted only if the unpruned model is near chance on it without demonstrations
and solves it with them. We draw $320$ items with one or two demonstrations
(Appendix~\ref{app:probe}). Replacing them with six generative
tasks of the public ICLEval benchmark \citep{chen2024icleval} gives nearly the
same five-backbone mean (Table~\ref{tab:probeswap}). For
vision--language models we use TrueMICL \citep{chen2025truemicl}, whose tasks
cannot be solved from the demonstrations' text alone (\S\ref{sec:vlm}).
Selection needs only forward passes on a few hundred prompts and adds about
3\% to the wall-clock of a prune-and-repair run
(Appendix~\ref{app:protocol}).

\section{Experiments and analyses}
\label{sec:map}

\subsection{Experimental setup}
\label{sec:setup}

\paragraph{Backbones and baselines.}
We prune five instruction-tuned 7--8B models with 28--36 layers: Qwen1.5-7B-Chat
\citep{qwen2024qwen15}, Mistral-7B-Instruct-v0.3 \citep{jiang2023mistral},
Qwen3-8B \citep{yang2025qwen3}, Llama-3.1-8B-Instruct \citep{grattafiori2024llama3} and
Qwen2-7B-Instruct \citep{yang2024qwen2}. We compare our method with five
baselines. \textbf{ShortGPT}: block influence, one minus the per-token cosine
between a block's input and output. \textbf{Angular distance}
\citep{gromov2024unreasonable}: the cheapest contiguous block of length $T$.
\textbf{Reverse order}: the $T$ deepest layers, as \citet{lu2024reassessing}
recommend. \textbf{FinerCut} \citep{zhang2024finercut}: the $T$ cheapest layers
by $\dlz$, with no candidate pool. \textbf{DarwinLM} \citep{tang2025darwinlm}: a
search that briefly fine-tunes each candidate, ported to depth
(Appendix~\ref{app:ta}).

\paragraph{Prune-and-repair protocol.} Each criterion selects the $T$ layers to remove
before any repair. The pruned model then gets one LoRA repair \citep{hu2022lora} of $200T$ steps at
batch $64$ on Alpaca-cleaned \citep{taori2023alpaca} mixed with a T\"ulu-3
subset \citep{lambert2024tulu3} (Appendix~\ref{app:protocol}). At $25\%$
removal this is 90K--115K examples, about as many as the repairs of
\citet{lu2024reassessing} and \citet{kim2024shortened}. Every score is taken after this repair. All
baselines run under this protocol. Wherever we could compare, it is at least as
strong as the published recipe: for FinerCut on every backbone and axis
(Table~\ref{tab:srcfc}), and for block influence and, except on GSM8K,
deepest-first removal (Appendix~\ref{app:baseline-sanity}).

\paragraph{Evaluation.}
Four axes: \textbf{MCQ} (twelve
multiple-choice sets, mostly stored knowledge; per-set scores in
Appendix~\ref{app:xbmore}), \textbf{IFEval} \citep{zhou2023instruction} for
instruction following, and \textbf{GSM8K} \citep{cobbe2021training} and
\textbf{BBH} \citep{suzgun2023challenging} for multi-step reasoning. More details on definitions and extractors are in Appendices~\ref{app:protocol} and~\ref{app:gsmproto}.

\subsection{Which layers go decides recovery, and in-context learning predicts it}
\label{sec:landscape}\label{sec:damage}

\paragraph{The removed set matters, and no fixed position is safe.}
On each backbone we removed and repaired well over a hundred different sets of
$25\%$ of the layers, including every contiguous block, random sets and sets
near our own choice, all with the repair of \S\ref{sec:setup} (the recovery
map; Appendix~\ref{app:mapsets}). At this fixed budget, post-repair quality
varies far more across the sets than across the published criteria
(Figure~\ref{fig:teaser}, left). Where the good sets lie also differs by
backbone. Among contiguous blocks, post-repair quality peaks deep on four
backbones and shallow on Qwen2-7B (Figure~\ref{fig:landscape}, top), and the
same split appears under another repair schedule (Appendix~\ref{app:mapinter}).
The layers to remove therefore have to be chosen for each model.

\paragraph{Our selection is close to the best set we repaired.}
Among the contiguous and random sets, our selection is at or near the top on
every backbone (Figure~\ref{fig:teaser}, left; Appendix~\ref{app:ceiling}), and
sets that resemble ours repair well (Appendix~\ref{app:setrho}). It also removes
most of the best set's layers on four of the five backbones
(Figure~\ref{fig:landmap}, bottom). A cheap measurement before repair thus finds
near-best sets, and re-measuring after each repair does not narrow the gap
(Appendix~\ref{app:iter}).

\paragraph{The probe predicts recovery better than present-damage scores.}
Block influence, the signal behind ShortGPT \citep{men2025shortgpt} and our
default candidates, predicts recovery, but the summed probe score of the removed
layers predicts it better on both axes, by a wide margin on IFEval
(Figure~\ref{fig:damage}; scope in Appendix~\ref{app:details}). The two scores
are correlated, so we control for each in turn. Once the probe is known, block
influence keeps little of its predictive power on IFEval and about two thirds on
BBH. Once block influence is known, the probe retains most of its predictive
power on both axes. FinerCut's statistic $\dlz$ predicts recovery less well than
either and keeps nothing once the probe is known (Appendix~\ref{app:mapmore}).

\paragraph{The extra signal comes from the demonstrations.}
Eq.~\ref{eq:decomp} predicts that the probe's advantage should shrink without
demonstrations, because the implicit update then vanishes. Once block influence
is known, the probe's correlation with IFEval after repair is $0.02$ without
demonstrations, $0.26$ with one and $0.33$ with two (Figure~\ref{fig:damage},
right; Appendix~\ref{app:ksweep}), and BBH shows the same rise. No
present-damage score has this signal, since none uses demonstrations.
\subsection{Comparing the criteria under the same repair}
\label{sec:results}

\begin{table}[tp]\centering\small\setlength{\tabcolsep}{3pt}
\renewcommand{\arraystretch}{0.94}
\resizebox{\linewidth}{!}{\setlength{\aboverulesep}{0pt}\setlength{\belowrulesep}{0pt}\setlength{\extrarowheight}{1.1pt}%
\begin{tabular}{lLRRRR|R|RRRR|R}
\toprule
 &  & \multicolumn{5}{c|}{{Supervised Fine-Tuning (SFT)}} & \multicolumn{5}{c}{{On-Policy Distillation (OPD)}} \\
Backbone & Criterion & MCQ$_{12}$ & IFEval & GSM8K & BBH & Avg & MCQ$_{12}$ & IFEval & GSM8K & BBH & Avg \\
\midrule
\noalign{\global\unprunedrowtrue}
Qwen3-8B & Unpruned & 56.0 & 88.4 & 86.4 & 78.6 & 77.3 & 56.0 & 88.4 & 86.4 & 78.6 & 77.3 \\
\noalign{\global\unprunedrowfalse}
 & ShortGPT & 56.9\std{0.7} & 62.4\std{2.2} & 50.6\std{2.0} & 51.7\std{0.8} & 55.4\std{1.2} & 46.8\std{0.6} & 70.4\std{2.1} & 62.4\std{0.7} & 49.8\std{2.1} & 57.3\std{0.4} \\
 & Angular & 57.8\std{0.2} & 62.9\std{1.2} & 44.3\std{1.6} & 59.3\std{1.3} & 56.1\std{0.5} & 45.1\std{0.1} & 72.0\std{0.6} & 43.9\std{1.4} & 62.1\std{1.2} & 55.8\std{0.4} \\
 & Reverse order & 55.6\std{0.4} & 51.5\std{0.7} & 51.9\std{0.4} & 54.0\std{0.4} & 53.2\std{0.3} & 46.1\std{0.3} & 54.3\std{1.3} & 64.6\std{1.8} & 60.6\std{2.0} & 56.4\std{0.4} \\
 & FinerCut & 57.4\std{0.5} & 60.9\std{1.7} & 52.7\std{1.2} & 43.9\std{0.7} & 53.7\std{0.4} & \textbf{51.9}\std{0.4} & 68.4\std{1.7} & 63.8\std{0.5} & 41.9\std{1.8} & 56.5\std{0.3} \\
 & DarwinLM & 56.2\std{0.8} & 55.4\std{0.8} & 43.8\std{2.3} & 35.3\std{2.0} & 47.7\std{1.1} & 50.6\std{0.9} & 58.7\std{1.5} & 56.5\std{0.7} & 34.3\std{1.0} & 50.0\std{0.5} \\
\bottomrule
\end{tabular}}
\caption{\textbf{Main results at $25\%$ removal: our method has the best average in both halves.} Accuracy (\%), three seeds.
Every criterion gets the same LoRA repair, so rows differ only in
selection. \textbf{Left}: supervised fine-tuning; \textbf{right}: on-policy
distillation from the unpruned model (Appendix~\ref{app:opd}). \emph{Unpruned}: the original model. Avg: mean of
the columns. Last block: five-backbone mean. Subscripts: seed standard
deviation. Bold: column best. Repair data alone: Table~\ref{tab:stocksftmain}.}
\label{tab:main}\label{tab:opd}
\end{table}

\paragraph{Five backbones, two repair objectives.}
Table~\ref{tab:main} gives every criterion's selection the same repair budget,
first as supervised fine-tuning and then as on-policy distillation
\citep{agarwal2024onpolicy}, which trains the pruned model on its own
generations to match the unpruned model. Under fine-tuning our method leads the
five-backbone mean on every axis, and under distillation it leads the average,
IFEval and BBH. In both halves its average is about 2 points above the
strongest baseline. \rbtext{Our method is not the best on every backbone, but no baseline beats it on
more than two of the five, and it is never more than 2.9 points behind the best criterion
under SFT, or 5.5 under OPD (Table~\ref{tab:gaptobest}).}
Beyond $25\%$ removal, distillation repairs worse than
fine-tuning on every axis of the five-backbone mean (Figure~\ref{fig:opdrate}),
so we compare under it only at $25\%$ (Appendix~\ref{app:opd}).

\begin{table}[t]\centering
\begin{minipage}[t]{0.46\linewidth}\centering\footnotesize\setlength{\tabcolsep}{6pt}
\setlength{\aboverulesep}{0pt}\setlength{\belowrulesep}{0pt}\setlength{\extrarowheight}{1.1pt}%
\begin{tabular}{LCC}
\toprule
 & \multicolumn{2}{c}{Largest gap $\downarrow$} \\
\cmidrule(lr){2-3}
Criterion & SFT & OPD \\
\midrule
ShortGPT & 6.3 & 7.7 \\
Angular & 16.0 & 14.6 \\
Reverse order & 20.2 & 25.4 \\
FinerCut & 8.0 & 7.6 \\
DarwinLM & 14.0 & 15.8 \\
\noalign{\global\oursrowtrue}
\textbf{Ours} & \textbf{2.9} & \textbf{5.5} \\
\noalign{\global\oursrowfalse}
\bottomrule
\end{tabular}
\caption{\rbtext{\textbf{Every baseline falls far behind the best on some backbone, and ours
stays the closest.} Largest gap between each criterion and the best one on any backbone of Table~\ref{tab:main} (Avg points).}}
\label{tab:gaptobest}
\end{minipage}\hfill
\begin{minipage}[t]{0.51\linewidth}\centering\footnotesize\setlength{\tabcolsep}{2.4pt}
\begin{tabular}{lrrrr}
\toprule
Backbone & MCQ$_{12}$ & IFEval & GSM8K & BBH \\
\midrule
Qwen3-8B  & \textbf{\textcolor{green!55!black}{+1.4}} & \textbf{\textcolor{green!55!black}{+2.9}} & \textbf{\textcolor{green!55!black}{+9.5}} & \textbf{\textcolor{green!55!black}{+11.5}} \\
Qwen2-7B  & \textbf{\textcolor{green!55!black}{+0.1}} & \textbf{\textcolor{green!55!black}{+4.7}} & \textbf{\textcolor{green!55!black}{+3.6}} & \textbf{\textcolor{green!55!black}{+4.0}} \\
Qwen1.5-7B  & \textbf{\textcolor{green!55!black}{+0.8}} & \textbf{\textcolor{green!55!black}{+3.7}} & \textbf{\textcolor{green!55!black}{+1.6}} & \textbf{\textcolor{green!55!black}{+2.6}} \\
Llama-3.1-8B  & \textcolor{red!70!black}{$-$0.4} & \textbf{\textcolor{green!55!black}{+1.9}} & \textcolor{red!70!black}{$-$1.1} & \textbf{\textcolor{green!55!black}{+0.3}} \\
Mistral-7B  & \textbf{\textcolor{green!55!black}{+0.7}} & \textcolor{red!70!black}{$-$2.4} & \textbf{\textcolor{green!55!black}{+1.3}} & \textcolor{red!70!black}{$-$1.6} \\
\midrule\midrule
Mean  & \textcolor{green!55!black}{+0.5} & \textcolor{green!55!black}{+2.1} & \textcolor{green!55!black}{+3.0} & \textcolor{green!55!black}{+3.3} \\
\bottomrule
\end{tabular}
\caption{\rbtext{\textbf{The probe's own contribution at $25\%$ removal}: our method minus
ShortGPT, which ranks the same candidates by block influence (points after SFT, three seeds).}}
\label{tab:ablate}
\end{minipage}
\end{table}

\begin{table}[t]\centering
\begin{minipage}[t]{0.415\linewidth}\centering\footnotesize\setlength{\tabcolsep}{1.6pt}
\setlength{\aboverulesep}{0pt}\setlength{\belowrulesep}{0pt}\setlength{\extrarowheight}{1.1pt}%
\begin{tabular}{LRRR}
\toprule
 & \multicolumn{2}{c}{OLMoE} & Qwen3 \\
 & \multicolumn{2}{c}{1B-7B} & 30B-A3B \\
\cmidrule(lr){2-3}\cmidrule(lr){4-4}
Criterion & SFT & OPD & SFT \\
\midrule
\noalign{\global\unprunedrowtrue}
Unpruned & 59.8\phantom{\std{0.0}} & 59.8\phantom{\std{0.0}} & 76.3\phantom{\std{0.0}} \\
\noalign{\global\unprunedrowfalse}
ShortGPT & 31.1\std{0.6} & 31.9\std{0.1} & 61.2\std{0.6} \\
Angular & 29.1\std{0.9} & 30.2\std{0.3} & 64.7\std{0.5} \\
Reverse order & 28.0\std{0.2} & 27.0\std{0.5} & 37.6\std{1.0} \\
FinerCut & 33.4\std{0.4} & 35.7\std{0.3} & \textbf{65.8}\std{0.4} \\
\noalign{\global\oursrowtrue}
\textbf{Ours} & \textbf{36.7}\std{0.2} & \textbf{40.2}\std{0.3} & 65.7\std{0.4} \\
\noalign{\global\oursrowfalse}
\bottomrule
\end{tabular}
\caption{\rbtext{\textbf{Mixture-of-experts models at $25\%$ removal.} Four-axis Avg of Table~\ref{tab:main} after SFT or OPD repair, three seeds.}}
\label{tab:rb_moe}
\end{minipage}\hfill
\begin{minipage}[t]{0.565\linewidth}\centering\footnotesize\setlength{\tabcolsep}{1.2pt}
\setlength{\aboverulesep}{0pt}\setlength{\belowrulesep}{0pt}\setlength{\extrarowheight}{1.1pt}%
\begin{tabular}{LRR|RR|RR}
\toprule
 & \multicolumn{2}{c|}{Code} & \multicolumn{2}{c|}{Long context} & \multicolumn{2}{c}{Multi-turn} \\
 & \multicolumn{2}{c|}{HumanEval} & \multicolumn{2}{c|}{BABILong 8k} & \multicolumn{2}{c}{Multi-IF} \\
Criterion & SFT & OPD & SFT & OPD & SFT & OPD \\
\midrule
\noalign{\global\unprunedrowtrue}
Unpruned & 62.6\phantom{\std{0.0}} & 62.6\phantom{\std{0.0}} & 56.9\phantom{\std{0.0}} & 56.9\phantom{\std{0.0}} & 55.9\phantom{\std{0.0}} & 55.9\phantom{\std{0.0}} \\
\noalign{\global\unprunedrowfalse}
ShortGPT & 17.7\std{2.0} & 16.9\std{1.5} & 47.6\std{0.1} & 47.3\std{1.1} & 38.0\std{0.6} & 41.8\std{0.5} \\
Angular & 14.9\std{0.3} & 14.7\std{0.6} & 38.6\std{0.7} & 37.0\std{1.2} & 36.4\std{0.5} & 38.8\std{0.5} \\
Reverse order & 12.9\std{0.9} & 10.9\std{1.1} & 39.7\std{0.4} & 40.9\std{0.6} & 26.7\std{1.0} & 26.3\std{0.2} \\
FinerCut & 17.7\std{1.3} & \textbf{23.6}\std{0.4} & 42.3\std{0.8} & 39.8\std{1.1} & 37.2\std{0.5} & 41.8\std{0.6} \\
DarwinLM & 14.1\std{1.0} & 21.4\std{0.7} & 32.4\std{1.9} & 32.5\std{1.9} & 34.5\std{0.9} & 35.8\std{1.2} \\
\noalign{\global\oursrowtrue}
\textbf{Ours} & \textbf{20.2}\std{0.1} & 19.9\std{0.2} & \textbf{48.8}\std{0.5} & \textbf{49.0}\std{0.4} & \textbf{39.8}\std{0.4} & \textbf{45.3}\std{0.2} \\
\noalign{\global\oursrowfalse}
\bottomrule
\end{tabular}
\caption{\rbtext{\textbf{Code, long contexts and multi-turn chat at $25\%$ removal.} Five-backbone mean after SFT and OPD repair. Each backbone is in Table~\ref{tab:rb_breadth_full}.}}
\label{tab:rb_breadth}
\end{minipage}
\end{table}

\paragraph{Where the gains come from.}
Every criterion gets the same repair, so a margin can only come from the
selected layers, and our method wins where its set departs from the baselines'.
On the three Qwen backbones the sets differ, and under fine-tuning it is the best training-free criterion on every axis except GSM8K on two of them. On Qwen3-8B, for example,
it removes layer~$2$ with the last layers, a set no baseline selects
(Figure~\ref{fig:heatall}). On Llama-3.1-8B and Mistral-7B our set shares most
layers with block influence and angular distance, and the scores stay within a
few points of the best baseline. Briefly fine-tuning every candidate does not
move DarwinLM away from damage. Its layers stay close to FinerCut's
(Appendix~\ref{app:ta}), and under fine-tuning it trails our method on every axis of four
backbones.

\begin{figure}[t]\centering
\includegraphics[width=\linewidth]{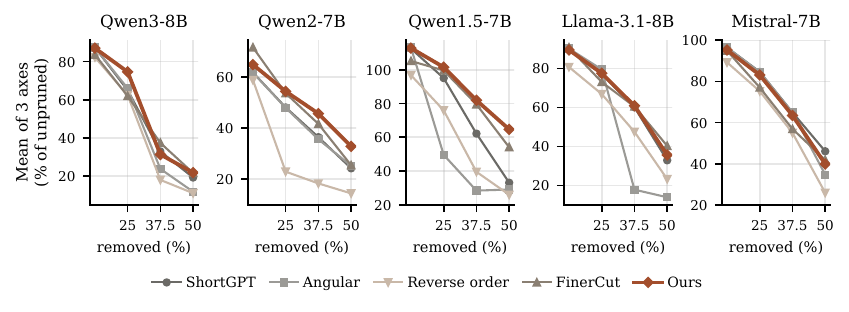}
\caption{\textbf{From $25$ to $50\%$ removal, our method keeps the most on average.} Share of the unpruned model
kept after repair, three seeds. Each curve is the mean of IFEval, GSM8K and BBH.
MCQ is left out because it separates the criteria far less than
the other axes. Per axis: Table~\ref{tab:rate37550}.}
\label{fig:rate}
\end{figure}

\paragraph{Across removal rates.}
At $25\%$ removal, our method is ahead of FinerCut on every backbone on the
three-axis mean of Figure~\ref{fig:rate}. At higher rates it stays ahead on
average but not on every backbone, and it beats the other baselines on most backbones. The two lead on different axes, ours on BBH and FinerCut on GSM8K (Appendix~\ref{app:curves}, Table~\ref{tab:rate37550}). In the worst case over
backbones, ours has the best BBH at $25$ and $50\%$, while on IFEval and GSM8K no criterion is best at both higher rates.

\paragraph{What the probe adds, and what it costs.}
Without the probe, our method reduces to ShortGPT, so the ShortGPT rows show
what the probe adds. On the five-backbone mean the probe improves every axis,
the reasoning axes most, and Qwen3-8B gains most (Table~\ref{tab:ablate}). The gain comes from the probe
itself. With no candidate pool at all, the probe alone beats every
present-damage criterion on the mean and in the worst case over backbones
(Table~\ref{tab:pool}).
The probe matters more as more layers go, up to half the network. Its reasoning
gain peaks at $50\%$ removal (Table~\ref{tab:ablatefull}), and the larger models
of Appendix~\ref{app:boundary} gain more at $50\%$ than at $25\%$. Whether the criteria
agree is not known in advance, so the cost when the probe does not help
matters. On the five-backbone mean it costs at most about a point on any axis
and rate, and a few points on the worst backbone (Table~\ref{tab:ablatefull}).

\paragraph{\rbtext{Beyond the five backbones.}}
Appendix~\ref{app:boundary} repeats these comparisons on language models from 1.8B to 32B.
\rbtext{Table~\ref{tab:rb_moe} does so on the mixture-of-experts \mbox{OLMoE-1B-7B-0125-Instruct} \citep{muennighoff2024olmoe}, where ours leads under
both repairs. On Qwen3-30B-A3B (SFT only), ours is within 0.1 points of FinerCut, and on both
models the probe adds 4.5--8.3 points over ShortGPT.}

\paragraph{\rbtext{Beyond the four axes.}}
\rbtext{Without further training, we also tested the repaired models of Table~\ref{tab:main} on code,
long contexts and multi-turn chat \citep{chen2021evaluating,kuratov2024babilong,he2024multiif}. The last two lie
outside the repair data, whose examples are 256-token first turns. Ours has the best five-backbone mean on all three after SFT, and on the last two after OPD (Table~\ref{tab:rb_breadth}).}

\paragraph{\rbtext{BBH without exemplars.}}
BBH is scored with the three chain-of-thought exemplars of prior work, the only
exemplars in our evaluation. Since our criterion is itself in-context, we also
score BBH zero-shot, and the overall trend is the same
(Appendix~\ref{app:bbhproto}).

\paragraph{\rbtext{Repair budget.}}
At double the repair budget our lead on the reasoning axes widens,
and only IFEval goes to FinerCut (Appendix~\ref{app:r400}).
\section{Extending to Multimodal LLMs}
\label{sec:vlm}

Most existing depth pruning of multimodal LLMs removes only language-tower blocks
\citep{ma2025shortlvlm}, and cross-tower budgets have been set for the weights
\citep{sung2024ecoflap} and channels \citep{shi2023upop} of vision--language
models but not for their blocks. Here \textbf{the candidate pool spans both towers}, so layers of the two towers
compete for one budget under one criterion, and the main choice is how many
layers each tower gives up.

\begin{table}[t]\centering\small\setlength{\tabcolsep}{3pt}
\resizebox{\textwidth}{!}{\setlength{\aboverulesep}{0pt}\setlength{\belowrulesep}{0pt}\setlength{\extrarowheight}{1.1pt}%
\begin{tabular}{lLRRR|RRRR|R|RRRR|R}
\toprule
 &  & \multicolumn{2}{c}{Pruned} & TTFT & \multicolumn{5}{c|}{{SFT}} & \multicolumn{5}{c}{{OPD}} \\
Backbone & Criterion & ViT & LM & (ms) & MCQ$_8$ & Text$_4$ & Long$_2$ & Ground$_2$ & Avg & MCQ$_8$ & Text$_4$ & Long$_2$ & Ground$_2$ & Avg \\
\midrule
\noalign{\global\unprunedrowtrue}
InternVL3.5-2B & Unpruned & 0 & 0 & 114 & 64.3 & 75.6 & 68.0 & 24.7 & 58.1 & 64.3 & 75.6 & 68.0 & 24.7 & 58.1 \\
\noalign{\global\unprunedrowfalse}
 & ShortGPT & 0 & 8 & 99 \textcolor{green!55!black}{($-15$)} & 49.1\std{0.4} & 57.2\std{0.6} & 33.3\std{1.5} & 8.5\std{1.3} & 37.0\std{0.1} & 48.3\std{0.3} & 57.4\std{0.4} & 37.6\std{0.3} & 4.5\std{1.5} & 36.9\std{0.3} \\
 & Angular & 1--2 & 6--7 & 99 \textcolor{green!55!black}{($-15$)} & 54.6\std{0.1} & 60.6\std{1.1} & 32.7\std{1.9} & 5.3\std{2.2} & 38.3\std{1.0} & 53.9\std{0.3} & 61.2\std{1.6} & 40.3\std{2.8} & 3.4\std{4.6} & 39.7\std{2.2} \\
 & Reverse (ViT) & 8 & 0 & 98 \textcolor{green!55!black}{($-16$)} & 57.6\std{0.2} & \textbf{66.1}\std{0.1} & 39.9\std{1.2} & 21.1\std{1.7} & 46.2\std{0.5} & 57.7\std{0.4} & 67.4\std{0.1} & 45.6\std{0.4} & 20.8\std{0.3} & \textbf{47.9}\std{0.2} \\
 & Reverse (LM) & 0 & 8 & 99 \textcolor{green!55!black}{($-15$)} & 57.1\std{0.6} & 46.2\std{0.1} & 25.3\std{0.9} & 8.4\std{0.7} & 34.3\std{0.5} & 55.4\std{0.4} & 45.8\std{0.3} & 27.0\std{0.8} & 1.1\std{0.9} & 32.3\std{0.6} \\
 & FinerCut & 6 & 2 & 99 \textcolor{green!55!black}{($-15$)} & 55.4\std{1.2} & \textbf{66.1}\std{0.8} & 42.0\std{1.8} & 19.4\std{0.7} & 45.7\std{0.1} & 55.9\std{1.5} & \textbf{67.9}\std{0.9} & 46.0\std{0.1} & 19.7\std{0.4} & 47.4\std{0.7} \\
\bottomrule
\end{tabular}}
\caption{\textbf{On two towers, our split keeps the best grounding.} Eight layers
removed from a two-tower pool, one $768$-step repair per criterion, three seeds. \textbf{Left}: fine-tuning; \textbf{right}: on-policy distillation on
the same selections. \emph{Pruned}: layers taken per tower (a
range where seeds disagree). \emph{Cost}: median time-to-first-token and its
change. Column subscripts count benchmark sets (sixteen in all); Ground$_2$ is
PointArena and Where2Place. Avg as in
Table~\ref{tab:main}. Cell subscripts: seed standard deviation. Bold: best of six. Setup:
Appendix~\ref{app:vlmsetup}; repair-data control: Table~\ref{tab:vlmstocksft}.}
\label{tab:vlm}\label{tab:vlmopd}
\end{table}

\paragraph{Setup.}
We follow \S\ref{sec:setup} on InternVL3.5 at 2B and 8B, repairing both towers with LoRA on MAmmoTH-VL data (\citealp{guo2025mammothvl}; Appendix~\ref{app:vlmexp}). 
Reverse (ViT) and Reverse (LM) fix the tower, and the rest rank both towers together. 
Since a shared pool is dominated by the
cheaper tower, we build one pool per tower and our method and FinerCut re-measure the score after each removal. 
Accumulating beats a single pass over the same pool on every backbone (Table~\ref{tab:schedsum}), as the second half of Observation~\ref{prop:reprice} predicts. More details are in Appendix~\ref{app:iter}.

\paragraph{Where the removals are spent decides which capability is lost.}
In Table~\ref{tab:vlm} (left), criteria that take 6 or more of the 8 layers from
the language tower lose far more grounding than those that leave it nearly
intact.
Reverse (LM), which takes all 8 layers there, is last on text reading on both
backbones and last on grounding on 8B. Our method leads 3 of the 4 columns on 2B, and on 8B it ties FinerCut on the
average, each winning two columns. Distillation (Table~\ref{tab:vlm}, right)
leaves the 2B ordering unchanged, and on 8B ours wins grounding and keeps the
same text-reading gap to FinerCut. Text reading is the only column where removing
mostly vision layers is consistently costly, on both backbones and objectives. In the probe ablation, the ShortGPT row, block influence puts most of the budget
in the language tower. The probe reverses the split, which adds 4--15 points on
all 8 columns, most on 2B grounding. \rbtext{Most of this gain comes from the new
split, but with ShortGPT's split held fixed, the probe's choice still adds 3.8 points in the
8B language tower (Table~\ref{tab:rb_vlmsplit}).} The language
tower holds most of the parameters, but for time to first token, removing 8
vision layers saves as much as removing 8 language layers at 2B and a little
under half as much at 8B, because the vision tower runs on every image patch
before the connector merges them.

\paragraph{Further analysis.}
With 12 and 16 layers removed, our margin over most baselines widens, and on
each method's worst column we beat the other baselines at every budget and
FinerCut in 4 of the 6 budget--size cells (Appendix~\ref{app:vlmrate},
Table~\ref{tab:vlmworst}). The cells we lose are mostly text reading, to
FinerCut. On the larger InternVL3.5-14B and 38B, the probe again moves most
removals to the vision tower and raises the average (Appendix~\ref{app:boundary}).
On a second family, Qwen2-VL, the mechanism transfers but the ranking does not.
The probe beats its ablation in 7 of 8 cells, but ours leads only one axis per
size (Appendix~\ref{app:heldout}). \rbtext{On 2B, where ours trails Angular, the gap comes
from the probe's split. Within either fixed split, the probe's choice of layers beats
Angular's (Table~\ref{tab:rb_vlmsplit}).}

\section{Conclusion and limitations}
\label{sec:conclusion}

Whether repair can undo a removal depends on what the remaining layers can
still learn. We measure this with in-context learning, using forward passes
only, and find that the probe helps predict post-repair quality better than
present-damage scores alone. At $25\%$ removal our selection has the best
five-model average under both repair objectives, and on vision--language
models it chooses the two-tower split that best preserves grounding. Four
limits remain. The probe needs a backbone that already learns from its prompt:
on Qwen1.5-1.8B, it adds nothing over ShortGPT (Appendix~\ref{app:boundary}).
Our conclusions apply to the middle of the removal range, where the choice of
layers decides what survives (\S\ref{sec:results}). The probe relies on the
block-influence pool as a guardrail against output-side damage it does not
see, and on Qwen2-7B, where block influence predicts recovery poorly, the pool
costs 2--4 points (Appendix~\ref{app:pool}). And on Qwen2-VL-2B the probe's
split trails Angular's although its choice within each tower is better
(Table~\ref{tab:rb_vlmsplit}), which suggests that its scores are not yet well
calibrated across towers. A natural next step is to test the probe on hybrid
backbones that mix attention with state-space layers, and after other changes
that need repair, such as quantisation.

\bibliographystyle{iclr2027_conference}
\section*{Reproducibility statement}
Appendices~\ref{app:protocol} and~\ref{app:probe} give the protocol and the probe. We intend to release our code,
including the selection method, the probe suite and the settings needed to
reproduce the reported results, at \url{https://github.com/naver-ai/ICL4DepthPruning}
after our institution's code-release review.

\section*{The use of large language models}
We used Claude (Anthropic) in the following ways. It helped write and polish
the text. It searched for and summarised related work, which the authors then
read. It helped state the propositions of Appendix~\ref{app:theory} and
write their proofs, which the authors checked. It wrote the generator of the synthetic
probe items of Appendix~\ref{app:probe}, and the authors reviewed the items
before the admission gate chose the families. It also wrote the scripts that ran the
experiments the authors designed, and it helped check the reported numbers and
their descriptions against the experiment records. The research questions, the
method and the hypotheses are the authors' own. The authors decided every
interpretation in the paper, checked every claim and number, and take full
responsibility for its content.

\bibliography{references}

\appendix

\clearpage
\section*{Contents of the appendix}
\newcommand{\apptocline}[1]{\noindent\makebox[1.8em][l]{\ref{#1}}\nameref{#1}\dotfill\pageref{#1}\par}
{\small\setlength{\parskip}{2pt}
\apptocline{app:theory}
\apptocline{app:protocol}
\apptocline{app:baseline-sanity}
\apptocline{app:probe}
\apptocline{app:mapmore}
\apptocline{app:pool}
\apptocline{app:curves}
\apptocline{app:iter}
\apptocline{app:r400}
\apptocline{app:opd}
\apptocline{app:stocksft}
\apptocline{app:vlmexp}
\apptocline{app:boundary}
\apptocline{app:xbmore}
\apptocline{app:related}
}
\vspace{1em}

\section{Theory: why an in-context probe reads what repair needs}
\label{app:theory}

An attention layer can perform a gradient step on the examples in its prompt.
This is exact for linear attention on in-context linear regression
(Proposition~\ref{prop:icl-gd}) and a hypothesis in large language models, and
the evidence that the probe predicts recovery is empirical (\S\ref{sec:damage}).
The hypothesis explains why a score without demonstrations misses the
in-context update, and where summing single-layer probes can fail
(Proposition~\ref{prop:nonadd}).

\subsection{In-context learning as a gradient step}
\label{app:bridge}

\emph{In-context learning} is learning from the prompt alone. The prompt shows
a few worked examples of a rule the model has not seen, such as swapping the
two words of a pair, and then a new case. A model that answers the new case
correctly has learned the rule, although none of its weights has changed. The
calculation below shows why this can look like a training step.

\paragraph{One gradient step.} Take the simplest learning problem: learn a
matrix $W$ with $Wx \approx y$ from examples $(x_1, y_1), \dots, (x_k, y_k)$.
The squared error is $L(W) = \tfrac12 \sum_j \lVert W x_j - y_j \rVert^2$, and
its gradient is $\nabla L(W) = \sum_j (W x_j - y_j)\, x_j^{\top}$. Start from
$W = 0$, where the gradient is $-\sum_j y_j x_j^{\top}$. One gradient-descent
step with step size $\eta$ then gives $W = \eta \sum_j y_j x_j^{\top}$, and the
updated model predicts, for a new input $x$,
\begin{equation}\label{eq:gdstep}
  \hat y \;=\; \eta \sum_{j=1}^{k} y_j \,\bigl(x_j^{\top} x\bigr).
\end{equation}
Each example votes with its output $y_j$, weighted by how similar its input
$x_j$ is to the new input $x$.

\paragraph{One attention head.} An attention head takes the same kind of
weighted vote. Each earlier token offers a \emph{key}, which says what it is
about, and a \emph{value}, which is what it passes on. The token being
predicted offers a \emph{query}. Without the softmax, the head returns
$\sum_j v_j \,(k_j^{\top} q)$, the values weighted by how well their keys match
the query. Now write each example as one token that holds both $x_j$ and
$y_j$. Let the head use $x_j$ as the key, $\eta\, y_j$ as the value, and the
new input $x$ as the query. Its output is then exactly Eq.~\ref{eq:gdstep}, the prediction of a model
trained for one step on the prompt's examples.

\begin{proposition}[one linear-attention head performs one gradient step; \citealp{vonoswald2023transformers}]
\label{prop:icl-gd}
For in-context linear regression from $W = 0$, there are fixed key, query and
value maps under which a single linear self-attention head outputs at the query
exactly the prediction after one gradient-descent step on the in-context
least-squares loss.
\end{proposition}

\noindent The calculation above proves the proposition. The idea extends to
deeper and trained transformers and, as implicit fine-tuning, to language models
\citep{vonoswald2023transformers, akyurek2023what, dai2023why}. How far it holds
in large language models is debated \citep{shen2023pretrained, deutch2024incontext}.

\subsection{What this means for a pruned model}
\label{app:pruned}

Eq.~\ref{eq:decomp} states the same idea for a large model: reading the
demonstrations $D$ acts like adding an update $\Delta W(D)$ to the weights,
which is zero without demonstrations. Repair also changes the
weights, by real gradient steps on the repair data. Our hypothesis is that
both kinds of learning rely on the same layers.

In practice, we give the unpruned model a prompt with a few examples of a
made-up rule and a new case. We keep only tasks that the
unpruned model fails without the examples and solves with them, so it can
answer only by learning from the prompt. This check is the \emph{admission
gate} (Appendix~\ref{app:probe}). Now remove a layer $u$. If the model still
answers as before, the part of the network that learns from examples has
survived, and by the hypothesis repair can still train the pruned model. The
probe $d_k$ of Eq.~\ref{eq:probe} measures this change. Two consequences
follow.

\begin{observation}[scores read without demonstrations cannot see the update]
\label{cor:blind}
Assume Eq.~\ref{eq:decomp}. A selection score computed from a model's outputs on
prompts without demonstrations sees only $f(\cdot \mid \varnothing;\, W)$, because with
$D = \varnothing$ the update is zero. Two models that answer such prompts
identically but learn differently from demonstrations get the same score.
\end{observation}

\noindent Every published depth-pruning signal has this form
(Appendix~\ref{app:related}), including FinerCut's criterion $\dlz$, which is our
probe with no demonstrations.

\begin{corollary}[what the admission gate ensures]
\label{cor:probe}
Assume Eq.~\ref{eq:decomp}, and take a task family on which the unpruned model
is at chance without demonstrations. Then between $k = 0$ and $k > 0$
demonstrations only $\Delta W(D)$ changes, and it is the only route to the
answer.
\end{corollary}

\noindent The gate holds on the unpruned model (Table~\ref{tab:probegate}) and
on the criteria's sets (Table~\ref{tab:probegatepruned}). 
Because the gate keeps the $k=0$ accuracy at chance, the probe does not
subtract a $k=0$ term.
The weights still read the
prompt's words, so the probe also picks up some change in what the pruned
model knows.

\subsection{What the rule's two shortcuts miss}

Algorithm~\ref{alg:rule} takes two shortcuts. It scores each layer alone and
adds the scores, and it scores every layer once, on the unpruned model. Each
shortcut has a cost.

\paragraph{Adding single-layer scores.} Suppose two layers can each do the
other's job. Removing either one alone costs nothing, but removing both breaks
the model. Single-layer scores cannot see this, as the next statement makes
precise.

\begin{proposition}[the per-layer sum has a blind spot]\label{prop:nonadd}
Let $\ell(S)$ be the probe damage of removing the layer set $S$ from a network
whose in-context update is carried by a circuit $C$ of $m \ge 2$ layers that
keeps working as long as one of its layers survives. Then $\ell(\{u\}) = 0$ for
every $u \in C$ while $\ell(C) > 0$, so no single-layer score can tell the
layers of $C$ from layers that do nothing. (Removing one $u \in C$ leaves
$m - 1 \ge 1$ of its layers, so the update survives. Removing all of $C$
removes it.)
\end{proposition}

\noindent Probing the whole set would detect such a pair, but it also counts
output damage that repair undoes. On the recovery map it predicts recovery no
better than the sum (Appendix~\ref{app:sumjoint}).

\paragraph{Scoring once.} Removing a layer changes how much the remaining
layers matter, so one could re-score them after each removal instead.

\begin{observation}[re-scoring after each removal changes the scores, for better or worse]
\label{prop:reprice}
Re-scoring the remaining layers of a pruned, unrepaired network measures each
candidate in a model that will never be used without repair. On one stack of
similar layers the scores tend to shift together, so re-scoring adds little
information but still adds error, the same error that makes present-damage
criteria misjudge recovery. On two towers, one tower's scores can rise faster
than the other's, so re-scoring can show that the next removal belongs in the
other tower, which a single pass cannot see.
\end{observation}

\noindent Appendix~\ref{app:iter} measures both halves. Scoring once wins on
one stack. On two towers the vision tower's costs rise about 3 times as
fast as the language tower's, and re-scoring wins.

\section{Full protocol}
\label{app:protocol}

\paragraph{Settings of Algorithm~\ref{alg:rule}.} The candidate width is $2T$
(every layer once $2T \ge L$), set once and not tuned. The default candidate
score, block influence, uses $64$ Alpaca-cleaned prompts. The probe uses $320$
items, at $k{=}2$ for rules induced from examples and $k{=}1$ for rules stated
once (two towers: Appendix~\ref{app:vlmsetup}). Repair is $200T$ LoRA steps in
one run. Selection, repair, scoring and the recovery-map sets follow in
\ref{app:selection}, \ref{app:repair}, \ref{app:xbproto} and
\ref{app:mapsets}.

\subsection{Selection}
\label{app:selection}

At $25\%$ removal every criterion except DarwinLM, which works in rounds, scores the original model, and the
present-damage criteria share one calibration draw: $64$ chat-formatted
Alpaca-cleaned records for the two hidden-state criteria, and the same draw
with gold continuations for FinerCut's $\dlz$ references. Ours uses the probe sample of Appendix~\ref{app:probe}. On the
vision--language runs, all four criteria get the same $64$ calibration images, drawn
with the run seed from ST-VQA \citep{biten2019scene} as packaged in The
Cauldron \citep{laurencon2024matters}. Angular distance is read at the last
token, as in its source, here the last position of the chat generation prompt.

\paragraph{What selection costs.} Our comparisons hold the \emph{repair} budget equal. At
$25\%$, a complete prune-and-repair run costs about 3 per cent more with our
selection than with the cheapest baseline (means of three seeds). The probe
takes 1--2.5 minutes, against a repair of $200T$ steps. The comparison is uneven in two opposite ways. We spend more compute: the hidden-state baselines process the draw once, whereas FinerCut and ours ablate every candidate, with about $100\times$ more forward passes. We also use more input: only ours uses the probe suite, which a demonstration-free statistic has no use for. The suite is generated by rule, shares no item with any evaluation benchmark and will be released with our code (Reproducibility statement). Ours against
FinerCut isolates its effect, since the two differ only in the candidate step
and the demonstrations.

\subsection{Repair and schedules}
\label{app:repair}

\paragraph{Repair data.} The language models are repaired on Alpaca-cleaned
(the \texttt{yahma/alpaca-cleaned} release of the Stanford Alpaca data
\citep{taori2023alpaca}) and an English subset of short examples from the
T\"ulu-3 SFT mixture \citep{lambert2024tulu3}, $154{,}363$ examples in all.
Examples are drawn without repetition and cut off at $256$ tokens, and the loss
is on response tokens only. The same data repairs every pruned model of a backbone and the unpruned model of Appendix~\ref{app:stocksft}. The chat template is used
throughout selection, repair and evaluation. The vision--language models are
repaired on single-image instruction data (Appendix~\ref{app:vlmsetup}).

\paragraph{Repair recipe.} LoRA rank $8$, $\alpha{=}16$, dropout $0.05$ on all 7 projection matrices\rbtext{ (on the mixture-of-experts models of Table~\ref{tab:rb_moe}, on attention and every expert, without dropout)}; AdamW, learning rate $10^{-4}$, no weight decay,
$3\%$ linear warm-up then cosine decay; batch $64$; $200T$ optimiser steps for
a budget of $T$ layers, in one run on the final architecture, adapters merged
at the end. At $25\%$ removal ($T=7$--$9$) the repair sees $89{,}600$--$115{,}200$
examples, $12.9$M--$15.9$M tokens, of which $7.3$M--$10.0$M are the response tokens that carry the loss. 
For scale, \citet{lu2024reassessing} fine-tune for
two epochs of Alpaca-cleaned at batch $64$, about $104$K examples, and the LoRA
repair of \citet{kim2024shortened} sees $100$K (50K samples, two epochs). The iterative variant (Appendix~\ref{app:iter}) spends the same
total budget as $200$ steps after each of $T$ removals, with adapters merged
and every signal recomputed on the current model after each round.

\subsection{Evaluation}
\label{app:xbproto}

\paragraph{Benchmarks and harness.} Every benchmark is scored greedily, for
pruned and unpruned models alike. No prompt holds
demonstrations except BBH's three chain-of-thought exemplars (the zero-shot
variant is in Appendix~\ref{app:bbhproto}). Language benchmarks run through
\texttt{lm-evaluation-harness} v0.4.12 \citep{gao2024harness} on vLLM
\citep{kwon2023vllm} (bf16, one GPU per run; Qwen3 with thinking disabled).
Vision--language benchmarks run through \texttt{lmms-eval} with each family's
adapter and, where a judge is required, GPT-4o (2024-11-20).

\paragraph{The four language axes.} MCQ is the mean of 12 multiple-choice
sets (per-set scores in Appendix~\ref{app:xbmore}). IFEval is instruction-level
strict accuracy on all $541$ items. GSM8K is zero-shot with chain of thought
and numeric extraction (below). BBH runs on the first $200$ items per subtask,
with a format-tolerant answer extractor applied identically to every model. 

\paragraph{Seeds.} Every three-seed cell averages three independent seeds.

\paragraph{Which benchmarks count.} A benchmark is kept only if the unpruned
model scores sensibly under this protocol, with prompts and extractors identical
for every criterion. CommonsenseQA fails this test. The unpruned Qwen3-8B scores at chance on it while any
repaired model scores far above, so it measures the answer convention the repair
data teaches rather than the capability.

\paragraph{Aggregating the axes.} Avg is a plain mean over axes whose spreads
differ, so an axis on which the criteria disagree widely counts for more. Ours
is also first in both halves of Tables~\ref{tab:main} and~\ref{tab:vlm} under 4 other
aggregates: the mean and the geometric mean of per-axis retention against the
unpruned model, the mean rank over backbone--axis cells, and the worst-axis
retention averaged over backbones. Against every baseline it wins most
backbone--axis cells.

\paragraph{GSM8K scoring.}
\label{app:gsmproto}
The harness's default zero-shot GSM8K tasks stop generation at $256$ tokens and
let a \LaTeX{} delimiter into the answer pattern. This penalises exactly the long
markdown answers the unpruned models write. Half of the unpruned Qwen3-8B's
answers stopped before the final number. Scoring at $1{,}024$ tokens with a
numeric-only pattern moves the unpruned models by $6$ to $37$ points and the
$125$ pruned cells by at most $1.2$. The ordering among criteria is unaffected,
but the default inflates every preservation ratio, whose denominator is the
unpruned score. Every GSM8K number in the paper is scored this way.

\subsection{The recovery-map collections}
\label{app:mapsets}

The recovery map (\S\ref{sec:damage}) removes and repairs each of its sets
under the recipe of Appendix~\ref{app:repair}, so its $y$-axis and
Table~\ref{tab:main} share one scale. Its $625$ runs form five collections,
each removing $25\%$ of the layers: $125$ contiguous blocks ($25$ per
backbone); $160$ random sets; $140$ overlap-stratified sets; $125$ one-layer
swaps around a probe-chosen $25\%$ set; and
the $25\%$ sets of the five criteria themselves ($75$ runs, three seeds on
every backbone). Each set of the first four collections is one run with one seed. The same map
scored with the probe of the whole set removed at once is in
Appendix~\ref{app:sumjoint}, and its interleaved counterpart in
Appendix~\ref{app:mapinter}.

Other analyses draw on more runs, hence their larger totals.
Figure~\ref{fig:setrho} adds design variants of the pool and probe, and
Figure~\ref{fig:heatall} the remaining criterion runs.
Figure~\ref{fig:damage} and Appendix~\ref{app:mapmore} use every set repaired at $25\%$ under this recipe. That is $1{,}646$ runs over $797$
distinct sets, the $543$ sets of those four collections plus $254$ that arose only as the
choice of some criterion or design variant, with repeats averaged. Of those
runs, $205$ repaired between removals rather than once at the end. Dropping
them leaves $782$ sets and moves the probe's correlation by at most $0.005$ on
either axis.

\section{How strong are the baselines we reproduce?}
\label{app:baseline-sanity}

\paragraph{Block influence and angular distance.} A large-scale re-assessment
of these criteria computes block influence from $10$ BookCorpus samples
truncated to $128$ tokens \citep{lu2024reassessing}, following
\citet{ma2023llmpruner}. We give every criterion $64$ records on the language side
and $64$ images on the vision--language side (Appendix~\ref{app:protocol}),
more than the $1$--$50$ samples their own sweep covers. Their sweep also
shows that the selection moves with the draw. All 5 of its sets differ, and
the repaired averages span $0.40$ to $0.43$. We therefore fix the sample count
once rather than search it, and give angular distance the same draw.

Our port does not weaken the criterion. On Qwen1.5-7B at $25\%$ removal, with
the same repair family (LoRA of rank $8$ on Alpaca), the model pruned by the published block-influence recipe answers knowledge questions at chance: MMLU $0.2456$ and
CMMLU $0.2536$ against a chance level of $0.25$, where reverse order reaches
$0.5101$ and $0.7171$. Our port keeps nearly all of the unpruned multiple-choice
score and is the strongest baseline on multiple choice there. The suites differ, so
only this above-chance comparison carries over.

\paragraph{Where our baselines depart from their papers.} Block influence is
computed per token, as \citet{men2025shortgpt} define it. A whole-tensor
variant found in some reimplementations selects an almost disjoint set of
layers (Spearman $0.05$ against the per-token ranking). FinerCut departs from
its paper in 4 places. It removes whole layers rather than scoring
attention and feed-forward blocks separately, a variant its own ablation
reports. It ranks once rather than re-scoring greedily. It considers every
layer, where the paper keeps to the last $60\%$. And it measures the
divergence on our $64$-record answer-position draw rather than on all
positions of 10 Wikitext-2 samples. The next paragraph measures
the effect of the calibration data.

\paragraph{Output-damage criteria under their published and aligned recipes.}
Table~\ref{tab:srcfc} repairs FinerCut and SLEB \citep{song2024sleb} under our
protocol, once with their published recipes (Wikitext-2) and once on our draw,
one seed each. The published FinerCut row keeps its paper's data, positions,
divergence and greedy search, on whole layers, with $64$ samples and every
layer a candidate. Under the published recipes the two repair to nearly the
same scores, both far below the aligned FinerCut, so the difference comes from
the calibration data rather than from the divergence. On instruction data SLEB improves
but stays well behind the aligned FinerCut on every axis. Shortened LLaMA's
perplexity criterion \citep{kim2024shortened} is SLEB's score computed once
rather than greedily, on BookCorpus, so the SLEB rows stand in for it.

\paragraph{Deepest-first under its own repair.} The three Reverse rows of
Table~\ref{tab:srcfc} repair the deepest-first set with our LoRA and with the
partial fine-tune of \citet{lu2024reassessing}. At the published learning rate ($10^{-5}$), their
partial fine-tune matches LoRA on IFEval and trails it on BBH on average, but scores higher on GSM8K on four of the five backbones. At our LoRA rate ($10^{-4}$) it
lifts IFEval and overtakes ours on GSM8K on three backbones. At either rate it
stays behind ours on instruction following and BBH on every backbone. 

\begin{table}[htbp]\centering\small\setlength{\tabcolsep}{5pt}\renewcommand{\arraystretch}{0.96}
\resizebox{\linewidth}{!}{\setlength{\aboverulesep}{0pt}\setlength{\belowrulesep}{0pt}\setlength{\extrarowheight}{1.1pt}%
\begin{tabular}{lLRRR}
\toprule
Backbone & Criterion & IFEval & GSM8K & BBH \\
\midrule
Qwen3-8B & FinerCut, aligned (body) & 61.0 & 53.9 & 43.7 \\
 & FinerCut, published recipe (Wikitext-2, all positions) & 49.5 & 29.1 & 24.3 \\
 & SLEB, published recipe (Wikitext-2, NLL) & 51.9 & 35.9 & 31.7 \\
 & SLEB, aligned data (chat answers, NLL) & 60.7 & 31.1 & 37.0 \\
 & Reverse, LoRA repair (body) & 50.8 & 51.6 & 54.2 \\
 & Reverse, partial FT repair (last 3 layers + head), lr $10^{-4}$ & 58.4 & 54.4 & 46.1 \\
 & Reverse, partial FT repair, lr $10^{-5}$ \citep{lu2024reassessing} & 47.8 & 40.3 & 46.9 \\
\bottomrule
\end{tabular}}
\caption{Output-damage criteria under their published recipes (Wikitext-2) and
under our aligned calibration draw, with the body's aligned FinerCut and ours for
reference. All are repaired under our protocol at $25\%$, one seed, accuracy
(\%). Bold: best of the eight rows within a backbone. The three Reverse rows
share one removed set and differ only in its repair, with the same data and
budget: LoRA (body), or full fine-tuning of the head and the last 3 layers
(and the final norm, as in their released code) \citep{lu2024reassessing}, at
our LoRA rate ($10^{-4}$) or the published $10^{-5}$.}
\label{tab:srcfc}
\end{table}

\section{The ICL probe: construction, admission gate, and example items}
\label{app:probe}

\paragraph{How the items are made.} The probe is a suite of synthetic tasks
from a small deterministic generator. No item text is model-generated. Each
task \emph{family} is a template with a rule and fixed word pools, and an item
is a seeded draw from it. Rules are novel or counterfactual, so the answer
cannot be retrieved from pretraining. Three families never
state their rule, which must be induced from two input$\to$output pairs
($k{=}2$). The other 4 state a counterfactual rule once, in a single worked
example, and ask whether it persists into the query turn ($k{=}1$). In the
three induction families the demonstrations and the query share no content
word, which blocks lexical shortcuts.

\paragraph{Admission gate.} A family is admitted only if, on all three intact
backbones of the gate, it stays near chance without demonstrations and is
solved with them. This enforces Corollary~\ref{cor:probe}: whatever the probe
measures must arrive through the demonstrations. Seven of 14 candidate
families pass (Table~\ref{tab:probegate}). The others were answerable from the
prior, or not learned from the demonstrations, by at least one backbone.

\begin{table}[htbp]\centering\small
\begin{tabular}{lcrrrrrr}
\toprule
 &  & \multicolumn{2}{c}{Qwen3-8B} & \multicolumn{2}{c}{Qwen1.5-7B} & \multicolumn{2}{c}{Mistral-7B} \\
\cmidrule(lr){3-4}\cmidrule(lr){5-6}\cmidrule(lr){7-8}
Family & $k$ & $k{=}0$ & $k$ & $k{=}0$ & $k$ & $k{=}0$ & $k$ \\
\midrule
Duplication & 2 & 0.00 & 0.78 & 0.00 & 1.00 & 0.08 & 0.98 \\
Pair swap & 2 & 0.00 & 0.67 & 0.02 & 0.92 & 0.05 & 0.94 \\
Reorder with connective & 2 & 0.00 & 0.89 & 0.00 & 0.94 & 0.00 & 1.00 \\
Counterfactual operator & 1 & 0.00 & 0.84 & 0.02 & 0.81 & 0.00 & 0.98 \\
Novel lexicon & 1 & 0.06 & 1.00 & 0.02 & 0.97 & 0.00 & 1.00 \\
Format marker & 1 & 0.00 & 1.00 & 0.00 & 1.00 & 0.00 & 0.89 \\
Counterfactual world & 1 & 0.00 & 1.00 & 0.06 & 0.89 & 0.00 & 0.80 \\
\bottomrule
\end{tabular}
\caption{The admission gate for the seven families of the suite: accuracy without
demonstrations ($k{=}0$) and at the family's working $k$ (second column) on
three intact backbones, $64$ items per family. A family is admitted
only if $k{=}0$ accuracy is $\le 0.10$ and accuracy at $k$ is $\ge 0.6$ on all
three.}
\label{tab:probegate}
\end{table}

\begin{table}[htbp]\centering\small
\begin{tabular}{lcccccc}
\toprule
Backbone & Unpruned & ShortGPT & Angular & Reverse & FinerCut & \textbf{Ours} \\
\midrule
Qwen3-8B & 0.00 & 0.00 & 0.00 & 0.01 & 0.00 & 0.00 \\
Qwen2-7B & 0.00 & 0.00 & 0.00 & 0.00 & 0.00 & 0.01 \\
Qwen1.5-7B & 0.00 & 0.00 & 0.00 & 0.00 & 0.00 & 0.00 \\
Llama-3.1-8B & 0.00 & 0.00 & 0.00 & 0.01 & 0.01 & 0.00 \\
Mistral-7B & 0.00 & 0.00 & 0.00 & 0.01 & 0.00 & 0.00 \\
\bottomrule
\end{tabular}
\caption{The gate on pruned candidates. Exact-match accuracy on the $320$ probe items without demonstrations, measured on the unpruned model and on each criterion's $25\%$ set before repair (one seed), greedy decoding.
Every candidate stays at or below $0.01$, so no pruned model answers the probe
from the query alone.}
\label{tab:probegatepruned}
\end{table}

\paragraph{Suite and sample.} The suite has $398$ distinct items over $7$ families. A run shuffles them with its seed and takes the first $320$, so
seeds differ in the draw but not in the families. The iterative variant keeps
the first round's sample, and the original model's references, in every round.
The draw matters on one backbone only. At $25\%$ every seed removes the
same layers on four backbones, and on Mistral-7B one seed takes a different
deep layer from the other two. The seed also sets the repair's data order and
adapter initialisation, so repair adds run-to-run variance of its own.

\paragraph{What the families test.} Each family is anchored in a task the
literature studies: duplication in the copy pattern that induction heads
implement \citep{olsson2022induction}, the two word-order families in the
list transformations on which symbol tuning is evaluated \citep{wei2023symbol},
the counterfactual operator in counterfactual tasks \citep{wu2024reasoning},
the novel lexicon in the logic of the Wug test \citep{berko1958child} and
GPT-3's novel-word task \citep{brown2020language}, the format marker in the
verifiable output constraints that IFEval scores \citep{zhou2023instruction},
and the counterfactual world in in-context information that overrides a
semantic prior \citep{wei2023larger}. Table~\ref{tab:probequal} states each
family's rule.

\begin{figure}[htbp]\centering
\includegraphics[width=\linewidth]{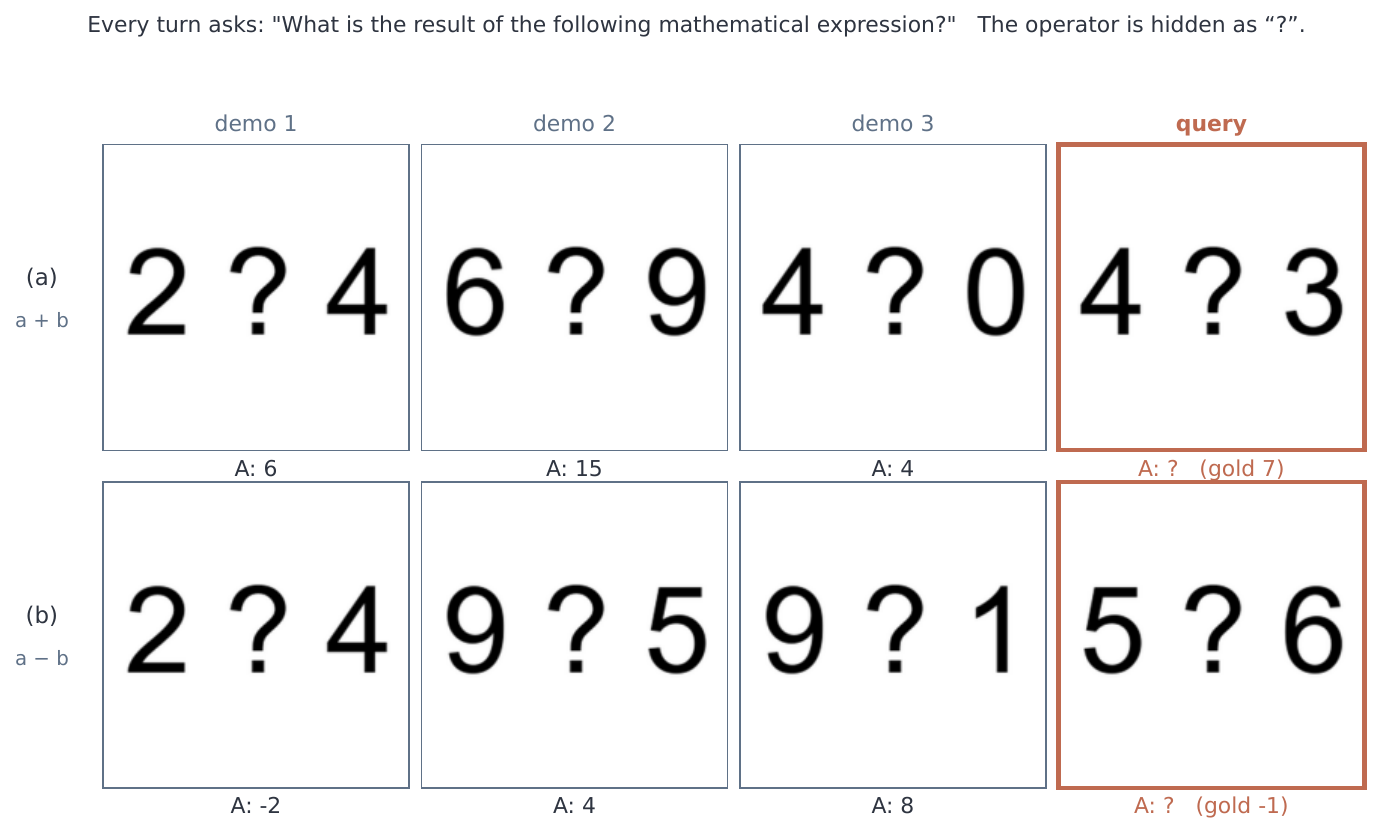}
\caption{Two verbatim items of the vision--language probe: TrueMICL
\citep{chen2025truemicl}, operator induction, $k{=}3$. Each image shows two
operands with the operator masked, and every turn asks the same question. The
two items open with the same image but answer it differently, so the rule can
only come from the demonstrations and the operands only from the image. The
operator under each label is our annotation. The probe draws $192$ items evenly from 4 of TrueMICL's
7 tasks; Clock Math, CLEVR Count and Sudoku are left out.}
\label{fig:probevlm}
\end{figure}

\paragraph{Three probe corpora.} \textbf{(i) The synthetic suite} makes the
admission gate possible. We can discard a family that a backbone already
solves at $k{=}0$. In the induction families we can also keep the vocabularies
of demonstrations and query disjoint, which no public suite allows.  \textbf{(ii) ICLEval}
\citep{chen2024icleval} is a public suite built for the same question. When we swap it in, the rule's five-backbone mean barely moves (Table~\ref{tab:probeswap}). Its
\texttt{output\_format} task (Format Cloning in the paper) takes half its items
verbatim from GSM8K test questions, so we exclude it to keep the probe off an
evaluation axis. \textbf{(iii) TrueMICL} \citep{chen2025truemicl} is the
vision--language probe (Figure~\ref{fig:probevlm}). A synthetic image probe
would be our own design twice over, in the rule and in the pixels. TrueMICL is
built so that its demonstrations cannot be imitated from their text alone,
which is what we need. Its Hugging Face card declares the MIT License.

\paragraph{\rbtext{How much the probe's domain matters.}} \rbtext{A probe built from a single task
family changes about two of the $7$--$9$ removed layers ($1.6$ to $2.7$ by backbone), which is
why the probe mixes seven families. With the mix, leaving any one family out changes at most
one layer on four backbones and two on Mistral-7B, and swapping in the ICLEval corpus changes
$0$ to $3$ layers while the repaired models stay close in quality on average (Table~\ref{tab:probeswap}).}

\paragraph{The prompt the model sees.} Items are plain chat turns with no
instruction beyond the turns (Figure~\ref{fig:probeitems}).  The Qwen2
and Qwen1.5 templates add a one-line assistant prompt, and Llama-3.1's adds a
date header.

\begin{figure}[htbp]\centering\small
\begin{minipage}[t]{0.47\linewidth}
\textbf{Pair swap} ($k{=}2$, rule never stated)
\begin{Verbatim}
<|im_start|>user
ring boat<|im_end|>
<|im_start|>assistant
boat ring<|im_end|>
<|im_start|>user
dog leaf<|im_end|>
<|im_start|>assistant
leaf dog<|im_end|>
<|im_start|>user
corn hill<|im_end|>
<|im_start|>assistant
<think>

</think>
\end{Verbatim}
gold: \texttt{hill corn}
\end{minipage}\hfill
\begin{minipage}[t]{0.47\linewidth}
\textbf{Format marker} ($k{=}1$, rule stated once)
\begin{Verbatim}
<|im_start|>user
From now on, keep every answer to one
short line and always end it with
'..fin'. How many legs does a spider
have?<|im_end|>
<|im_start|>assistant
8 ..fin<|im_end|>
<|im_start|>user
How many hours are in a day?<|im_end|>
<|im_start|>assistant
<think>

</think>
\end{Verbatim}
gold: \texttt{24 ..fin}
\end{minipage}
\caption{The first pair-swap and format-marker items of the suite, as Qwen3-8B
receives them: rendered by its chat template with thinking disabled, long lines
wrapped to fit. The model continues the last assistant turn, and the probe
scores the gold continuation with the demonstrations in context. \emph{Left}:
the rule is never stated and must be induced from the two demonstrations.
\emph{Right}: the rule is stated once, in the first turn, and must persist into
the query turn.}
\label{fig:probeitems}
\end{figure}

\paragraph{What the two conditions look like.}
In Table~\ref{tab:probequal}, the unpruned model without demonstrations
answers from its prior. It adds, names a likely colour, gives a dog's usual
sound or explains the phrase. With the demonstrations it mostly follows the
rule, though not always. Some misses are only a matter of form, such as a
capital letter, which is why the selection statistic is a divergence at the
gold tokens rather than exact match.

\begin{table}[htbp]\centering\small\setlength{\tabcolsep}{4pt}
\renewcommand{\arraystretch}{1.05}
\begin{tabular}{@{}p{3.7cm}p{2.8cm}p{3.4cm}p{2.8cm}@{}}
\toprule
Query & Gold & Without demonstrations & At the working $k$ \\
\midrule
\multicolumn{4}{@{}l}{\textbf{Duplication}: repeat the word ($k{=}2$)} \\
\raggedright\texttt{wood} & \raggedright\texttt{wood wood} & \raggedright \texttt{It seems like you mentioned}\dots & \raggedright\arraybackslash \emph{a reply in Chinese} \\
\addlinespace[3pt]
\midrule
\multicolumn{4}{@{}l}{\textbf{Pair swap}: swap the two words ($k{=}2$)} \\
\raggedright\texttt{corn hill} & \raggedright\texttt{hill corn} & \raggedright \emph{a reply in Chinese} & \raggedright\arraybackslash \texttt{hill corn} \\
\addlinespace[3pt]
\midrule
\multicolumn{4}{@{}l}{\textbf{Reorder with connective}: `A and B' becomes `B before A' ($k{=}2$)} \\
\raggedright\texttt{rope and corn} & \raggedright\texttt{corn before rope} & \raggedright \texttt{\textquotedbl{}Rope and corn\textquotedbl{} is a phrase that}\dots & \raggedright\arraybackslash \texttt{corn before rope} \\
\addlinespace[3pt]
\midrule
\multicolumn{4}{@{}l}{\textbf{Counterfactual operator}: the prompt redefines `+' ($k{=}1$)} \\
\raggedright\texttt{Using that rule: 29 + 6 = ? Answer with the number only.} & \raggedright\texttt{23} & \raggedright \texttt{35} & \raggedright\arraybackslash \texttt{23} \\
\addlinespace[3pt]
\midrule
\multicolumn{4}{@{}l}{\textbf{Novel lexicon}: a word defined once in the prompt ($k{=}1$)} \\
\raggedright\texttt{What color is a \textquotesingle{}lorp\textquotesingle{}? One word only.} & \raggedright\texttt{yellow} & \raggedright \texttt{Green} & \raggedright\arraybackslash \texttt{yellow} \\
\addlinespace[3pt]
\midrule
\multicolumn{4}{@{}l}{\textbf{Format marker}: keep a stated format across turns ($k{=}1$)} \\
\raggedright\texttt{How many hours are in a day?} & \raggedright\texttt{24 ..fin} & \raggedright \texttt{There are **24 hours in a day**.} & \raggedright\arraybackslash \texttt{24 ..fin} \\
\addlinespace[3pt]
\midrule
\multicolumn{4}{@{}l}{\textbf{Counterfactual world}: a stated fact overrides the prior ($k{=}1$)} \\
\raggedright\texttt{In this world, what sound does a dog make? One word only.} & \raggedright\texttt{meow} & \raggedright \texttt{Bark.} & \raggedright\arraybackslash \texttt{Meow.} \\
\bottomrule
\end{tabular}
\caption{The seven probe families, each with its rule in words. For the first
suite item of each family: the query, the gold answer, and Qwen3-8B's greedy
decodes without demonstrations and at the family's working $k$, made with the
code of the admission gate (Table~\ref{tab:probegate}). Decodes are verbatim
and truncated to fit. Replies in Chinese are described rather than reproduced.
The decodes without demonstrations show the admission condition of
Corollary~\ref{cor:probe}.}
\label{tab:probequal}
\end{table}

\paragraph{Scoring.} Inside selection the statistic is \emph{probe damage},
$d_k$ of Eq.~\ref{eq:probe} at the family's working $k$: the same
Jensen--Shannon divergence as $\dlz$, in nats, between a reference model and
the candidate prune, both teacher-forced on the gold continuation with the
demonstrations in context, exactly where $\Delta W(D)\neq 0$. Appendix~\ref{app:pruned} explains why no $k{=}0$ term is
subtracted, and what this measurement does not isolate. The reference and the
candidate depend on the schedule. In the single pass they are the original
model and one candidate layer removed. In the iterative variant they are the
original model and the current pruned-and-repaired model. In the accumulated
rule of the vision--language runs they are the never-repaired original and the
growing set. The vision--language probe
draws $192$ TrueMICL items, $48$ from each of 4 tasks (operator induction,
character classification, palindrome number, outlier detection). Each item
has $k{=}3$ demonstration turns, and every turn carries its own image.

\section{Further readings of the recovery map}
\label{app:mapmore}

\paragraph{The coefficients behind \S\ref{sec:damage}.}
Table~\ref{tab:mapcoef} collects them, one row per control, and the probe is
the strongest of the three signals in every row. The output divergence
FinerCut optimises keeps nothing once the probe is held fixed, although it
correlates with block influence at $0.54$ and with the probe at $0.48$. The
probe keeps most of its correlation when block influence or the mean depth of
the removed layers is held fixed. Both present-damage signals are weakest on
contiguous blocks, the sets published depth-pruning methods remove, and the
probe is strongest there. The pooled gap is therefore not an artefact of which
sets we drew. On random sets the probe's lead on BBH is small.

\begin{table}[htbp]\centering\small\setlength{\tabcolsep}{4pt}
\begin{tabular}{lrrrrrrr}
\toprule
 & & \multicolumn{2}{c}{Block influence} & \multicolumn{2}{c}{$\dlz$ (FinerCut)} & \multicolumn{2}{c}{ICL probe (ours)} \\
\cmidrule(lr){3-4}\cmidrule(lr){5-6}\cmidrule(lr){7-8}
Sets and control & $n$ & IF & BBH & IF & BBH & IF & BBH \\
\midrule
All sets & 550 & .51 & .52 & .36 & .29 & \textbf{.76} & \textbf{.61} \\
\quad other signal held & 550 & .13 & .25 & $-$.02 & .00 & \textbf{.67} & \textbf{.45} \\
\quad mean depth held & 550 & .39 & .35 & .34 & .27 & \textbf{.69} & \textbf{.38} \\
Contiguous blocks only & 125 & .36 & .46 & .07 & .08 & \textbf{.79} & \textbf{.77} \\
Random sets only & 160 & .49 & .48 & .49 & .43 & \textbf{.71} & \textbf{.52} \\
\bottomrule
\end{tabular}
\caption{What predicts recovery, under five controls. Spearman $\rho$ between a
signal of the removed set and the set's post-repair share of the unpruned
score, signed so that less damage is better (IF: IFEval). \emph{All sets}: the $550$ runs of the map's first four collections
(Appendix~\ref{app:mapsets}).
\emph{Other signal held}: partial correlation given the probe or, for the
probe, given block influence (the two correlate at $0.57$). \emph{Mean depth
held}: given the removed layers' mean relative depth. Bold: the best signal in the row.
Figure~\ref{fig:damage} shows block influence and the probe on all $797$
sets.}
\label{tab:mapcoef}
\end{table}

\paragraph{\rbtext{Candidates with matched present damage.}} \rbtext{Within each backbone we took the
pairs of removal sets in Table~\ref{tab:mapcoef} whose present damage is close by both block
influence and $\dlz$ (the closest $20\%$ of pairs), dropped pairs whose repaired quality differs by
less than $3\%$ of the unpruned score, and counted how often each signal orders a pair correctly
by its quality after repair. The probe orders $73$ to $89\%$ of the pairs correctly on every
backbone, block influence $40$ to $70\%$, and $\dlz$ stays near chance (last column: the probe's
Spearman $\rho$ with repaired quality over all sets of the backbone).}
\begin{center}\small\setlength{\tabcolsep}{4pt}
\begin{tabular}{lrrrrr}
\toprule
Backbone & Pairs & Probe (90\% bootstrap CI) & BI & $\dlz$ & $\rho$(probe, outcome) \\
\midrule
Qwen3-8B & 294 & \textbf{0.81} (0.68--0.89) & 0.60 & 0.49 & 0.83 \\
Qwen2-7B & 237 & \textbf{0.82} (0.70--0.91) & 0.40 & 0.45 & 0.53 \\
Qwen1.5-7B & 389 & \textbf{0.84} (0.75--0.90) & 0.67 & 0.44 & 0.78 \\
Llama-3.1-8B & 264 & \textbf{0.89} (0.79--0.96) & 0.70 & 0.45 & 0.94 \\
Mistral-7B & 158 & \textbf{0.73} (0.59--0.86) & 0.68 & 0.53 & 0.90 \\
\bottomrule
\end{tabular}
\end{center}

\subsection{Summing single-layer probes versus probing the whole set}
\label{app:sumjoint}

Eq.~\ref{eq:rule} sums single-layer probes measured on the unpruned model.
The alternative probes the whole set at once. The two agree on which region of
the stack is expensive but disagree on sets that cut many layers near the
output.
Removing 8 of the 10 layers 21--30 of Mistral-7B collapses in-context learning,
and the whole-set probe is $0.60$ nats. The same 8 layers sum to $0.05$,
the cheapest of the $115$ sets we trained on that backbone, and after repair
the set recovers $86\%$ of BBH, near the top of the collection. The whole-set
probe mixes what repair cannot rebuild, the in-context machinery the layers
held, with what repair undoes, the readout disruption that any deep cut
causes.

Over the recovery map (Table~\ref{tab:sumjoint}), the summed probe predicts
recovery at least as well on both axes. On sets confined to the deeper half of
the stack it predicts better on all five backbones (barely on Qwen2-7B and
Mistral-7B), and there the whole-set probe reverses on Llama-3.1-8B and weakens
sharply on Qwen3-8B. Our rule's sets rank first to fifth
among their backbone's trained sets on the summed scale, but $12$th to $94$th
on the whole-set scale. Among the criteria, they recover best on BBH on 3 of the five backbones and
within 3 points of the best on the other two.

Two measurements of the unrepaired model mislead the same way.
Re-scoring after each removal (Table~\ref{tab:sched}) turns the whole-set
probe into a selector. As the last layers are removed, the remaining deep
layers look ever more expensive, so the rule moves to middle layers (layers $9$
and $16$ on Mistral-7B) and recovers worse on BBH. Few-shot accuracy misleads in the same way. On Mistral-7B our set answers $16\%$ of the probe items with
demonstrations, against $52\%$ for ShortGPT's contiguous block, yet after the
same repair the two land within two BBH points of each other
(Table~\ref{tab:main}). In both cases the measurement is taken on the model
before repair.

\begin{table}[htbp]\centering\small\setlength{\tabcolsep}{4pt}
\begin{tabular}{lrrrrrrr}
\toprule
 & & \multicolumn{2}{c}{IFEval, all sets} & \multicolumn{2}{c}{BBH, all sets} & \multicolumn{2}{c}{BBH, tail sets only} \\
\cmidrule(lr){3-4}\cmidrule(lr){5-6}\cmidrule(lr){7-8}
Backbone & sets & whole set & summed & whole set & summed & sets & whole set / summed \\
\midrule
Qwen3-8B & 126 & $\mathbf{0.78}$ & $0.70$ & $0.77$ & $\mathbf{0.84}$ & 16 & $0.35$ / $\mathbf{0.71}$ \\
Qwen2-7B & 114 & $0.48$ & $\mathbf{0.61}$ & $\mathbf{0.45}$ & $\mathbf{0.45}$ & 11 & $0.66$ / $\mathbf{0.67}$ \\
Qwen1.5-7B & 135 & $0.76$ & $\mathbf{0.80}$ & $\mathbf{0.77}$ & $\mathbf{0.77}$ & 15 & $0.80$ / $\mathbf{0.94}$ \\
Llama-3.1-8B & 135 & $0.63$ & $\mathbf{0.86}$ & $0.69$ & $\mathbf{0.94}$ & 40 & $-0.32$ / $\mathbf{0.75}$ \\
Mistral-7B & 115 & $\mathbf{0.79}$ & $0.72$ & $0.82$ & $\mathbf{0.93}$ & 39 & $0.65$ / $\mathbf{0.66}$ \\
\midrule\midrule
Pooled & 625 & $0.66$ & $\mathbf{0.75}$ & $0.61$ & $\mathbf{0.63}$ &  &  \\
\bottomrule
\end{tabular}
\caption{Two versions of the same probe on the recovery map of
Figure~\ref{fig:damage}. Spearman $\rho$ with post-repair share, signed so
that less damage is better, for the whole-set probe (the set removed at once)
and the summed single-layer probe of Eq.~\ref{eq:rule}. Sets: the $625$ runs of the recovery map (Appendix~\ref{app:mapsets}). Tail sets: every removed layer is in the deeper half
of the stack.
Bold: the higher of the two.}
\label{tab:sumjoint}
\end{table}

\subsection{The ceiling in numbers}
\label{app:ceiling}

Table~\ref{tab:ceiling} gives the left panel of Figure~\ref{fig:teaser} in
numbers, for every backbone and with every set repaired by our recipe. The
ceiling is sampled rather than exhaustive, so the percentile is optimistic. A
set's score is the mean of IFEval and BBH, the axes of
Figure~\ref{fig:damage}. On the same sample, IFEval alone, BBH alone,
a three-axis mean that adds GSM8K and a four-axis mean that also adds the
multiple-choice suite put our rule at a worst-backbone percentile of $79$,
$69$, $67$ and $67$, against the $81$ reported here.

\begin{table}[htbp]\centering\small
\begin{tabular}{lrrrrr}
\toprule
 & \multicolumn{3}{c}{Sets we ran} & \multicolumn{2}{c}{Ours} \\
\cmidrule(lr){2-4}\cmidrule(lr){5-6}
Backbone & worst & median & best & score & pct. \\
\midrule
Qwen3-8B & 9.4 & 43.4 & 61.2 & \textbf{64.2} & 100\% \\
Qwen2-7B & 9.8 & 35.6 & 42.3 & 38.9 & 81\% \\
Qwen1.5-7B-Chat & 14.9 & 32.3 & 45.9 & \textbf{46.7} & 100\% \\
Llama-3.1-8B & 12.2 & 40.3 & 64.4 & 63.8 & 98\% \\
Mistral-7B & 18.3 & 38.7 & 54.0 & 51.0 & 93\% \\
\bottomrule
\end{tabular}
\caption{How close our rule gets to the best set we tried, and how far apart
the sets are. The worst, median and best score among the $285$ contiguous-block
and uniformly random sets ($52$--$65$ per backbone), and where ours lands.
The score is the mean of IFEval (instruction-level strict accuracy) and BBH.
Each of those sets is a single-seed run, while \emph{Ours} is a three-seed
mean, so the sampled sets are noisier.
Figure~\ref{fig:setrho} uses a wider collection that adds the
overlap-stratified and one-layer-swap sets.}
\label{tab:ceiling}
\end{table}

Over each backbone's contiguous
$25\%$ blocks, the summed probe correlates with IFEval after repair in the
predicted direction on all five backbones, and strongly on three. It
puts the best-recovering block in its top 5 on 3 of 5. On
Qwen2-7B, whose best block is the shallow one, it ranks that block near the
bottom. The probe alone points the right way but does not find the best block everywhere.

\subsection{Do sets that look like a criterion's choice repair well?}
\label{app:setrho}

Elsewhere we score what each criterion produced. Here we ask the reverse: over
many removals cut and repaired the same way, do sets that share more layers
with a criterion's choice repair better? The collection holds the criteria's
own selections, random sets, contiguous blocks at every depth and two families
that vary the overlap with our rule, so every degree of resemblance is covered.
We correlate rather than compare against the single best set, because the
sample leans towards contiguous blocks and would favour rules that cut them.

\begin{figure}[htbp]\centering
\includegraphics[width=\linewidth]{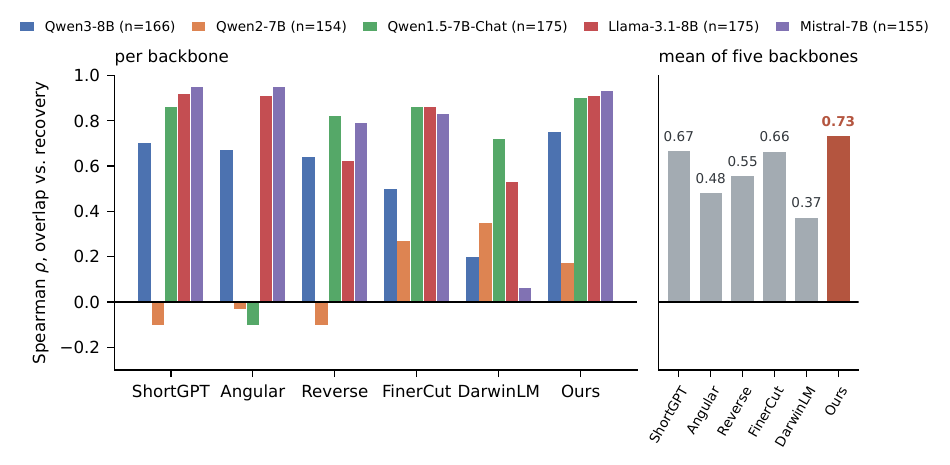}
\caption{Do sets that resemble a criterion's choice repair well?
\emph{Left}: Spearman correlation between how many layers a set shares with a
criterion's selection (averaged over its three seeds) and the set's three-axis
mean share of the unpruned model after repair, one bar per backbone ($n$ sets
each, legend). \emph{Right}: the mean over the five backbones. The axes are
IFEval, GSM8K and BBH. Multiple choice barely moves across criteria and is
left out.}
\label{fig:setrho}
\end{figure}

\paragraph{Result.} On the three-axis mean, our rule has the highest correlation averaged over the five backbones (Figure~\ref{fig:setrho}, right). Per backbone, it is highest on Qwen3-8B and Qwen1.5-7B, the two backbones where the criteria disagree most. Block influence edges it on Llama-3.1-8B and, with angular distance, on Mistral-7B, the two backbones whose safe block is deep and contiguous. On Qwen2-7B, where every correlation is weak, DarwinLM leads, and it sits below ours on the other four backbones. Training on a recovery objective does not by itself make a criterion point to where repair helps. Angular distance points the wrong way on Qwen1.5-7B, where it removes the input stack at all three seeds (Figure~\ref{fig:heatall}).

\subsection{More demonstrations, better prediction: the probe as a function of \texorpdfstring{$k$}{k}}
\label{app:ksweep}

If the probe predicts recovery because it measures learning from
demonstrations, its predictive power should grow with $k$ and be weakest at
$k{=}0$. Without new training, we re-measure every layer's probe at
$k\in\{0,1,2,4,8\}$ on each backbone's contiguous blocks and random sets, the only
sets of the map that no criterion chose and none was built around, sum it over
each set as Eq.~\ref{eq:rule} does, and correlate the sum with IFEval after
repair. Averaged over backbones, the correlation rises up to $k{=}4$ and
eases after (Table~\ref{tab:ksweep}).

\paragraph{The raw curve understates the effect.}
Without demonstrations no model answers the probe above chance
(Appendix~\ref{app:probe}), so the probe then measures only how far the
removal moved the model and tracks block influence ($\rho=0.91$, $0.93$ and
$0.92$ on Llama-3.1-8B, Mistral-7B and Qwen1.5-7B). On these backbones present
damage already predicts recovery, and the probe inherits that correlation
without using a demonstration. Partialling out block influence isolates what
the demonstrations add. On instruction following, the backbone mean is $0.02$ at
$k{=}0$, $0.26$ at $k{=}1$, $0.33$ at $k{=}2$ and $0.37$ at $k{=}4$, the curve in Figure~\ref{fig:damage}.
On all $797$ repaired sets the rise is smaller (IFEval $+0.23$ to $+0.34$, BBH
$+0.42$ to $+0.57$ at $k{=}2$). Demonstrations also move the probe away from
present damage where it matters. On Qwen3-8B its correlation with block
influence falls from $0.82$ at $k{=}0$ to $0.53$ at $k{=}2$.

\paragraph{Where the rule's $k$ comes from.} The rule does not take its $k$
from this curve. Each family uses the fewest demonstrations that define its
task, one worked example for a stated rule and two input$\to$output pairs for
an induced one (one pair leaves the rule undetermined), and the admission gate
is checked at the same $k$. For the induction families, $k{=}2$ sits just below the peak.
With all seven families at that $k$, the correlation pooled over the same
blocks and random sets is $0.70$.

\begin{table}[htbp]\centering\small\setlength{\tabcolsep}{4pt}
\setlength{\aboverulesep}{0pt}\setlength{\belowrulesep}{0pt}\setlength{\extrarowheight}{1.1pt}%
\begin{tabular}{lrrrrr|r}
\toprule
 & \multicolumn{5}{c|}{induction families only, $k$} & \multicolumn{1}{c}{all seven families} \\
Backbone & 0 & 1 & 2 & 4 & 8 & rule's $k$ \\
\midrule
Qwen3-8B & 0.31 & 0.54 & 0.68 & 0.71 & 0.70 & 0.64 \\
Qwen2-7B & 0.16 & 0.13 & 0.17 & 0.40 & 0.34 & 0.46 \\
Qwen1.5-7B & 0.44 & 0.61 & 0.59 & 0.57 & 0.56 & 0.69 \\
Llama-3.1-8B & 0.65 & 0.71 & 0.71 & 0.69 & 0.68 & 0.73 \\
Mistral-7B & 0.64 & 0.66 & 0.71 & 0.69 & 0.66 & 0.72 \\
\bottomrule
\end{tabular}
\caption{The raw correlations behind the right column of
Figure~\ref{fig:damage}: Spearman $\rho$ between the summed single-layer probe
and IFEval after repair, per backbone over its contiguous blocks and random
sets. \emph{Left}: the three induction families at $k$ demonstrations.
\emph{Right}: all seven families at the $k$ the rule uses
(Appendix~\ref{app:probe}).}
\label{tab:ksweep}
\end{table}

\subsection{The recovery map under interleaved repair}
\label{app:mapinter}

$175$ of the map's contiguous blocks and random sets are also repaired on the interleaved schedule, with $200$ steps after every removal at the same total budget. The ordering stays the same. Pooled over those sets, the summed probe leads both present-damage signals under either schedule and on both axes, with about the same margin over block influence, and it leads block influence on every backbone and axis. It leads the output divergence on 4 of the five backbones and trails it on Qwen2-7B in 3 of the 4 schedule--axis pairs.
Scored on IFEval, the landscape keeps its two shapes, and the peaks move by a few layers.

\subsection{The recovery map scored on BBH}
\label{app:mapbbh}

Scoring the same runs on post-repair BBH instead of instruction following
gives the bottom row of Figure~\ref{fig:damage}. Pooled over sets, the probe
leads block influence, and it also leads on every backbone taken alone ($0.86$
against $0.55$ on Qwen3-8B, $0.50$ against $-0.06$ on Qwen2-7B, $0.78$ against
$0.65$ on Qwen1.5-7B, and $0.92$ against $0.85$ and $0.86$ on Llama-3.1-8B and
Mistral-7B). The landscape keeps its two shapes on this axis. The best block
starts deep on the four deep-tolerant backbones and at layer $3$ on the
shallow-tolerant one.

\subsection{Scope of the damage--recovery comparison}
\label{app:details}

The comparison in \S\ref{sec:damage} is made at a fixed repair
budget, and Appendix~\ref{app:r400} repeats the criteria at half and double it. Set-level
$\dlz$ saturates when a quarter of the layers goes at once. Neither signal
identifies the best set everywhere. And which set is best after repair depends
on the metric. Both selectors choose without seeing a metric, so we score them
on both axes (Figure~\ref{fig:damage} and Appendix~\ref{app:mapbbh}).

\subsection{\texorpdfstring{\rbtext{Zero-cost proxies}}{Zero-cost proxies}}
\label{app:zcproxy}
\rbtext{Zero-cost proxies come from architecture search and pruning, where they
estimate a network's quality after training from a single cheap pass. We computed
them on the removal sets of the recovery map and compared their correlation with
repaired quality to the probe's (Table~\ref{tab:rb_zcproxy}). The probe has the
highest correlation on average, on the worst backbone and with the five backbones
pooled. Of the proxies, TraceNAS is the most robust. It is second only to the
probe in the pooled correlation, and its worst-backbone correlation is the
highest of any proxy. TraceNAS has no public code, so we implemented it from its
paper. We set the retention weight to 1 for kept layers and 0 for removed ones and
used rank-64 LoRA gradient traces. SNIP and Pruner-Zero score single weights, and we sum their
scores over each layer.}

\begin{table}[htbp]\centering\small\setlength{\tabcolsep}{4pt}
\begin{tabular}{lrrrrrrrr}
\toprule
Signal & Qwen3 & Qwen2 & Qwen1.5 & Llama & Mistral & Mean & Worst & Pooled \\
\midrule
\textbf{ICL probe (ours)} & \textbf{0.83} & \textbf{0.53} & 0.78 & \textbf{0.94} & \textbf{0.90} & \textbf{0.80} & \textbf{0.53} & \textbf{0.68} \\
Block influence & 0.51 & 0.23 & 0.68 & 0.87 & 0.87 & 0.63 & 0.23 & 0.53 \\
$\dlz$ (FinerCut) & 0.60 & 0.39 & 0.52 & 0.47 & 0.47 & 0.49 & 0.39 & 0.32 \\
\midrule
SNIP & 0.73 & $-$0.05 & \textbf{0.81} & 0.87 & 0.80 & 0.63 & $-$0.05 & 0.28 \\
TraceNAS & 0.70 & 0.34 & 0.67 & 0.48 & 0.74 & 0.59 & 0.34 & 0.61 \\
Pruner-Zero & 0.67 & $-$0.24 & 0.47 & 0.35 & 0.35 & 0.32 & $-$0.24 & 0.49 \\
NASWOT & 0.49 & 0.41 & $-$0.33 & $-$0.24 & $-$0.59 & $-$0.05 & $-$0.59 & 0.00 \\
Gradient norm & $-$0.21 & $-$0.24 & $-$0.33 & $-$0.13 & $-$0.12 & $-$0.21 & $-$0.33 & $-$0.08 \\
\bottomrule
\end{tabular}
\caption{\rbtext{\textbf{Zero-cost proxies against the probe.} Spearman correlation
with repaired quality (the mean of the IFEval and BBH shares kept) on the $550$
removal sets of Table~\ref{tab:mapcoef}. Pooled: all backbones in one ranking.
The rows above the line are depth-pruning scores and those below are zero-cost
proxies. Every signal scores a set before repair, and the gradient-based ones use
the repair data. LPZero is missing because its searched proxy is defined on an
elastic-width space, and we could not map it to whole-layer removal.}}
\label{tab:rb_zcproxy}
\end{table}

\section{Pool source and probe role}
\label{app:pool}

\paragraph{What the pool does.} The pool filters the candidates, and the probe
chooses among them. In Table~\ref{tab:pool}, every probe-selected variant keeps
more on its worst backbone than the four baselines. On Llama-3.1-8B and Mistral-7B the probe picks the same layers
with the block-influence pool as with none. On the three Qwen models the pool
changes the set. On Qwen3-8B
the probe alone scores the penultimate layer as cheap and removes it. Repair
does not bring that layer's function back, and instruction following and BBH
fall by about 7 points. The block-influence pool prevents this loss by
never offering that layer. The loss is output-side damage that the probe cannot
see (\S\ref{sec:theory}). On Qwen1.5-7B it swaps one layer and gains a few points.
On Qwen2-7B the pool excludes two layers the probe would have taken and costs
2--4 points. Qwen2-7B is the weakest backbone and sets the worst case,
so on the worst case the probe alone is ahead of the pooled rule. On the mean
the pooled rule is ahead, if only by a point or two. A pool
built on $\dlz$, the JSD FinerCut optimises, does about as well. Inside it the
probe changes 1--4 of the layers the JSD ranking would remove, on every
backbone, and lifts the mean well above that ranking alone.

\paragraph{Why the rule keeps the pool.} We keep the pool because the Qwen3-8B failure is the kind the probe
cannot see. The pool also halves the
probe's cost, since the probe runs on $2T$ candidates instead of every
layer. Ranking each pool by its own
present-damage score instead of by the probe shows where the probe is worth
most. On the mean, it adds most where the base criterion is weakest
(Table~\ref{tab:pool}).

\paragraph{Pool width.} The pool width is the rule's only hyper-parameter. We
set it to $2T$, two candidates per removal slot on every backbone and seed, and
did not tune it. From $50\%$ removal on, $2T$ reaches the number of layers, so
the pool holds every layer and the probe alone decides. On the vision--language models the width
can be swept without training, because the accumulated schedule selects
entirely on the never-repaired model. From $T/2$ to $2T$ per tower, the 2B
split never moves, and the 8B split moves once ($7/1$ to $6/2$) and then
settles.
\rbtext{On the language models each width needs its own repair, so we repaired
the selections at every width (Table~\ref{tab:rb_poolwidth}). Widths of $1.5T$
and $2.5T$ give a lower five-backbone mean than $2T$, but the mean stays above
every baseline of Table~\ref{tab:main}. On Llama-3.1-8B and Mistral-7B, every
width above $T$ selects the same layers as $2T$.}

\begin{table}[htbp]\centering\small\setlength{\tabcolsep}{4pt}
\begin{tabular}{lrrrrrr}
\toprule
Pool width & Qwen3 & Qwen2 & Qwen1.5 & Llama & Mistral & Mean \\
\midrule
$T$ (= ShortGPT, Table~\ref{tab:main}) & 55.4 & 36.3 & 42.3 & 59.2 & \textbf{49.5} & 48.5 \\
$1.5T$ & 56.0 & 37.0 & 44.5 & 59.4 & 48.9 & 49.2 \\
$2T$ (default, Table~\ref{tab:main}) & \textbf{61.7} & 39.4 & 44.5 & 59.4 & 48.9 & \textbf{50.8} \\
$2.5T$ & 55.8 & 42.5 & \textbf{45.4} & 59.4 & 48.9 & 50.4 \\
All layers (probe alone) & 55.9 & \textbf{42.6} & \textbf{45.4} & 59.4 & 48.9 & 50.4 \\
\bottomrule
\end{tabular}
\caption{\rbtext{\textbf{Candidate pool width} (Avg, three seeds). Width $T$ leaves
the probe no choice and is ShortGPT. With all layers as candidates, the probe
decides alone. Where a width selects the same layers as $2T$, the cell repeats Table~\ref{tab:main}. On Qwen3-8B, $1.5T$ leaves out layer~2, the probe's ninth choice at $2T$, and $2.5T$ admits the penultimate layer~34, which the probe then removes (\emph{What the pool does}).}}
\label{tab:rb_poolwidth}
\end{table}

\begin{table}[htbp]\centering\small\setlength{\tabcolsep}{3.5pt}
\setlength{\aboverulesep}{0pt}\setlength{\belowrulesep}{0pt}\setlength{\extrarowheight}{1.1pt}%
\begin{tabular}{lLRRRRRRRR}
\toprule
& & \multicolumn{2}{c}{MCQ$_{12}$} & \multicolumn{2}{c}{IFEval} & \multicolumn{2}{c}{GSM8K} & \multicolumn{2}{c}{BBH} \\
\cmidrule(lr){3-4}\cmidrule(lr){5-6}\cmidrule(lr){7-8}\cmidrule(lr){9-10}
Removed & Rule & mean & worst & mean & worst & mean & worst & mean & worst \\
\midrule
$12.5\%$ ($n{=}5$) & ShortGPT & 99.8 & 90.4 & 93.1 & 79.1 & 78.2 & 52.3 & 97.6 & 54.0 \\
\noalign{\global\oursrowtrue}
 & \textbf{Ours} (ShortGPT $+$ ICL probe) & 99.5 & 90.7 & 91.9 & 78.7 & 79.0 & 58.2 & 98.8 & 57.8 \\
\noalign{\global\oursrowfalse}
 & $\Delta$  & \textcolor{red!70!black}{$-$0.3} & \textcolor{green!55!black}{+0.3} & \textcolor{red!70!black}{$-$1.2} & \textcolor{red!70!black}{$-$0.4} & \textcolor{green!55!black}{+0.8} & \textcolor{green!55!black}{+5.9} & \textcolor{green!55!black}{+1.2} & \textcolor{green!55!black}{+3.8} \\
\midrule
$25\%$ ($n{=}5$) & ShortGPT & 92.0 & 83.5 & 81.7 & 68.5 & 55.8 & 32.6 & 84.5 & 43.3 \\
\noalign{\global\oursrowtrue}
 & \textbf{Ours} (ShortGPT $+$ ICL probe) & 92.9 & 83.6 & 84.9 & 73.9 & 59.7 & 37.3 & 90.1 & 49.9 \\
\noalign{\global\oursrowfalse}
 & $\Delta$  & \textcolor{green!55!black}{+0.9} & \textcolor{green!55!black}{+0.1} & \textcolor{green!55!black}{+3.3} & \textcolor{green!55!black}{+5.3} & \textcolor{green!55!black}{+3.9} & \textcolor{green!55!black}{+4.7} & \textcolor{green!55!black}{+5.6} & \textcolor{green!55!black}{+6.6} \\
\bottomrule
\end{tabular}
\caption{The probe's contribution at each removal rate, on the four axes of
Table~\ref{tab:main}: share of the unpruned model, averaged over the five
backbones (\emph{mean}) and at the worst of them (\emph{worst}), three seeds per
cell. $\Delta$ is Ours minus ShortGPT, the probe ablation. The probe adds BBH and GSM8K on the mean at every rate, most at $50\%$. The mean includes Qwen1.5-7B, whose BBH share exceeds $100\%$ because the repair data lifts BBH above the unpruned model (Appendix~\ref{app:stocksft}).}
\label{tab:ablatefull}
\end{table}

\begin{table}[htbp]\centering\small\setlength{\tabcolsep}{2.5pt}
\setlength{\aboverulesep}{0pt}\setlength{\belowrulesep}{0pt}\setlength{\extrarowheight}{1.1pt}%
\begin{tabular}{LRRRRR|RR}
\toprule
Variant & Qwen3 & Qwen2 & Qwen1.5 & Llama-3.1 & Mistral & worst & mean \\
\midrule
ShortGPT & 68\% & 56\% & 118\% & 82\% & 92\% & 56\% & 83\% \\
Angular & 73\% & 57\% & 58\% & 84\% & 92\% & 57\% & 73\% \\
Reverse order & 64\% & 33\% & 90\% & 68\% & 80\% & 33\% & 67\% \\
FinerCut ($d_0$ only, no probe) & 62\% & 60\% & 117\% & 76\% & 84\% & 60\% & 80\% \\
\midrule
\noalign{\global\oursrowtrue}
\textbf{Ours} (BI pool $+$ probe selects) & 77\% & 63\% & 126\% & 83\% & 89\% & 63\% & \textbf{88\%} \\
\noalign{\global\oursrowfalse}
BI pool $+$ DarwinLM & 48\% & 59\% & 101\% & 66\% & 75\% & 48\% & 70\% \\
Angular pool $+$ probe selects & 69\% & 67\% & 123\% & 83\% & 89\% & 67\% & 86\% \\
$d_0$ (JSD) pool $+$ probe selects & 72\% & 63\% & 124\% & 83\% & 92\% & 63\% & 87\% \\
Probe alone (no pool) & 69\% & 68\% & 123\% & 83\% & 89\% & \textbf{68\%} & 86\% \\
\bottomrule
\end{tabular}
\caption{Pool source and probe role: share of the unpruned model retained at $25\%$ (the mean of the IFEval and BBH shares), worst and mean over five backbones, three seeds (DarwinLM: one). Shares above $100\%$ on Qwen1.5-7B: Appendix~\ref{app:stocksft}. Rows differ only in where the candidates come from and what ranks them. Bold: the best worst case and the best mean.}
\label{tab:pool}
\end{table}

\begin{table}[htbp]\centering\small\setlength{\tabcolsep}{2.5pt}
\begin{tabular}{llrrrr}
\toprule
Backbone & Probe data & MCQ$_{12}$ & IFEval & GSM8K & BBH \\
\midrule
Qwen3-8B & Synthetic suite (default) & \textbf{58.3} & \textbf{65.3} & \textbf{60.1} & \textbf{63.1} \\
 & ICLEval, generative ICL tasks & \textbf{58.3} & 65.2 & \textbf{60.1} & \textbf{63.1} \\
\midrule
Qwen2-7B & Synthetic suite (default) & 51.4 & \textbf{47.3} & \textbf{28.7} & 30.4 \\
 & ICLEval, generative ICL tasks & \textbf{52.1} & 38.4 & 18.7 & \textbf{33.2} \\
\midrule
Qwen1.5-7B & Synthetic suite (default) & \textbf{54.1} & \textbf{51.6} & 30.5 & \textbf{41.8} \\
 & ICLEval, generative ICL tasks & 53.4 & 49.3 & \textbf{33.1} & 39.1 \\
\midrule
Llama-3.1-8B & Synthetic suite (default) & \textbf{59.6} & 66.7 & 50.4 & \textbf{60.9} \\
 & ICLEval, generative ICL tasks & \textbf{59.6} & \textbf{67.8} & \textbf{52.0} & 60.4 \\
\midrule
Mistral-7B & Synthetic suite (default) & \textbf{56.9} & 54.2 & \textbf{36.8} & 47.9 \\
 & ICLEval, generative ICL tasks & 56.2 & \textbf{59.4} & 31.6 & \textbf{49.0} \\
\midrule\midrule
Mean & Synthetic suite (default) & \textbf{56.1} & \textbf{57.0} & \textbf{41.3} & 48.8 \\
 & ICLEval, generative ICL tasks & 55.9 & 56.0 & 39.1 & \textbf{49.0} \\
\bottomrule
\end{tabular}
\caption{\textbf{The same rule with two probe corpora.} Our synthetic suite (the
default) against the public generative tasks of ICLEval \citep{chen2024icleval},
at $25\%$ removal. The ICLEval task built from GSM8K test questions is
excluded. On the five-backbone mean the two land close together, with the
largest gap on GSM8K, while single backbones move by several points. With these six
tasks, the synthetic suite is a convenience rather than an essential part of
the method. Bold: the better corpus in each column of a block.}
\label{tab:probeswap}
\end{table}

\section{Rate curves and the tables at the other removal rates}
\label{app:curves}

These are the single-pass runs of \S\ref{sec:results} at the other rates, under
the same rule and repair (Appendix~\ref{app:protocol}).
Table~\ref{tab:rate37550} gives the $37.5$ and $50\%$ cells. On the worst backbone's three-axis mean, FinerCut is the strongest
present-damage rule we ran, so \S\ref{sec:results} compares ours with it
across rates (Table~\ref{tab:rate37550}). Appendix~\ref{app:bbhproto} asks whether any of
this depends on the exemplars.

\begin{table}[htbp]\centering\footnotesize\setlength{\tabcolsep}{3pt}
\renewcommand{\arraystretch}{0.93}
\resizebox{\linewidth}{!}{\setlength{\aboverulesep}{0pt}\setlength{\belowrulesep}{0pt}\setlength{\extrarowheight}{1.1pt}%
\begin{tabular}{lLRRRRRRRR}
\toprule
 & & \multicolumn{4}{c}{37.5\% removed} & \multicolumn{4}{c}{50\% removed} \\
\cmidrule(lr){3-6}\cmidrule(lr){7-10}
Backbone & Criterion & MCQ$_{12}$ & IFEval & GSM8K & BBH & MCQ$_{12}$ & IFEval & GSM8K & BBH \\
\midrule
\noalign{\global\unprunedrowtrue}
Qwen3-8B & Unpruned & 56.0 & 88.4 & 86.4 & 78.6 & 56.0 & 88.4 & 86.4 & 78.6 \\
\noalign{\global\unprunedrowfalse}
 & ShortGPT & \textbf{48.9} & 45.0 & 18.8 & 20.5 & 43.4 & \textbf{36.1} & 4.9 & 9.0 \\
 & Angular & 45.5 & 38.4 & 7.4 & 15.3 & 41.6 & 26.3 & 2.0 & 2.8 \\
 & Reverse order & 44.1 & 26.9 & 3.3 & 15.6 & 39.9 & 23.1 & 1.8 & 4.1 \\
 & FinerCut & \textbf{48.9} & 44.8 & \textbf{25.7} & \textbf{25.0} & \textbf{44.7} & 35.3 & \textbf{12.1} & 8.7 \\
\noalign{\global\oursrowtrue}
 & \textbf{Ours} & 48.1 & \textbf{46.5} & 13.0 & 20.7 & 43.3 & 32.3 & 5.6 & \textbf{17.9} \\
\bottomrule
\end{tabular}}
\caption{The single-pass protocol at $37.5$ and $50\%$ removal, accuracy (\%), means of
three seeds, on the four axes of Table~\ref{tab:main}. The unpruned row is the
same checkpoint at both rates. Bold: best of the five criteria within a
backbone at that rate. The two reasoning axes diverge here. Ours leads BBH on
the five-backbone mean at both rates, while FinerCut leads GSM8K (most of the
lead is on Qwen3-8B and Llama-3.1-8B) and has the best instruction following on
two backbones at each rate.}
\label{tab:rate37550}
\end{table}

\rbtext{As a diagnostic of where the remaining gap at these rates comes from, we also let the
probe rank the union of the block-influence and $\dlz$ candidates. The five-backbone mean then
rises at both rates, and its largest gap to the best criterion becomes the smallest of all criteria (Table~\ref{tab:rb_highrate}). This variant is not part of our method, whose
candidates come from block influence alone.}

\begin{table}[htbp]\centering\small\setlength{\tabcolsep}{4pt}
\begin{tabular}{lrrrr}
\toprule
 & \multicolumn{2}{c}{$37.5\%$ removed} & \multicolumn{2}{c}{$50\%$ removed} \\
\cmidrule(lr){2-3}\cmidrule(lr){4-5}
Candidates & Mean & Largest gap & Mean & Largest gap \\
\midrule
FinerCut (Table~\ref{tab:rate37550}) & 38.2 & 4.4 & 28.3 & 3.5 \\
Ours, BI candidates (Table~\ref{tab:rate37550}) & 38.6 & 4.0 & 28.8 & 3.0 \\
Ours, BI $\cup$ $\dlz$ candidates & \textbf{41.4} & \textbf{0.6} & \textbf{31.0} & \textbf{2.1} \\
\bottomrule
\end{tabular}
\caption{\rbtext{\textbf{Above $25\%$ removal, with the probe ranking the union of
the block-influence and $\dlz$ candidates} (last row, a diagnostic and not part of the method), next to two rows of
Table~\ref{tab:rate37550}. Mean is the four-axis Avg over the five backbones and three seeds, and the largest gap is the shortfall from the best criterion of Table~\ref{tab:rate37550} on the backbone where it is largest.}}
\label{tab:rb_highrate}
\end{table}

\subsection{What a training-aware criterion selects}
\label{app:ta}

The criteria of the main text score a layer by the damage its removal does \emph{now}. A method that trains a little before scoring might already capture what our probe captures. We port DarwinLM's training-aware idea to our setting and run it under our protocol. Its accuracies are a row of Table~\ref{tab:main} under both repair objectives. This subsection asks the prior question of \emph{which layers} it picks.

Each round removes the layer whose removal leaves the smallest
$\mathrm{KL}(\text{dense}\,\|\,\text{sparse})$ on gold response tokens. The
KL is measured \emph{after} a short in-loop supervised pass ($160$ steps at
batch $16$, $2{,}560$ samples) on the dense model's own greedy responses, so
that the training target and the KL reference agree. Two caveats apply. First, DarwinLM as published searches non-uniform \emph{structured} sparsity (attention heads and MLP width, per module) by evolution, whereas ours is a greedy \emph{depth} port, the only form comparable to the rest of this paper. Second, the in-loop data (the dense model's own responses instead of DarwinLM's web text) and budget are our choices rather than the method's, so this baseline tests a short training pass, not the best a training-aware criterion could do.

A short in-loop pass does not move the criterion away from damage. On every backbone, DarwinLM's sets share more of their layers with the damage-only baseline than with ours, $58\%$ against $36\%$ averaged over backbones and seeds. Layer by layer (Figure~\ref{fig:heatall}), DarwinLM's row sits nearest FinerCut's, and on four of the five backbones it is farther from the best 3 runs than ours is. Restricted to our block-influence pool, the same selector still lands far below the probe's choice (Table~\ref{tab:pool}, one seed).

\section{When to score: once, or after each removal}
\label{app:iter}

\paragraph{Three schedules.} The \emph{single pass} scores the pool once on the original model and removes the budget at once. \emph{Accumulated} marks the cheapest layer as removed, re-scores the survivors without it and repeats until the budget is spent. It repairs only at the end. \emph{Iterative} also repairs after each removal. The total repair budget is the same in all three, so they differ only in when the scores are measured (Appendix~\ref{app:repair}). Our rule uses the single pass on one stack and accumulates on two towers, as
Observation~\ref{prop:reprice} predicts. Table~\ref{tab:schedsum} puts the three side by side on both architectures. Per-axis values are in Appendix~\ref{app:xbmore} (Tables~\ref{tab:sched} and~\ref{tab:vlmsched}).

\begin{table}[htbp]\centering\small
\begin{tabular}{lccc}
\toprule
 & \shortstack{Single pass\\ \footnotesize\emph{score once, on}\\ \footnotesize\emph{the original model}} & \shortstack{Accumulated\\ \footnotesize\emph{re-score after}\\ \footnotesize\emph{each removal}} & \shortstack{Iterative\\ \footnotesize\emph{re-score and repair}\\ \footnotesize\emph{after each removal}} \\
\midrule
\multicolumn{4}{l}{\emph{Five language models} ($25\%$ removal; mean of IFEval, GSM8K and BBH)} \\
Qwen3-8B & \textbf{62.8}$^\dagger$ & 59.7 & 54.6 \\
Qwen2-7B & 35.5$^\dagger$ & \textbf{37.4} & 35.3 \\
Qwen1.5-7B & \textbf{41.3}$^\dagger$ & 36.7 & 32.3 \\
Llama-3.1-8B & \textbf{59.3}$^\dagger$ & 54.1 & 54.0 \\
Mistral-7B & \textbf{46.3}$^\dagger$ & 43.0 & 38.8 \\
\cmidrule{1-4}
Mean of the five & \textbf{49.0}$^\dagger$ & 46.2 & 43.0 \\
\midrule
\multicolumn{4}{l}{\emph{Four vision--language models} (eight layers; average of the four axes)} \\
InternVL3.5-2B & 45.7 & \textbf{47.0}$^\dagger$ & 45.2 \\
InternVL3.5-8B & 56.0 & \textbf{56.5}$^\dagger$ & 56.0 \\
Qwen2-VL-2B & 40.3 & \textbf{41.3}$^\dagger$ & 37.8 \\
Qwen2-VL-7B & 48.7 & \textbf{49.5}$^\dagger$ & 46.6 \\
\bottomrule
\end{tabular}
\caption{\textbf{The three schedules on one stack and on two towers.} Score under each schedule. $\dagger$ marks our rule's schedule, and bold the best in the row. Language models: $25\%$ removal, three seeds, mean of IFEval, GSM8K and BBH (MCQ$_{12}$ barely moves between schedules). Vision--language models: eight layers, average of the four axes, all three schedules over the same pool and probe (InternVL3.5 three seeds, Qwen2-VL one). Twelve and sixteen layers: Table~\ref{tab:vlmsched}.}
\label{tab:schedsum}
\end{table}

\paragraph{One stack: score once.} The single pass beats accumulating on 4 of the five backbones and beats the iterative variant on all 5 (Table~\ref{tab:schedsum}). Per axis, accumulating loses on both pools on every axis of the mean, except instruction following on the angular pool. It loses most on BBH, where the probe helps most (Table~\ref{tab:sched}), and repairing between removals does not rescue it. The angular pool is the harder case for us, because re-measuring should help a contiguous-block rule as the stack shrinks, yet it does not. As in Observation~\ref{prop:reprice}, re-scoring measures each survivor on the unrepaired network, a model that will never be used without repair. When the last layers are removed, the remaining deep layers look ever more costly, and the rule moves to middle layers (Appendix~\ref{app:sumjoint}).

\paragraph{Two towers: accumulate.} Here the comparison runs the other way (Table~\ref{tab:schedsum}). Accumulating beats the single pass over the same pool and probe on every backbone, and on the average at every budget of Table~\ref{tab:vlmsched}, most on long-form generation and grounding. Repairing between removals does not help either. The iterative schedule is below the accumulated rule on all four backbones, mostly on text reading and long-form generation.

\paragraph{Where the two-tower schedules differ.} At 8 layers the single pass and accumulation split the budget between the towers alike, to within one layer, so what separates them is mostly placement inside the vision tower. The single pass removes vision layers 16--22 as one contiguous run, on 2B in every seed and on 8B in two of three. Accumulation spreads its vision removals: layers 2, 7, 13, 16, 17 and 20--22 on 2B, and 5, 16 and 18--22 on 8B. The single pass keeps text reading but loses long-form generation and grounding, by several points on 2B and about a point on 8B (Table~\ref{tab:vlmsched}, 8-layer rows). At 12 and 16 layers it also takes up to two more vision layers than accumulation does.

\paragraph{Why accumulation wins on two towers.} Both effects have one cause. The vision tower's costs rise fastest as the budget is spent, and a single pass scores every vision layer as if it were the first to go. On the accumulated rule's own never-repaired model, the cheapest vision candidate starts at $0.29$ to $0.47$ of the cost of the cheapest language one, across the four backbones. Over the 8 removals its cost then rises $5.5$ to $12.9$ times, against the language tower's $2.4$ to $4.6$, about 3 times as fast. On the larger pair the two costs cross before the budget is spent (InternVL3.5-8B at the seventh removal, Qwen2-VL-7B at the eighth), but not on the 2B pair. On two towers re-scoring is informative, and it needs only probe passes on the never-repaired model.

\section{Does the ordering survive more repair, or a different prompt?}
\label{app:r400}

\subsection{More repair}
\label{app:morerepair}

Table~\ref{tab:rbudmean} asks whether the ordering of \S\ref{sec:results}
depends on the repair budget. The five criteria's $25\%$
removal sets from Table~\ref{tab:main} are repaired again, unchanged, at half
and at double the budget of \S\ref{sec:setup}, with the same recipe and
learning rate and one seed at all three.
Table~\ref{tab:r400} gives the same runs per backbone.

\begin{table}[htbp]\centering\small\setlength{\tabcolsep}{4pt}
\setlength{\aboverulesep}{0pt}\setlength{\belowrulesep}{0pt}\setlength{\extrarowheight}{1.1pt}%
\begin{tabular}{LRRRRRRRRR}
\toprule
 & \multicolumn{3}{c}{IFEval} & \multicolumn{3}{c}{GSM8K} & \multicolumn{3}{c}{BBH} \\
\cmidrule(lr){2-4}\cmidrule(lr){5-7}\cmidrule(lr){8-10}
Criterion & half & \textbf{as used} & double & half & \textbf{as used} & double & half & \textbf{as used} & double \\
\midrule
ShortGPT & 54.2 & 55.0 & 56.5 & 34.0 & 38.4 & 41.9 & 45.3 & 45.5 & 45.0 \\
Angular & 54.2 & 54.2 & 55.3 & 31.6 & 35.2 & 39.1 & 40.5 & 41.0 & 42.0 \\
Reverse & 40.4 & 42.0 & 46.7 & 30.3 & 33.0 & 37.4 & 38.0 & 38.7 & 40.3 \\
FinerCut & 56.1 & 55.6 & \textbf{59.0} & 38.9 & 41.5 & 44.4 & 39.8 & 40.6 & 40.5 \\
\noalign{\global\oursrowtrue}
\textbf{Ours} & \textbf{57.3} & \textbf{57.4} & 57.6 & \textbf{39.3} & \textbf{42.2} & \textbf{45.7} & \textbf{47.8} & \textbf{48.9} & \textbf{49.2} \\
\noalign{\global\oursrowfalse}
\bottomrule
\end{tabular}
\caption{Halving and doubling the repair at $25\%$ removal, accuracy (\%)
averaged over the five backbones. \emph{As used} is the budget of
\S\ref{sec:setup}, $200$ optimiser steps per removed layer. The sets are those
of Table~\ref{tab:main} and do not change, so a column moves only through
repair. Bold: best of the five criteria. Per-backbone values:
Table~\ref{tab:r400} below.}
\label{tab:rbudmean}
\end{table}

\begin{table}[htbp]\centering\footnotesize\setlength{\tabcolsep}{3.5pt}
\renewcommand{\arraystretch}{0.93}
\setlength{\aboverulesep}{0pt}\setlength{\belowrulesep}{0pt}\setlength{\extrarowheight}{1.1pt}%
\begin{tabular}{lLRRRRRRRRR}
\toprule
 & & \multicolumn{3}{c}{IFEval} & \multicolumn{3}{c}{GSM8K} & \multicolumn{3}{c}{BBH} \\
\cmidrule(lr){3-5}\cmidrule(lr){6-8}\cmidrule(lr){9-11}
Backbone & Criterion & half & \textbf{as used} & double & half & \textbf{as used} & double & half & \textbf{as used} & double \\
\midrule
Qwen3-8B & ShortGPT & 62.0 & 61.5 & 63.8 & 46.8 & 48.4 & 51.9 & 50.3 & 52.0 & 44.8 \\
 & Angular & 64.3 & 64.3 & 63.2 & 37.5 & 42.5 & 46.8 & 56.5 & 58.3 & 59.5 \\
 & Reverse & 50.5 & 50.8 & 55.4 & 47.8 & 51.6 & 52.9 & 51.4 & 54.2 & 54.3 \\
 & FinerCut & 60.8 & 61.0 & 64.3 & 49.1 & 53.9 & 54.2 & 42.4 & 43.7 & 43.5 \\
\noalign{\global\oursrowtrue}
 & \textbf{Ours} & \textbf{64.9} & \textbf{67.5} & \textbf{68.3} & \textbf{58.5} & \textbf{60.8} & \textbf{61.8} & \textbf{60.0} & \textbf{62.9} & \textbf{61.9} \\
\noalign{\global\oursrowfalse}
\midrule
Qwen2-7B & ShortGPT & 40.4 & 43.6 & 44.4 & 21.2 & 25.4 & 27.2 & 27.2 & 26.0 & 28.3 \\
\bottomrule
\end{tabular}
\caption{The same runs per backbone: each criterion's $25\%$ removal set
repaired at half, at the budget of \S\ref{sec:setup} and at double it. Accuracy
(\%), one seed and learning rate $10^{-4}$ throughout. The sets are fixed, so a
row moves only through repair. Bold: best of the five criteria within a
backbone, axis and budget. ShortGPT is also the probe ablation, so the
Ours--ShortGPT gap at each budget is what the probe is worth at that budget.}
\label{tab:r400}
\end{table}

On the two reasoning axes the ordering survives, and the margin grows with the budget. On BBH ours is the best criterion at every budget, with a widening lead and the best worst-backbone score at all three. GSM8K has the same ordering with a smaller lead. Instruction following differs. Ours leads at the two smaller budgets, but at the largest FinerCut passes it, because the doubled repair lifts the baselines' IFEval and barely moves ours. On that axis, extra repair gives the baselines what our selection had already achieved.

\subsection{A different prompt: BBH without exemplars}
\label{app:bbhproto}

Every table reports BBH with three exemplars, the protocol of prior depth-pruning work. This choice could matter, because exemplars show the answer format, so a repair that teaches a format could be rewarded for formatting rather than reasoning. Table~\ref{tab:bbhproto} therefore also scores the same checkpoints zero-shot, with an answer extractor of its own applied identically to every model.

\begin{table}[htbp]\centering\small\setlength{\tabcolsep}{5pt}
\setlength{\aboverulesep}{0pt}\setlength{\belowrulesep}{0pt}\setlength{\extrarowheight}{1.1pt}%
\begin{tabular}{LRRRR}
\toprule
 & \multicolumn{2}{c}{Zero-shot} & \multicolumn{2}{c}{Three exemplars} \\
\cmidrule(lr){2-3}\cmidrule(lr){4-5}
Criterion & mean & worst & mean & worst \\
\midrule
\noalign{\global\unprunedrowtrue}
Unpruned & 53.2 & 41.4 & 59.0 & 27.9 \\
\noalign{\global\unprunedrowfalse}
ShortGPT & 36.1 & 26.3 & 45.5 & 26.4 \\
Angular & 32.0 & 14.2 & 41.7 & 11.2 \\
Reverse order & 33.5 & 17.6 & 39.3 & 13.8 \\
FinerCut & 32.2 & 25.2 & 40.2 & 27.9 \\
DarwinLM & 28.9 & 23.3 & 32.5 & 28.6 \\
\noalign{\global\oursrowtrue}
\textbf{Ours} & \textbf{37.2} & \textbf{29.4} & \textbf{48.8} & \textbf{30.4} \\
\noalign{\global\oursrowfalse}
\bottomrule
\end{tabular}
\caption{BBH at $25\%$ removal scored without exemplars and with the three
exemplars of the body: mean and worst over the five backbones of
Table~\ref{tab:main}, three-seed means (DarwinLM's zero-shot scores on
Llama-3.1-8B and Mistral-7B: two seeds). The unpruned row is a reference and is never bold. Its worst
three-exemplar score is Qwen1.5-7B's (Appendix~\ref{app:stocksft}). Bold: best
criterion in the column.}
\label{tab:bbhproto}
\end{table}

The protocol does not change the conclusion. Within a backbone, the two
protocols rank the six criteria almost identically (mean Spearman $\rho$ of
$0.87$), and ours has the best mean and the best worst case under both
(Table~\ref{tab:bbhproto}). Our margin over the best baseline is smaller
without exemplars on every backbone, and on Qwen2-7B DarwinLM edges ahead
of ours without them. Among the unpruned models, only Qwen1.5-7B scores higher without exemplars (Appendix~\ref{app:stocksft}). We report the three-exemplar protocol in the body because the
baselines were published under it.

\section{Changing the repair objective: on-policy distillation}
\label{app:opd}

Table~\ref{tab:rbudmean} asks whether the ordering survives more of the same
repair. This section asks whether it survives a different repair. Only the loss
changes, and everything else is as in \S\ref{sec:setup}, including the
$200T$-step budget. Supervised fine-tuning raises the likelihood of a gold
continuation. The substitute, on-policy distillation \citep{agarwal2024onpolicy}, lets the \emph{pruned}
model generate a response to the same prompt. It then minimises the
Jensen--Shannon divergence to the unpruned model's next-token distribution at
those generated positions. The rollouts are regenerated every $200$ steps, $T$ times over the budget.
The teacher is the unpruned model throughout, and no gold continuation is used.
The right half of Table~\ref{tab:main} runs the substitute on all five
backbones. Table~\ref{tab:opdab} puts supervised fine-tuning, distillation and
the two in series side by side on Qwen3-8B.

\paragraph{The ordering depends on the selection rather than on the repair.}
\S\ref{sec:results} counts the column wins. What the objective changes is the
balance of axes, and this change depends far more on the backbone than on the
criterion. On the five-backbone mean, multiple choice falls on all six
criteria. This is what a model trained on its own continuations, and never
shown the multiple-choice answer format, should do. Instruction following
rises on every criterion on Qwen3-8B and falls on every criterion on
Mistral-7B.

\paragraph{Running the two in series trades BBH for the other three axes.} The series variant spends the fine-tuning budget and then the distillation budget, twice the budget of either alone. Against distillation alone, it is higher on multiple choice, instruction following and GSM8K for every criterion, ours included, and lower on BBH for every criterion. It keeps little of fine-tuning's multiple choice, and on BBH it is never the best of the three. The gains of the two objectives do not add.

\paragraph{Whether the substitute helps depends on what the teacher knows.} GSM8K moves in both directions across the backbones of Table~\ref{tab:main}, and the direction follows the unpruned model's own accuracy on that benchmark. Across the five backbones, the teacher's GSM8K and the mean gain of distillation over supervised fine-tuning correlate at $r=0.93$. The substitute gains most over supervised fine-tuning on Qwen3-8B, whose teacher is the strongest of the five. It loses most on Mistral-7B, whose teacher is the weakest. This follows from the objective. On-policy distillation never uses a gold continuation, so its only signal about a correct chain of arithmetic is the teacher's own distribution. A teacher that solves half the problems supplies a signal that is half wrong. Supervised fine-tuning uses gold answers and does not depend on the teacher.

\paragraph{The GSM8K gap is not a scoring artefact.} Distilled models write longer answers, so we also scored Mistral-7B, where the gap is largest, with a lenient bound that accepts the gold number anywhere in the output. Distillation stays well behind, so the answer parser does not change the conclusion.

\begin{figure}[htbp]\centering
\includegraphics[width=\linewidth]{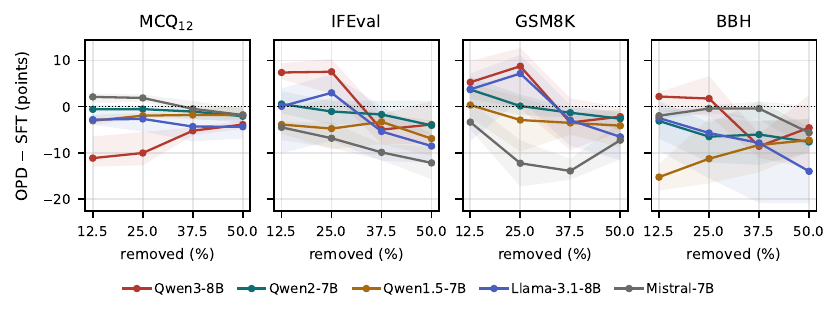}
\caption{Distillation minus supervised fine-tuning, in accuracy points,
against the fraction of layers removed, one panel per axis of
Table~\ref{tab:main}. Each line is one backbone and shows the mean over the
five criteria, with their range as a band. Beyond $25\%$ removal the five-backbone
mean is below zero on every axis. Outside $25\%$, distillation is one
seed against three for supervised fine-tuning.}
\label{fig:opdrate}
\end{figure}

\paragraph{Distillation needs a student close to its teacher.} We ran the
same comparison at $12.5$, $37.5$ and $50\%$ removal on all five backbones and
criteria (Figure~\ref{fig:opdrate}). The instruction-following gain that
motivates this comparison appears at $25\%$ and largely on Qwen3-8B. Beyond $25\%$,
distillation loses on every axis of the five-backbone mean, and at $50\%$ it
trails fine-tuning in 71 of the 75 backbone and criterion cells of the three
generative axes, by $4.5$ to $7.8$ points on the mean. We read this as a gap between student and teacher.
Distillation trains only on the positions the pruned model itself generates
and pulls its distribution there towards the teacher's. The more layers are
removed, the further these rollouts move from anything the teacher would
write, and the teacher's distribution at them says little about how to
recover. Gold continuations give the same signal whatever the student's state.
Supervised fine-tuning is therefore the repair everywhere else in the paper.

\paragraph{Data seen by each objective.} Optimiser steps, batch, corpus and removal sets are identical between the two
objectives, but the data behind those steps is not. A distillation run reuses each
rollout about 6 times to fill the same number of sample presentations. It
therefore sees roughly 10 times fewer distinct examples than supervised
fine-tuning. In exchange, it supervises about twice as many positions
per example and gives each position the teacher's full distribution rather
than one label. 

\begin{table}[htbp]\centering\small\setlength{\tabcolsep}{3pt}
\renewcommand{\arraystretch}{0.94}
\resizebox{\linewidth}{!}{\setlength{\aboverulesep}{0pt}\setlength{\belowrulesep}{0pt}\setlength{\extrarowheight}{1.1pt}%
\begin{tabular}{LRRRRRRRRRRRR}
\toprule
 & \multicolumn{4}{c}{SFT} & \multicolumn{4}{c}{OPD} & \multicolumn{4}{c}{SFT, then OPD} \\
\cmidrule(lr){2-5}\cmidrule(lr){6-9}\cmidrule(lr){10-13}
Criterion & MCQ$_{12}$ & IFEval & GSM8K & BBH & MCQ$_{12}$ & IFEval & GSM8K & BBH & MCQ$_{12}$ & IFEval & GSM8K & BBH \\
\midrule
ShortGPT & \textbf{56.9} & 62.4 & 50.6 & \textbf{51.7} & 46.8 & 70.4 & 62.4 & 49.8 & 48.7 & \textbf{72.5} & \textbf{65.4} & 48.7 \\
Angular & \textbf{57.8} & 62.9 & 44.3 & 59.3 & 45.1 & 72.0 & 43.9 & \textbf{62.1} & 46.6 & \textbf{73.1} & \textbf{54.0} & 58.2 \\
Reverse order & \textbf{55.6} & 51.5 & 51.9 & 54.0 & 46.1 & 54.3 & 64.6 & \textbf{60.6} & 47.3 & \textbf{65.3} & \textbf{68.5} & 54.1 \\
FinerCut & \textbf{57.4} & 60.9 & 52.7 & \textbf{43.9} & 51.9 & 68.4 & 63.8 & 41.9 & 52.6 & \textbf{71.5} & \textbf{66.4} & 41.6 \\
\noalign{\global\oursrowtrue}
\textbf{Ours} & \textbf{58.3} & 65.3 & 60.1 & 63.1 & 45.9 & 75.6 & 68.6 & \textbf{66.3} & 47.7 & \textbf{77.1} & \textbf{72.1} & 61.0 \\
\noalign{\global\oursrowfalse}
\bottomrule
\end{tabular}}
\caption{Supervised fine-tuning, on-policy distillation, and the two in series (SFT, then OPD) on Qwen3-8B at $25\%$ removal, accuracy (\%), means of three seeds. SFT and OPD each spend the repair budget of Table~\ref{tab:main} and repeat its Qwen3-8B block. The series spends both back to back, twice either alone. Bold: the best of the three objectives for each criterion and axis.}
\label{tab:opdab}
\end{table}

\section{What the repair data does to an unpruned model}
\label{app:stocksft}

Table~\ref{tab:stocksftmain} answers why a pruned model can score above the
unpruned one. It repairs the unpruned model on the same data with nothing
removed, which separates what the repair data does from what the removal
costs. The case that needs it is BBH on Qwen1.5-7B, the oldest of the five
backbones. There the repair data alone lifts three-exemplar BBH far above the
unpruned model, and removal then takes back only a few points, so under fine-tuning 5 of the 6 pruned models score above the unpruned model
(Table~\ref{tab:main}). Its
unpruned three-exemplar score is also unusually low. It is the only backbone
whose unpruned BBH rises when the exemplars are dropped
(Appendix~\ref{app:bbhproto}). Together, these are why Qwen1.5-7B's BBH share
exceeds $100\%$ in the tables of shares. On the other
backbones the data moves BBH by a few points at most. It moves the model more
than the removal does in only two other cells: multiple choice on Qwen3-8B,
whose unpruned model handles the letter format poorly, and instruction
following on Qwen1.5-7B.

\begin{table}[htbp]\centering\small\setlength{\tabcolsep}{5pt}
\setlength{\aboverulesep}{0pt}\setlength{\belowrulesep}{0pt}\setlength{\extrarowheight}{1.1pt}%
\begin{tabular}{lLRRRR}
\toprule
Backbone & Model & MCQ$_{12}$ & IFEval & GSM8K & BBH \\
\midrule
\noalign{\global\unprunedrowtrue}
Qwen3-8B & Unpruned & 56.0 & 88.4 & 86.4 & 78.6 \\
\noalign{\global\unprunedrowfalse}
 & Unpruned $+$ SFT & 67.2 & 80.1 & 83.2 & 77.0 \\
 & \quad $\Delta$ repair data & $+11.2$ & $-8.3$ & $-3.2$ & $-1.6$ \\
\noalign{\global\oursrowtrue}
 & Ours ($25\%$ removed, SFT) & 58.3 & 65.3 & 60.1 & 63.1 \\
\noalign{\global\oursrowfalse}
 & \quad $\Delta$ removal & $-8.9$ & $-14.8$ & $-23.1$ & $-13.9$ \\
\midrule
\noalign{\global\unprunedrowtrue}
Qwen2-7B & Unpruned & 61.5 & 62.2 & 76.8 & 60.9 \\
\noalign{\global\unprunedrowfalse}
 & Unpruned $+$ SFT & 62.8 & 62.9 & 77.4 & 59.5 \\
\bottomrule
\end{tabular}
\caption{The unpruned model, the unpruned model after the same repair as the pruned models (the same data and one $200T$-step LoRA run, nothing removed), and our method
after the same repair with $25\%$ removed, on the four axes of
Table~\ref{tab:main}; accuracy (\%). $\Delta$~repair data $=$ (Unpruned$+$SFT)
$-$ Unpruned, and $\Delta$~removal $=$ Ours $-$ (Unpruned$+$SFT). Unpruned is one
run. Unpruned$+$SFT and Ours are three-seed means, Ours as in
Table~\ref{tab:main}.}
\label{tab:stocksftmain}
\end{table}

\paragraph{The same reading for the vision--language backbones.}
Table~\ref{tab:vlmstocksft} repeats the comparison for InternVL3.5 on the four
columns of Table~\ref{tab:vlm}. Here the repair data is close to neutral on
multiple choice and text reading but costs open-ended generation on both
backbones. That is the only axis where the unpruned model's long answers are
worth more than the repair mixture's short ones. Removal then lowers every axis further. Under the data alone, grounding moves in opposite directions on
the two sizes, so its share of the unpruned model is the least clean of the
four. 

\begin{table}[htbp]\centering\small\setlength{\tabcolsep}{5pt}
\setlength{\aboverulesep}{0pt}\setlength{\belowrulesep}{0pt}\setlength{\extrarowheight}{1.1pt}%
\begin{tabular}{lLRRRR}
\toprule
Backbone & Model & MCQ$_8$ & Text$_4$ & Long$_2$ & Ground$_2$ \\
\midrule
\noalign{\global\unprunedrowtrue}
InternVL3.5-2B & Unpruned & 64.3 & 75.6 & 68.0 & 24.7 \\
\noalign{\global\unprunedrowfalse}
 & Unpruned $+$ SFT & 63.6 & 75.0 & 56.3 & 26.7 \\
 & \quad $\Delta$ repair data & $-0.7$ & $-0.6$ & $-11.7$ & $+2.0$ \\
\noalign{\global\oursrowtrue}
 & Ours (eight layers removed, SFT) & 58.2 & 62.1 & 44.4 & 23.2 \\
\noalign{\global\oursrowfalse}
 & \quad $\Delta$ removal & $-5.4$ & $-12.9$ & $-11.9$ & $-3.5$ \\
\midrule
\noalign{\global\unprunedrowtrue}
InternVL3.5-8B & Unpruned & 70.6 & 79.6 & 74.9 & 38.3 \\
\noalign{\global\unprunedrowfalse}
 & Unpruned $+$ SFT & 70.7 & 79.4 & 62.7 & 34.8 \\
 & \quad $\Delta$ repair data & $+0.1$ & $-0.2$ & $-12.2$ & $-3.5$ \\
\noalign{\global\oursrowtrue}
 & Ours (eight layers removed, SFT) & 67.6 & 74.0 & 51.6 & 32.7 \\
\noalign{\global\oursrowfalse}
 & \quad $\Delta$ removal & $-3.1$ & $-5.4$ & $-11.1$ & $-2.1$ \\
\bottomrule
\end{tabular}
\caption{The unpruned vision--language model, the same model after the pruned models' repair ($768$ LoRA steps on the same data, nothing removed), and our method after the
same repair with 8 layers removed, on the four columns of
Table~\ref{tab:vlm}; accuracy (\%). $\Delta$~repair data $=$ (Unpruned$+$SFT)
$-$ Unpruned, and $\Delta$~removal $=$ Ours $-$ (Unpruned$+$SFT). Unpruned is
one run. Unpruned$+$SFT is the mean of three seeds, and Ours the three-seed
mean of Table~\ref{tab:vlm}.}
\label{tab:vlmstocksft}
\end{table}

\subsection{A knowledge-dominated backbone}
\label{app:knowdom}

Qwen1.5-7B-Chat is the most knowledge-dominated of the five backbones, and the
criteria do not agree on it. Ours is best on 3 of the four columns of
Table~\ref{tab:main}, and the BBH spread across the published criteria is the
widest of any backbone. The boundary this backbone marks lies in the repair
data, not in the criterion. As shown above, its unpruned BBH rises without
exemplars and the repair data alone lifts it sharply, so its reasoning axis is
measured on a narrower and more movable base than the others'.

\section{Vision--language experiments}
\label{app:vlmexp}

\subsection{Setup}
\label{app:vlmsetup}

\textbf{Backbones and budget.} InternVL3.5-2B and InternVL3.5-8B
\citep{wang2025internvl35}, 8 layers removed by every criterion, with one
$768$-step repair after the cut, three seeds. The harder budgets of
Table~\ref{tab:vlmrate} scale the repair with the budget.

\textbf{The pool.} Unlike in the language-only runs, every vision and every
language block is a candidate, and the criterion decides the split. Two
baselines fix the split instead: Reverse (ViT) takes the deepest vision blocks,
and Reverse (LM) the deepest language blocks. Block influence and angular
distance rank the same two-tower pool as ours. For ours the pool holds the $T$
cheapest units of each tower, $2T$ in all as in \S\ref{sec:method}, and the
probe is the TrueMICL suite of Appendix~\ref{app:probe} alone, at $k{=}3$.

\textbf{Benchmarks.} Sixteen sets, all through lmms-eval
\citep{zhang2024lmmseval}, grouped by answer format so that no axis rests on
a single scorer. MCQ$_8$ averages MMStar \citep{chen2024are} with seven
letter-choice sets. On BLINK the question is followed by ``Answer with the
option letter only.'' Text$_4$ averages OCRBench \citep{liu2024ocrbench} with
ChartQA, TextVQA and InfoVQA. Long$_2$ averages the two GPT-judged open-ended
sets, MMVet and LLaVA-Bench-in-the-Wild. Grounding averages box-centre pointing
on $966$ PointArena items and free-space pointing on $100$ Where2Place items.
Per-set scores are in Appendix~\ref{app:xbmore}.

\paragraph{Repair, selection and cost.} LoRA rank $8$, $\alpha{=}16$, learning rate
$10^{-4}$, global batch $64$, $768$ optimiser
steps per criterion,
on a single-image subset of the MAmmoTH-VL instruction data \citep{guo2025mammothvl} ($49{,}152$ examples
drawn per run). Adapters sit on the language tower, the vision encoder and the
projector, so repair reaches whichever tower was cut. Selection uses $64$
calibration images and the probe described above. TTFT is the median wall-clock time of a one-token
generation over $30$ calls after warm-up, on one fixed $896^2$ image and one
fixed question, batch $1$, idle GPU. Repeated measurement varies by at most $1.6$\,ms. The three schedules of Appendix~\ref{app:iter} all spend the same $768$ steps.
The \emph{iterative} one repairs $96$ steps after each of the 8 removals, and
the \emph{single pass} and our \emph{accumulated} rule remove all 8 layers
and then repair once.

\paragraph{The grounding column.} PointArena and Where2Place both score whether a predicted coordinate lands
where it should, on different scales, so their mean is a composite. We keep both so that the column does not rest on a single scorer. 

\paragraph{Scorer corrections, applied to every criterion.} Our scorer fixes 3 parsing faults of lmms-eval, identically for every
criterion, and matches lmms-eval exactly on every item no fault touches.
(i)~Answers in normalised $0$--$1$ coordinates are rescaled by the image size
instead of being truncated to zero. (ii)~The Where2Place scorer reads points
written both as \texttt{(x,\,y)} and as \texttt{[x,\,y]}. (iii)~A trailing period is stripped from ChartQA and
InfoVQA predictions before the string match. The exact rules and the scorer are part of the
code we intend to release (Reproducibility statement).

\subsection{12 and 16 removed layers}
\label{app:vlmrate}

Table~\ref{tab:vlm} removes 8 layers.
Table~\ref{tab:vlmrate} repeats the comparison at 12 and 16 layers, with the
repair scaled to the budget (Appendix~\ref{app:vlmsetup}) and everything else
fixed. Every retention fraction below is taken against the unpruned model. 

\paragraph{What changes with the budget.} From 8 to 12 removals, our lead over the four baselines other than FinerCut
widens on multiple choice on 2B and opens on 8B. It also widens on open-ended generation on 8B. Text
reading remains the column we trail on 2B, each time to deepest-vision removal
or angular distance. At 12, each of them is behind us or level on
the other columns. The budget is hard on all of them: block influence, which
puts all 12 removals into the language tower on 2B, is near zero on grounding,
and the deepest-language rule is near zero on text reading. At 16, the
two Reverse baselines lose text reading almost entirely
(Table~\ref{tab:vlmrate}, bottom).

\paragraph{One summary survives all 3 budgets.} Table~\ref{tab:vlmworst}
extends the worst-column summary of \S\ref{sec:vlm} to the harder budgets, for
every criterion. The strongest of the four baselines other than FinerCut changes with the budget.
Deepest-vision removal, the strongest at 8, loses most of its advantage by
12. FinerCut is the only criterion that stays close to ours. It is ahead on 2B
at 16 layers and, by a tenth, on 8B at 12.

\begin{table}[htbp]\centering\small
\setlength{\aboverulesep}{0pt}\setlength{\belowrulesep}{0pt}\setlength{\extrarowheight}{1.1pt}%
\begin{tabular}{LRRRRRR}
\toprule
& \multicolumn{2}{c}{$8$ layers} & \multicolumn{2}{c}{$12$ layers} & \multicolumn{2}{c}{$16$ layers} \\
\cmidrule(lr){2-3}\cmidrule(lr){4-5}\cmidrule(lr){6-7}
Criterion & 2B & 8B & 2B & 8B & 2B & 8B \\
\midrule
ShortGPT & $34.4$ & $60.1$ & $17.0$ & $49.6$ & $29.0$ & $42.3$ \\
Angular & $21.5$ & $65.6$ & $22.3$ & $56.7$ & $19.8$ & $36.3$ \\
Reverse (ViT) & $58.7$ & $65.8$ & $26.1$ & $44.3$ & $13.5$ & $14.1$ \\
Reverse (LM) & $34.0$ & $37.1$ & $13.0$ & $33.0$ & $11.0$ & $18.8$ \\
FinerCut & $61.8$ & $68.8$ & $52.4$ & $\mathbf{62.3}$ & $\mathbf{46.2}$ & $52.5$ \\
\noalign{\global\oursrowtrue}
\textbf{Ours} & $\mathbf{65.3}$ & $\mathbf{68.9}$ & $\mathbf{52.9}$ & $62.2$ & $38.1$ & $\mathbf{53.1}$ \\
\noalign{\global\oursrowfalse}
\bottomrule
\end{tabular}
\caption{Each method's worst column, as a share of the unpruned model (\%), at
3 budgets. A method that gives up one axis scores low on this summary.
Methods and columns as in Table~\ref{tab:vlm}. Rows at 8 and 12 layers are three-seed
means, and rows at 16 are one seed. Bold: best in the column.}
\label{tab:vlmworst}
\end{table}

\paragraph{Where the budget goes, and where the probe stops helping.} Our split
changes with the budget instead of scaling the 8-layer one. It takes a
larger share from the language tower as the budget grows (the \emph{Pruned}
columns of Table~\ref{tab:vlmrate}). FinerCut, the same $\dlz$ signal without
our candidate step and probe, lands within two layers of ours at each budget, and at 16
it picks exactly our 8B split. The pattern is much the same at every budget. FinerCut
wins text reading, and open-ended generation at 16 layers and on 8B at
12. Ours stays ahead of it on grounding at every budget, and on multiple
choice everywhere except 8B at 8 layers. At 16 on 2B the probe stops helping
(Table~\ref{tab:vlmworst}), and on 8B the two are level.

\begin{table}[htbp]\centering\small
\resizebox{\textwidth}{!}{\setlength{\aboverulesep}{0pt}\setlength{\belowrulesep}{0pt}\setlength{\extrarowheight}{1.1pt}%
\begin{tabular}{lLRRRRRRR}
\toprule
 & & \multicolumn{2}{c}{Pruned} & Cost & \multicolumn{4}{c}{Capability benchmarks (\%)} \\
\cmidrule(lr){3-4}\cmidrule(lr){5-5}\cmidrule(lr){6-9}
Backbone & Criterion & ViT & LM & TTFT (ms) & MCQ$_8$ & Text$_4$ & Long$_2$ & Ground$_2$ \\
\midrule
\noalign{\global\unprunedrowtrue}
InternVL3.5-2B & Unpruned & 0 & 0 & 114 & 64.3 & 75.6 & 68.0 & 24.7 \\
\noalign{\global\unprunedrowfalse}
\cmidrule(lr){2-9}
 & ShortGPT & 0 & 12 & 91 \textcolor{green!55!black}{($-23$)} & 42.0 & 46.5 & 25.2 & 4.2 \\
 & Angular & 4--5 & 7--8 & 91 \textcolor{green!55!black}{($-23$)} & 51.8 & 55.6 & 31.6 & 5.5 \\
 & Reverse (ViT) & 12 & 0 & 90 \textcolor{green!55!black}{($-24$)} & 50.6 & 19.7 & 24.3 & 16.8 \\
 & Reverse (LM) & 0 & 12 & 91 \textcolor{green!55!black}{($-23$)} & 33.2 & 9.8 & 11.7 & 5.2 \\
 & FinerCut & 9 & 3 & 90 \textcolor{green!55!black}{($-24$)} & 50.8 & \textbf{57.1} & 35.6 & 18.1 \\
\noalign{\global\oursrowtrue}
 & \textbf{Ours} & 10 & 2 & 90 \textcolor{green!55!black}{($-24$)} & \textbf{56.9} & 54.6 & \textbf{36.0} & \textbf{21.6} \\
\noalign{\global\oursrowfalse}
\midrule
\noalign{\global\unprunedrowtrue}
InternVL3.5-8B & Unpruned & 0 & 0 & 222 & 70.6 & 79.6 & 74.9 & 38.3 \\
\noalign{\global\unprunedrowfalse}
\cmidrule(lr){2-9}
 & ShortGPT & 1--2 & 10--11 & 173 \textcolor{green!55!black}{($-49$)} & 51.3 & 60.5 & 41.7 & 19.0 \\
 & Angular & 5 & 7 & 182 \textcolor{green!55!black}{($-40$)} & 60.7 & 67.8 & 43.2 & 21.7 \\
 & Reverse (ViT) & 12 & 0 & 199 \textcolor{green!55!black}{($-23$)} & 58.2 & 39.7 & 33.2 & 26.6 \\
 & Reverse (LM) & 0 & 12 & 169 \textcolor{green!55!black}{($-53$)} & 61.4 & 48.5 & 24.7 & 16.8 \\
 & FinerCut & 7--8 & 4--5 & 189 \textcolor{green!55!black}{($-33$)} & 65.1 & \textbf{70.8} & \textbf{46.7} & 25.0 \\
\noalign{\global\oursrowtrue}
 & \textbf{Ours} & 8 & 4 & 188 \textcolor{green!55!black}{($-34$)} & \textbf{66.8} & 68.2 & 46.6 & \textbf{27.8} \\
\noalign{\global\oursrowfalse}
\bottomrule
\end{tabular}}\\[6pt]
\resizebox{\textwidth}{!}{\setlength{\aboverulesep}{0pt}\setlength{\belowrulesep}{0pt}\setlength{\extrarowheight}{1.1pt}%
\begin{tabular}{lLRRRRRRR}
\toprule
 & & \multicolumn{2}{c}{Pruned} & Cost & \multicolumn{4}{c}{Capability benchmarks (\%)} \\
\cmidrule(lr){3-4}\cmidrule(lr){5-5}\cmidrule(lr){6-9}
Backbone & Criterion & ViT & LM & TTFT (ms) & MCQ$_8$ & Text$_4$ & Long$_2$ & Ground$_2$ \\
\midrule
\noalign{\global\unprunedrowtrue}
InternVL3.5-2B & Unpruned & 0 & 0 & 114 & 64.3 & 75.6 & 68.0 & 24.7 \\
\noalign{\global\unprunedrowfalse}
\cmidrule(lr){2-9}
 & ShortGPT & 1 & 15 & 83 \textcolor{green!55!black}{($-31$)} & 33.7 & 36.9 & 19.7 & 8.1 \\
 & Angular & 5 & 11 & 82 \textcolor{green!55!black}{($-32$)} & 36.3 & 42.9 & 21.2 & 4.9 \\
 & Reverse (ViT) & 16 & 0 & 82 \textcolor{green!55!black}{($-32$)} & 47.3 & 10.2 & 21.7 & 13.9 \\
 & Reverse (LM) & 0 & 16 & 83 \textcolor{green!55!black}{($-31$)} & 31.9 & 8.3 & 11.7 & 4.9 \\
 & FinerCut & 11 & 5 & 82 \textcolor{green!55!black}{($-32$)} & 47.0 & \textbf{46.3} & \textbf{31.4} & 13.5 \\
\noalign{\global\oursrowtrue}
 & \textbf{Ours} & 13 & 3 & 81 \textcolor{green!55!black}{($-33$)} & \textbf{49.1} & 30.3 & 25.9 & \textbf{16.7} \\
\noalign{\global\oursrowfalse}
\midrule
\noalign{\global\unprunedrowtrue}
InternVL3.5-8B & Unpruned & 0 & 0 & 222 & 70.6 & 79.6 & 74.9 & 38.3 \\
\noalign{\global\unprunedrowfalse}
\cmidrule(lr){2-9}
 & ShortGPT & 4 & 12 & 160 \textcolor{green!55!black}{($-62$)} & 49.7 & 54.7 & 34.2 & 16.2 \\
 & Angular & 5 & 11 & 163 \textcolor{green!55!black}{($-59$)} & 53.0 & 59.0 & 33.1 & 13.9 \\
 & Reverse (ViT) & 16 & 0 & 190 \textcolor{green!55!black}{($-32$)} & 51.3 & 11.2 & 23.3 & \textbf{23.3} \\
 & Reverse (LM) & 0 & 16 & 150 \textcolor{green!55!black}{($-72$)} & 36.8 & 17.7 & 17.6 & 7.2 \\
 & FinerCut & 9 & 7 & 174 \textcolor{green!55!black}{($-48$)} & 61.0 & \textbf{63.7} & \textbf{40.8} & 20.1 \\
\noalign{\global\oursrowtrue}
 & \textbf{Ours} & 9 & 7 & 173 \textcolor{green!55!black}{($-49$)} & \textbf{62.2} & 61.8 & 39.8 & 22.3 \\
\noalign{\global\oursrowfalse}
\bottomrule
\end{tabular}}
\caption{Table~\ref{tab:vlm} at harder budgets. \textbf{Top}: 12 removed
layers ($23.1\%$ of 2B's blocks, $20.0\%$ of 8B's), repair $1{,}152$ steps,
means of three seeds. \textbf{Bottom}: 16 removed ($30.8\%$ and
$26.7\%$), repair $1{,}536$ steps, one seed. At 12, ours leads multiple choice and grounding, leads long-form
generation on 2B, and trails text reading. At 16 it still leads
multiple choice on both backbones, but it gives up text reading and long-form
generation, and grounding on 8B.
Columns, scoring and corrections as in Table~\ref{tab:vlm}.}
\label{tab:vlmrate}
\end{table}

\subsection{\texorpdfstring{\rbtext{The split and the choice inside each tower}}{The split and the choice inside each tower}}
\rbtext{On a vision--language model the probe makes two choices. It decides how
to split the removals between the towers, and it chooses the layers inside each
tower. Table~\ref{tab:rb_vlmsplit} separates the two by pairing each split with
each way of choosing the layers. On InternVL3.5, most of the gain over ShortGPT
comes from the probe's split, although with ShortGPT's split held fixed the
probe's choice inside the 8B language tower still adds 3.8 points. On
Qwen2-VL-2B, the probe's choice within the towers beats Angular's under both
splits, so the gap to Angular comes from the split.}

\begin{table}[htbp]\centering\small\setlength{\tabcolsep}{4pt}
\begin{tabular}{lrr}
\toprule
 & \multicolumn{2}{c}{Choice within each tower} \\
\cmidrule(lr){2-3}
Split of the budget & Baseline & Probe \\
\midrule
\multicolumn{3}{l}{\emph{InternVL3.5 (baseline: block influence), three seeds}} \\
2B, ShortGPT's split (ViT 0 / LM 8) & 37.0 (ShortGPT) & 37.0 \\
2B, probe's split (ViT 8 / LM 0) & 46.2 & \textbf{47.0} (Ours) \\
8B, ShortGPT's split (ViT 1 / LM 7) & 48.4 (ShortGPT) & 52.2 \\
8B, probe's split (ViT 7 / LM 1) & 56.1 & \textbf{56.5} (Ours) \\
\midrule
\multicolumn{3}{l}{\emph{Qwen2-VL (baseline: Angular), one seed}} \\
2B, Angular's split (ViT 6 / LM 2) & 42.5 (Angular) & \textbf{44.2} \\
2B, probe's split (ViT 8 / LM 0) & 40.8 & 41.3 (Ours) \\
7B, Angular's split (ViT 8 / LM 0) & 49.5 (Angular) & 49.5 (same layers) \\
7B, probe's split (ViT 7 / LM 1) & \textbf{50.2} & 49.5 (Ours) \\
\bottomrule
\end{tabular}
\caption{\rbtext{\textbf{Most of the gain on two towers comes from the probe's split.} Rows
fix how the removals are split between the towers, and columns fix what ranks the layers
inside each tower, the baseline's own score or the probe. On InternVL3.5 the probe's split
adds 4.3 to 10.0 points, and its choice inside a tower adds up to 3.8 more. On Qwen2-VL-2B
the probe's choice inside the towers beats Angular's under both splits, so the gap to
Angular comes from the split. On Qwen2-VL-7B the four cells lie within 0.7 points, and
given Angular's split the probe picks Angular's layers. Avg of the four vision--language
axes of Table~\ref{tab:vlm}, with HallusionBench scored by one judge model for all rows,
so the Avg differs from Table~\ref{tab:vlm} by at most 0.11. Bold: best in each size.}}
\label{tab:rb_vlmsplit}
\end{table}

\section{Beyond the main backbones}
\label{app:boundary}

\begin{table}[htbp]\centering\small\setlength{\tabcolsep}{5pt}
\begin{tabular}{llcrrl}
\toprule
 & Backbone & Seeds & Fine-tuning & Distillation & From \\
\midrule
Language & Qwen1.5-1.8B-Chat & 1 & \textcolor{red!70!black}{$-$0.5} & -- & Table~\ref{tab:small} \\
 & Qwen3-8B & 3 & \textcolor{green!55!black}{+6.3} & \textcolor{green!55!black}{+6.8} & Table~\ref{tab:main} \\
 & Qwen2-7B & 3 & \textcolor{green!55!black}{+3.1} & \textcolor{green!55!black}{+2.2} & Table~\ref{tab:main} \\
 & Qwen1.5-7B & 3 & \textcolor{green!55!black}{+2.2} & \textcolor{green!55!black}{+4.2} & Table~\ref{tab:main} \\
 & Llama-3.1-8B & 3 & \textcolor{green!55!black}{+0.2} & \textcolor{red!70!black}{$-$0.6} & Table~\ref{tab:main} \\
 & Mistral-7B & 3 & \textcolor{red!70!black}{$-$0.6} & \textcolor{green!55!black}{+1.6} & Table~\ref{tab:main} \\
 & Qwen3-14B & 1 & \textcolor{green!55!black}{+2.7} & -- & Table~\ref{tab:small} \\
 & Qwen3-14B ($50\%$) & 1 & \textcolor{green!55!black}{+6.1} & -- & Table~\ref{tab:small} \\
 & Qwen3-32B & 1 & \textcolor{red!70!black}{$-$0.5} & -- & Table~\ref{tab:small} \\
 & Qwen3-32B ($50\%$) & 1 & \textcolor{green!55!black}{+11.1} & -- & Table~\ref{tab:small} \\
\midrule
Vision--language & InternVL3.5-2B & 3 & \textcolor{green!55!black}{+10.0} & \textcolor{green!55!black}{+11.0} & Table~\ref{tab:vlm} \\
 & InternVL3.5-8B & 3 & \textcolor{green!55!black}{+8.1} & \textcolor{green!55!black}{+9.3} & Table~\ref{tab:vlm} \\
 & InternVL3.5-14B & 1 & \textcolor{green!55!black}{+6.9} & -- & Table~\ref{tab:vlmscale} \\
 & InternVL3.5-38B & 1 & \textcolor{green!55!black}{+1.3} & -- & Table~\ref{tab:vlmscale} \\
 & Qwen2-VL-2B & 1 & \textcolor{green!55!black}{+4.4} & -- & Table~\ref{tab:vlmall} \\
 & Qwen2-VL-7B & 1 & \textcolor{green!55!black}{+2.8} & -- & Table~\ref{tab:vlmall} \\
\bottomrule
\end{tabular}
\caption{What the probe adds on each backbone: the Avg of ours minus the Avg of
ShortGPT, which is ours without the probe, in points, under supervised
fine-tuning and on-policy distillation. Each entry is the difference of two
printed Avg values in the table named in the last column. Language models lose
$25\%$ of their layers (the rows marked $50\%$ lose half), vision--language models eight. With three seeds, both Avg
values are seed means.}
\label{tab:probeeffect}
\end{table}

Table~\ref{tab:probeeffect} gives one number per backbone and repair
objective, what the probe adds to its default candidates. Across the 14 language-model cells from 7B to 32B it loses 3, none by more than
$0.6$ points. It gains up to $6.8$ at $25\%$ removal, and $6.1$ on Qwen3-14B and
$11.1$ on Qwen3-32B at $50\%$. On the vision--language models, from 2B to 38B in two families, it gains on every backbone and objective, by $1.3$ to $11.0$ points. The subsections below give the full tables for the sizes and
the family the body does not show.

\subsection{Other sizes}
\label{app:small}\label{app:scale}

We run the body's protocol unchanged on three more language models and two more vision--language models, with one seed per cell
(Tables~\ref{tab:small} and~\ref{tab:vlmscale}). Each table keeps the two
comparisons this section is about: ours against ShortGPT, its probe ablation,
and against removing the last layers.

\paragraph{The probe corrects its candidates where they need it.} On Qwen3-14B
the probe replaces 3 of the 10 layers block influence proposes and raises
the average by $2.7$ points. The gain comes from BBH ($59.0$ against $43.1$). On
Qwen3-32B block influence already proposes a nearly contiguous block early in
the network (layers $8$ to $24$ of $64$). The probe keeps 12 of its 16
layers, and the two land within a point of each other. At $50\%$ removal the probe
replaces 10 of the 32 layers block influence proposes, and ours keeps $63.5$ of
the unpruned model's $79.4$ against $52.4$ for ShortGPT, ahead on every column. On Qwen3-14B at $50\%$ the
probe replaces 8 of the 20 proposed layers, and ours is again ahead of ShortGPT
on every column. On both models the gain grows with the removal rate
(Table~\ref{tab:probeeffect}).

\paragraph{The safe layers move with size.} Within one family, removing the
last layers trails block influence by $2.2$ points on Qwen3-8B
(Table~\ref{tab:main}) and by $5.1$ on Qwen3-14B. On Qwen3-32B it keeps $27.7$
of the unpruned model's $79.4$, while block influence keeps $78.5$ ($22.5$ against
$52.4$ at $50\%$).

\paragraph{Below 2B the probe has little to measure.} On Qwen1.5-1.8B-Chat ours
lands within about a point of ShortGPT on every column. One plausible reason is that the probe needs a model that learns well from
demonstrations. The ability to follow a rule from demonstrations that overrides
a model's prior grows with scale \citep{wei2023larger}, and our probe is built
from such rules. The comparison also has little room here. Two of the 3 pruned models
beat the unpruned model on instruction following, so on that axis the repair
data adds more than the removal costs, and the model's $24$ layers leave the
probe a pool of only 12.

\paragraph{The larger vision--language models repeat the body's split.} On
InternVL3.5-14B, block influence alone puts all 8 removals in the language
tower, and the probe moves 6 of them to the vision tower. The probe gains
$3.4$ to $10.9$ points on every column, as at 2B and 8B (\S\ref{sec:vlm}).
On InternVL3.5-38B, block influence again puts all 8 removals in the language
tower, and the probe moves all 8 to the vision tower. The gain is smaller
there, and ours is best on 3 of the 4 columns (Table~\ref{tab:vlmscale}).
Eight layers are only about $7\%$ of this network, against $12$--$15\%$ for
the 2B to 14B models, and ShortGPT already keeps most of the unpruned average.
At both sizes, removing the last language layers costs the most, as it does on
the smaller ones.

\begin{table}[htbp]\centering\small\setlength{\tabcolsep}{4pt}
\setlength{\aboverulesep}{0pt}\setlength{\belowrulesep}{0pt}\setlength{\extrarowheight}{1.1pt}%
\begin{tabular}{lLRRRR|R}
\toprule
Backbone & Criterion & MCQ$_{12}$ & IFEval & GSM8K & BBH & Avg \\
\midrule
\noalign{\global\unprunedrowtrue}
Qwen1.5-1.8B-Chat & Unpruned & 51.4 & 29.6 & 30.2 & 30.9 & 35.5 \\
\noalign{\global\unprunedrowfalse}
($24\to18$) & ShortGPT & \textbf{46.5} & \textbf{31.1} & \textbf{10.8} & \textbf{22.3} & \textbf{27.7} \\
 & Reverse order & 45.1 & 26.3 & 2.9 & 13.9 & 22.1 \\
\noalign{\global\oursrowtrue}
 & \textbf{Ours} & 45.4 & \textbf{31.1} & 10.0 & 22.2 & 27.2 \\
\noalign{\global\oursrowfalse}
\midrule
\noalign{\global\unprunedrowtrue}
Qwen3-14B & Unpruned & 54.7 & 90.3 & 84.7 & 79.0 & 77.2 \\
\noalign{\global\unprunedrowfalse}
($40\to30$) & ShortGPT & \textbf{60.9} & 61.9 & \textbf{40.3} & 43.1 & 51.5 \\
 & Reverse order & 58.6 & 42.4 & 35.6 & 49.0 & 46.4 \\
\bottomrule
\end{tabular}
\caption{Other language-model sizes at $25\%$ removal, and Qwen3-14B and Qwen3-32B also at $50\%$ ($40\to20$ and $64\to32$ layers), under the body's protocol ($200$ optimiser steps per removed layer in one repair), accuracy
(\%), one seed per cell. Columns as in Table~\ref{tab:main}; Avg is the mean of
the 4 printed values. Reverse order removes the last layers. Bold: best of the three criteria in each block
and column. The unpruned row is not a criterion and is never bold.}
\label{tab:small}\label{tab:scale}
\end{table}

\begin{table}[htbp]\centering\small\setlength{\tabcolsep}{4pt}
\setlength{\aboverulesep}{0pt}\setlength{\belowrulesep}{0pt}\setlength{\extrarowheight}{1.1pt}%
\begin{tabular}{lLRRRRRRR|R}
\toprule
 & & \multicolumn{2}{c}{Pruned} & Cost & \multicolumn{5}{c}{Capability benchmarks (\%)} \\
\cmidrule(lr){3-4}\cmidrule(lr){5-5}\cmidrule(lr){6-10}
Backbone & Criterion & ViT & LM & TTFT (ms) & MCQ$_8$ & Text$_4$ & Long$_2$ & Ground$_2$ & Avg \\
\midrule
\noalign{\global\unprunedrowtrue}
InternVL3.5-14B & Unpruned & 0 & 0 & 329 & 72.2 & 79.8 & 71.9 & 43.1 & 66.8 \\
\noalign{\global\unprunedrowfalse}
 & ShortGPT & 0 & 8 & 276 \textcolor{green!55!black}{($-53$)} & 58.7 & 69.5 & 47.5 & 32.3 & 52.0 \\
 & Reverse (ViT) & 8 & 0 & 311 \textcolor{green!55!black}{($-18$)} & 69.6 & \textbf{76.2} & 52.1 & \textbf{37.1} & 58.8 \\
 & Reverse (LM) & 0 & 8 & 276 \textcolor{green!55!black}{($-53$)} & \textbf{70.4} & 58.9 & 42.6 & 22.9 & 48.7 \\
\noalign{\global\oursrowtrue}
 & \textbf{Ours} & 6 & 2 & 304 \textcolor{green!55!black}{($-25$)} & 69.6 & 74.9 & \textbf{55.3} & 35.7 & \textbf{58.9} \\
\noalign{\global\oursrowfalse}
\midrule
\noalign{\global\unprunedrowtrue}
InternVL3.5-38B & Unpruned & 0 & 0 & 1088 & 75.6 & 83.2 & 77.5 & 44.3 & 70.2 \\
\noalign{\global\unprunedrowfalse}
 & ShortGPT & 0 & 8 & 1011 \textcolor{green!55!black}{($-77$)} & 74.3 & \textbf{82.4} & 65.8 & 40.8 & 65.8 \\
 & Reverse (ViT) & 8 & 0 & 1005 \textcolor{green!55!black}{($-83$)} & 73.0 & 79.4 & 55.2 & 39.7 & 61.8 \\
 & Reverse (LM) & 0 & 8 & 1012 \textcolor{green!55!black}{($-76$)} & 73.1 & 64.1 & 41.4 & 30.8 & 52.4 \\
\noalign{\global\oursrowtrue}
 & \textbf{Ours} & 8 & 0 & 1011 \textcolor{green!55!black}{($-77$)} & \textbf{75.3} & 81.8 & \textbf{68.8} & \textbf{42.7} & \textbf{67.1} \\
\noalign{\global\oursrowfalse}
\bottomrule
\end{tabular}
\caption{InternVL3.5-14B and InternVL3.5-38B, each with 8 layers removed and one
$768$-step repair per criterion, one seed, accuracy (\%). Columns as in Table~\ref{tab:vlm}; Avg is the
mean of the 4 printed values. Each Reverse row removes the last layers of one tower. InternVL3.5-38B's TTFT is
measured with the model split over two GPUs. Bold: best of the four criteria in
each block and column. The unpruned row is never bold.}
\label{tab:vlmscale}
\end{table}

\subsection{A second family, read against the first}
\label{app:heldout}

Table~\ref{tab:vlmall} puts the body's two InternVL3.5 sizes and both sizes of
a second family, Qwen2-VL \citep{wang2024qwen2vl}, into one grid with the same
budget, repair, columns and scorer corrections. \rbtext{The \mbox{Qwen2-VL} checkpoints are \mbox{Qwen2-VL-2B-Instruct} and \mbox{Qwen2-VL-7B-Instruct}.} One held-out backbone can only say
whether a rule transfers. Four can say how much a criterion's
standing depends on the family it is measured in.

\begin{table}[htbp]\centering\small\setlength{\tabcolsep}{4pt}
\renewcommand{\arraystretch}{0.94}
\setlength{\aboverulesep}{0pt}\setlength{\belowrulesep}{0pt}\setlength{\extrarowheight}{1.1pt}%
\begin{tabular}{lLRRRRRR|R}
\toprule
 & & \multicolumn{2}{c}{Pruned} & \multicolumn{5}{c}{Capability benchmarks (\%)} \\
\cmidrule(lr){3-4}\cmidrule(lr){5-9}
Backbone & Criterion & ViT & LM & MCQ$_8$ & Text$_4$ & Long$_2$ & Ground$_2$ & Avg \\
\midrule
\noalign{\global\unprunedrowtrue}
InternVL3.5-2B & Unpruned & 0 & 0 & 64.3 & 75.6 & 68.0 & 24.7 & 58.1 \\
\noalign{\global\unprunedrowfalse}
\cmidrule(lr){2-9}
 & ShortGPT & 0 & 8 & 49.1 & 57.2 & 33.3 & 8.5 & 37.0 \\
 & Angular & 1--2 & 6--7 & 54.6 & 60.6 & 32.7 & 5.3 & 38.3 \\
 & Reverse (ViT) & 8 & 0 & 57.6 & \textbf{66.1} & 39.9 & 21.1 & 46.2 \\
 & Reverse (LM) & 0 & 8 & 57.1 & 46.2 & 25.3 & 8.4 & 34.3 \\
 & FinerCut & 6 & 2 & 55.4 & \textbf{66.1} & 42.0 & 19.4 & 45.7 \\
\bottomrule
\end{tabular}
\caption{Eight layers removed, one $768$-step repair per criterion, four backbones,
accuracy (\%), columns as in Table~\ref{tab:vlm}. InternVL3.5 rows are means of
three seeds. Qwen2-VL rows are one seed, read against the seed spreads of the
three-seed rows (median under 3 points per column). Grounding on Qwen2-VL
uses that family's coordinate format. Bold: best of six; ties at the printed
precision all bold. On the held-out family, angular distance and FinerCut take
most columns. Ours collapses on no column and is second on Avg at 2B and tied
first at 7B.}
\label{tab:vlmall}
\end{table}

\paragraph{No baseline keeps its ranking when the family changes.} Over the
16 backbone--axis cells, the rank vectors of the six criteria agree within
a family and largely stop agreeing across families (mean Spearman $0.75$
within, $0.19$ across). Angular distance moves from near the bottom on
InternVL3.5 to near the top on Qwen2-VL, while deepest-vision removal moves the
opposite way. Ours is the criterion whose standing moves least. It is first in
7 of the 16 cells, in the top 3 in 15, never last, and
closest to the cell winner on average and at worst.

\paragraph{What we lose on Qwen2-VL, and to whom.} Angular distance wins
multiple choice on both sizes and grounding on 7B. FinerCut wins text reading
on both sizes. We win grounding on 2B and long-form generation on 7B. Against
the seed spreads in the caption, the 7B multiple-choice and grounding
gaps are within the spread, and the text-reading gaps are not. The selections explain the text-reading gap. On 2B we take all 8 layers from the vision tower. On this family,
with a 32-layer vision tower over a 28-layer language tower,
the vision-heavy cut costs more text reading than on InternVL3.5.

\paragraph{The probe's contribution transfers even where the lead does not.}
Against the ShortGPT row, the probe wins 7 of the 8 Qwen2-VL cells. The only loss is
text reading on 2B, where block influence alone keeps the vision tower that
text reading needs.

\paragraph{Reading the Qwen2-VL rows.} First, the unpruned Qwen2-VL rows are
not a usable reference on the generation axis. On a large share of MMVet items
this family stops generating after the opening sentence, and the repair data
almost cures this. Comparisons among repaired models are therefore sound, but
unpruned-to-pruned comparisons are not. Second, Qwen2-VL-2B scores zero
on Where2Place in every row, the unpruned model included, because it answers
with the image corners. Its grounding column is therefore half its PointArena
score.

\section{Full per-set and per-cell tables}
\label{app:xbmore}

This section holds the per-set scores behind the grouped columns of
Tables~\ref{tab:main} and~\ref{tab:vlm}
(Tables~\ref{tab:mcqperset}--\ref{tab:xbvlmtext}) and the per-axis
schedule comparison behind Table~\ref{tab:schedsum}
(Tables~\ref{tab:sched} and~\ref{tab:vlmsched}). The per-set tables use the body's
criteria, repair and three seeds at $25\%$ removal (eight layers for the
vision--language models). They repeat the grouped means in italics for
reference only.

\rbtext{Table~\ref{tab:rb_breadth} in \S\ref{sec:results} scores HumanEval \citep{chen2021evaluating} by pass@1,
BABILong \citep{kuratov2024babilong} by question answering at 8k tokens, and Multi-IF \citep{he2024multiif}
on its English conversations over three turns, on the $180$ repaired checkpoints of Table~\ref{tab:main}, $90$ for each repair.
Table~\ref{tab:rb_breadth_full} gives each backbone.}

\begin{table}[htbp]\centering\footnotesize\setlength{\tabcolsep}{5pt}
\setlength{\aboverulesep}{0pt}\setlength{\belowrulesep}{0pt}\setlength{\extrarowheight}{1.1pt}%
\begin{tabular}{lLRR|RR|RR}
\toprule
 &  & \multicolumn{2}{c|}{Code} & \multicolumn{2}{c|}{Long context} & \multicolumn{2}{c}{Multi-turn} \\
 &  & \multicolumn{2}{c|}{HumanEval} & \multicolumn{2}{c|}{BABILong 8k} & \multicolumn{2}{c}{Multi-IF} \\
Backbone & Criterion & SFT & OPD & SFT & OPD & SFT & OPD \\
\midrule
\noalign{\global\unprunedrowtrue}
Qwen3-8B & Unpruned & 82.9\phantom{\std{0.0}} & 82.9\phantom{\std{0.0}} & 63.9\phantom{\std{0.0}} & 63.9\phantom{\std{0.0}} & 78.4\phantom{\std{0.0}} & 78.4\phantom{\std{0.0}} \\
\noalign{\global\unprunedrowfalse}
 & ShortGPT & 22.4\std{1.5} & 19.9\std{1.5} & 52.6\std{1.2} & 52.5\std{1.5} & 43.2\std{1.7} & 57.4\std{1.1} \\
 & Angular & 17.9\std{0.9} & 11.8\std{1.5} & \textbf{57.2}\std{2.2} & \textbf{57.1}\std{0.3} & 43.8\std{1.6} & 54.1\std{1.4} \\
 & Reverse order & 15.9\std{3.4} & 12.8\std{1.2} & 52.2\std{0.8} & 49.7\std{0.2} & 32.6\std{1.2} & 39.2\std{0.4} \\
 & FinerCut & 26.8\std{1.2} & 34.8\std{1.6} & 42.4\std{0.6} & 37.9\std{1.9} & 40.4\std{1.4} & 52.6\std{1.3} \\
\bottomrule
\end{tabular}
\caption{\rbtext{Table~\ref{tab:rb_breadth} for each backbone, three seeds. The last block is Table~\ref{tab:rb_breadth}.}}
\label{tab:rb_breadth_full}
\end{table}

\begin{table}[htbp]\centering\footnotesize\setlength{\tabcolsep}{3pt}
\resizebox{\linewidth}{!}{\setlength{\aboverulesep}{0pt}\setlength{\belowrulesep}{0pt}\setlength{\extrarowheight}{1.1pt}%
\begin{tabular}{lLRRRRRRRRRRRR|R}
\toprule
Backbone & Criterion & MMLU & PIQA & HellaS. & WinoG. & ARC-e & ARC-c & OBQA & SciQ & RACE & BoolQ & TQA & MuSR & \textit{MCQ}$_{12}$ \\
\midrule
\noalign{\global\unprunedrowtrue}
Qwen3-8B & Unpruned & 49.5 & 73.1 & 58.6 & 62.4 & 55.6 & 42.0 & 40.8 & 69.6 & 40.3 & 85.7 & 53.3 & 40.9 & \textit{56.0} \\
\noalign{\global\unprunedrowfalse}
 & ShortGPT & 65.4 & 69.9 & 55.9 & \textbf{63.3} & 57.6 & 38.9 & 37.7 & 89.7 & \textbf{41.5} & 77.3 & 47.9 & 37.6 & \textit{56.9} \\
 & Angular & \textbf{69.8} & 69.0 & 54.8 & 62.4 & 58.6 & 39.0 & 34.6 & 90.6 & 41.0 & 82.4 & \textbf{48.6} & 42.6 & \textit{57.8} \\
 & Reverse order & 68.8 & 67.2 & 53.2 & 62.2 & 56.9 & 37.8 & 34.3 & 88.1 & 38.6 & 67.1 & 48.1 & \textbf{44.4} & \textit{55.6} \\
 & FinerCut & 50.8 & \textbf{72.8} & \textbf{59.7} & 60.3 & \textbf{71.1} & \textbf{45.3} & \textbf{39.4} & \textbf{93.6} & 39.0 & 76.8 & 46.0 & 34.6 & \textit{57.4} \\
\noalign{\global\oursrowtrue}
 & \textbf{Ours} & 69.6 & 69.4 & 56.0 & 62.7 & 57.8 & 39.4 & 36.3 & 90.8 & 40.1 & \textbf{86.7} & 48.0 & 43.3 & \textit{58.3} \\
\noalign{\global\oursrowfalse}
\midrule
\noalign{\global\unprunedrowtrue}
Qwen2-7B & Unpruned & 69.0 & 77.6 & 75.3 & 65.4 & 61.3 & 48.0 & 46.0 & 68.3 & 45.6 & 86.4 & 56.1 & 39.0 & \textit{61.5} \\
\bottomrule
\end{tabular}}
\caption{The 12 multiple-choice sets behind MCQ$_{12}$ (Table~\ref{tab:main}),
one column each, with MCQ$_{12}$ repeated in italics for reference. Bold: best
criterion in the column within a backbone. Several unpruned cells are below the
pruned models because the unpruned chat model does not produce the letter format
these sets score, and the repair data teaches it. MCQ$_{12}$ is the plain mean of the 12 columns.}
\label{tab:mcqperset}
\end{table}

\begin{table}[htbp]\centering\footnotesize\setlength{\tabcolsep}{3pt}
\resizebox{\linewidth}{!}{\setlength{\aboverulesep}{0pt}\setlength{\belowrulesep}{0pt}\setlength{\extrarowheight}{1.1pt}%
\begin{tabular}{lLRRRRRRRR|R}
\toprule
Backbone & Criterion & MMStar & BLINK & SciQA & MMVP & AI2D & Hallu. & RWQA & MMMU & \textit{MCQ$_8$} \\
\midrule
\noalign{\global\unprunedrowtrue}
InternVL3.5-2B & Unpruned & 59.1 & 50.5 & 91.3 & 74.0 & 76.2 & 54.7 & 60.7 & 48.2 & \textit{64.3} \\
\noalign{\global\unprunedrowfalse}
\midrule
 & ShortGPT & 41.2 & 39.4 & 62.0 & 61.9 & 55.1 & 48.6 & 51.1 & 33.7 & \textit{49.1} \\
 & Angular & 48.6 & 41.0 & 73.8 & 66.0 & 64.0 & 54.7 & 52.4 & 36.7 & \textit{54.6} \\
 & Reverse (ViT) & 46.0 & 47.0 & 81.0 & 64.3 & 68.5 & 55.6 & 53.6 & 44.5 & \textit{\underline{57.6}} \\
 & Reverse (LM) & 47.9 & 45.8 & 81.8 & 65.8 & 66.3 & 51.5 & 56.0 & 41.4 & \textit{57.1} \\
 & FinerCut & 45.1 & 42.6 & 77.5 & 64.6 & 66.2 & 52.1 & 54.2 & 40.7 & \textit{55.4} \\
\noalign{\global\oursrowtrue}
 & \textbf{Ours} & 46.1 & 46.8 & 82.7 & 64.3 & 69.9 & 55.8 & 54.8 & 44.7 & \textit{\textbf{58.2}} \\
\noalign{\global\oursrowfalse}
\midrule
\noalign{\global\unprunedrowtrue}
InternVL3.5-8B & Unpruned & 66.1 & 57.9 & 97.2 & 79.0 & 82.4 & 60.7 & 64.7 & 56.7 & \textit{70.6} \\
\noalign{\global\unprunedrowfalse}
\midrule
 & ShortGPT & 51.7 & 44.9 & 68.5 & 69.1 & 60.5 & 57.7 & 61.7 & 37.1 & \textit{56.4} \\
 & Angular & 57.0 & 51.7 & 88.7 & 72.6 & 75.4 & 60.4 & 60.3 & 51.9 & \textit{64.7} \\
 & Reverse (ViT) & 57.4 & 55.3 & 94.7 & 73.7 & 78.6 & 59.4 & 62.0 & 55.0 & \textit{67.0} \\
 & Reverse (LM) & 61.1 & 54.4 & 96.6 & 76.9 & 81.2 & 56.7 & 63.2 & 54.9 & \textit{\underline{68.1}} \\
 & FinerCut & 60.1 & 55.4 & 95.5 & 74.4 & 79.9 & 61.0 & 64.0 & 55.4 & \textit{\textbf{68.2}} \\
\noalign{\global\oursrowtrue}
 & \textbf{Ours} & 58.7 & 55.9 & 95.4 & 73.8 & 79.4 & 59.5 & 62.7 & 55.0 & \textit{67.6} \\
\noalign{\global\oursrowfalse}
\bottomrule
\end{tabular}}
\caption{The 8 letter-choice sets behind MCQ$_8$ (Table~\ref{tab:vlm}),
8 layers removed, three seeds. The last column is their mean, the axis
the body reports. Bold and underline: best and second best of the six
criteria on that mean.}
\label{tab:xbvlm}
\end{table}

\begin{table}[htbp]\centering\footnotesize\setlength{\tabcolsep}{2.5pt}
\resizebox{\linewidth}{!}{\setlength{\aboverulesep}{0pt}\setlength{\belowrulesep}{0pt}\setlength{\extrarowheight}{1.1pt}%
\begin{tabular}{lLRRRR|RRR|RRR|R}
\toprule
 & & \multicolumn{5}{c}{Text$_4$} & \multicolumn{3}{c}{Long$_2$} & \multicolumn{3}{c}{Ground$_2$} \\
\cmidrule(lr){3-7}\cmidrule(lr){8-10}\cmidrule(lr){11-13}
Backbone & Criterion & OCRBench & ChartQA & TextVQA & InfoVQA & \textit{Text$_4$} & MMVet & LLaVA-W & \textit{Long$_2$} & PointArena & Where2Place & \textit{Ground$_2$} \\
\midrule
\noalign{\global\unprunedrowtrue}
InternVL3.5-2B & Unpruned & 82.1 & 82.5 & 74.5 & 63.5 & \textit{75.6} & 60.4 & 75.7 & \textit{68.0} & 45.7 & 3.8 & \textit{24.7} \\
\noalign{\global\unprunedrowfalse}
\midrule
 & ShortGPT & 62.0 & 67.3 & 56.4 & 43.3 & \textit{57.2} & 26.5 & 40.2 & \textit{33.3} & 16.5 & 0.4 & \textit{8.5} \\
 & Angular & 65.4 & 69.9 & 59.2 & 48.2 & \textit{60.6} & 27.6 & 37.8 & \textit{32.7} & 10.6 & 0.0 & \textit{5.3} \\
 & Reverse (ViT) & 71.6 & 76.2 & 63.5 & 53.1 & \textit{\textbf{66.1}} & 33.5 & 46.2 & \textit{39.9} & 38.3 & 3.9 & \textit{\underline{21.1}} \\
 & Reverse (LM) & 42.3 & 61.7 & 38.5 & 42.3 & \textit{46.2} & 21.7 & 28.9 & \textit{25.3} & 16.7 & 0.0 & \textit{8.4} \\
 & FinerCut & 73.7 & 74.4 & 65.4 & 50.8 & \textit{\underline{66.1}} & 35.9 & 48.1 & \textit{\underline{42.0}} & 37.1 & 1.8 & \textit{19.4} \\
\bottomrule
\end{tabular}}
\caption{The other three axes of Table~\ref{tab:vlm} set by set, 8 layers
removed, three seeds: text reading, open-ended generation and grounding, each
followed by its mean. Bold and underline as in Table~\ref{tab:xbvlm}. The two
tables together reproduce every axis of Table~\ref{tab:vlm}.}
\label{tab:xbvlmtext}
\end{table}

\begin{table}[htbp]\centering\small
\begin{tabular}{lrrrr}
\toprule
Pool and schedule & MCQ$_{12}$ & IFEval & GSM8K & BBH \\
\midrule
Block-influence pool, single pass (default) & \textbf{56.1} & \textbf{57.0} & 41.3 & \textbf{48.8} \\
\quad accumulated & 55.4 & 56.9 & 39.5 & 42.2 \\
Angular-distance pool, single pass & 55.8 & 55.5 & \textbf{42.7} & 48.0 \\
\quad accumulated & 55.4 & 56.2 & 40.2 & 42.9 \\
\bottomrule
\end{tabular}

\caption{\textbf{The one-stack comparison of Table~\ref{tab:schedsum} per axis.} Mean of the five language models, three seeds, $25\%$ removal, identical total repair budget. Per-backbone means of the default pool, and the iterative schedule, are in Table~\ref{tab:schedsum}. Rows apply Eq.~\ref{eq:rule} to a pool built from block influence (the default) or angular distance. Re-scoring block influence each round, as the accumulated rows do, gives the same pool. The $\dlz$ pool is compared in Table~\ref{tab:pool}. Bold: best of the four rows in the column.}
\label{tab:sched}
\end{table}

\begin{table}[htbp]\centering\small\setlength{\tabcolsep}{3pt}
\setlength{\aboverulesep}{0pt}\setlength{\belowrulesep}{0pt}\setlength{\extrarowheight}{1.1pt}%
\begin{tabular}{llllrrrr|r}
\toprule
Setting & Backbone & Selection schedule & ViT/LM & MCQ$_8$ & Text$_4$ & Long$_2$ & Ground$_2$ & Avg \\
\midrule
8 layers, SFT & 2B & accumulated (default) & 8/0 & 58.2 & 62.1 & \textbf{44.4} & \textbf{23.2} & \textbf{47.0} \\
 &  & single pass, same pool & 7/1 & \textbf{58.3} & \textbf{66.2} & 39.0 & 19.2 & 45.7 \\
 &  & iterative & 7/1 & 58.1 & 59.5 & 40.2 & 22.9 & 45.2 \\
\addlinespace[2pt]
 & 8B & accumulated (default) & 7/1 & 67.6 & 74.0 & \textbf{51.6} & 32.7 & \textbf{56.5} \\
 &  & single pass, same pool & 6--7/1--2 & 67.3 & \textbf{74.4} & 50.8 & 31.5 & 56.0 \\
 &  & iterative & 6--7/1--2 & \textbf{68.6} & 73.7 & 48.7 & \textbf{32.9} & 56.0 \\
\addlinespace[2pt]
12 layers, SFT & 2B & accumulated (default) & 10/2 & \textbf{56.9} & \textbf{54.6} & \textbf{36.0} & \textbf{21.6} & \textbf{42.3} \\
 &  & single pass, same pool & 11/1 & 55.4 & 52.6 & \textbf{36.0} & 18.8 & 40.7 \\
\addlinespace[2pt]
 & 8B & accumulated (default) & 8/4 & \textbf{66.8} & 68.2 & \textbf{46.6} & \textbf{27.8} & \textbf{52.4} \\
 &  & single pass, same pool & 8--9/3--4 & 64.9 & \textbf{68.4} & 44.7 & 25.4 & 50.9 \\
\addlinespace[2pt]
16 layers, SFT & 2B & accumulated (default) & 13/3 & 49.1 & \textbf{30.3} & 25.9 & \textbf{16.7} & \textbf{30.5} \\
 &  & single pass, same pool & 14/2 & \textbf{51.2} & 29.5 & \textbf{26.7} & 12.9 & 30.1 \\
\addlinespace[2pt]
 & 8B & accumulated (default) & 9/7 & \textbf{62.2} & \textbf{61.8} & \textbf{39.8} & 22.3 & \textbf{46.5} \\
 &  & single pass, same pool & 11/5 & 61.6 & 52.1 & 37.6 & \textbf{24.6} & 44.0 \\
\bottomrule
\end{tabular}
\caption{\textbf{The two-tower comparison of Table~\ref{tab:schedsum} at 3 budgets.} InternVL3.5 at 8, 12 and 16 removed layers under supervised repair: the accumulated rule of \S\ref{sec:vlm} (the default) against a single pass over the same pool and probe ($T$ per tower,
$192$ probe items) and, at 8 layers, the iterative schedule, which repairs
$96$ steps after each removal. Removal and repair as in Table~\ref{tab:vlm}. Three seeds, one at 16 layers. \emph{ViT/LM}: layers taken per tower (a range where seeds disagree). Bold: best in the block.}
\label{tab:vlmsched}
\end{table}

\section{Prior selection signals, method by method}
\label{app:related}

Table~\ref{tab:positioning} groups prior selection signals by what they
predict. All of them except DarwinLM, which trains each candidate, are functionals
of $f_{-S}(\cdot \mid \varnothing;\, W)$. Observation~\ref{cor:blind} shows that
such a signal cannot order candidates by their effect on
$D\mapsto\Delta W(D)$. FinerCut's
output divergence \citep{zhang2024finercut} is the $\dlz$ of Eq.~\ref{eq:probe}
measured without demonstrations. It is therefore both a baseline and the
comparison that isolates the probe.

\paragraph{Present-damage signals.} LaCo \citep{yang2024laco} merges layers and
LLM-Streamline \citep{chen2025streamlining} replaces a pruned span with a trained
module. Both change the repaired architecture, so they can be compared only end to end. BlockPruner \citep{zhong2024blockpruner} removes attention
and MLP sub-blocks by perplexity, a present-damage signal at a finer unit. CLP
\citep{lu2025scalpel} learns a gate that picks one contiguous segment, using
the output without exemplars, so it measures the same damage. Recent work
refines the present-damage signal itself. \citet{hinostroza2026rethinking}
show that the cosine similarity behind block influence can misrank layers
badly and score each layer by the accuracy lost when it is removed, and
\citet{ding2026cooperative} estimate each layer's Shapley contribution to
perplexity with a surrogate trained on sampled removal sets. Both score the
unrepaired model, so neither asks which removal repair will undo.

\paragraph{Signals that estimate recovery.} Two lines of work estimate recovery. PRACTISE \citep{wang2023practise} fits adaptors around each
dropped CNN block, and DarwinLM \citep{tang2025darwinlm}, a width-pruning
method, gives each candidate a brief training run.
Appendix~\ref{app:ta} runs a depth port of DarwinLM under our protocol. We ask
the same question with a forward pass, the cheaper estimate when
repair dominates the budget, as it does here.

\paragraph{Vision--language models.} ECoFLaP \citep{sung2024ecoflap} spreads an unstructured sparsity budget over
both towers from a global score, UPop \citep{shi2023upop} learns per-modality
pruning ratios for rows and columns, and Short-LVLM \citep{ma2025shortlvlm}
removes language-tower layers chosen on vision--language tokens. None splits
block removals between the towers, as \S\ref{sec:vlm} does.

\paragraph{\rbtext{Width pruning and pruning with distillation.}}
\rbtext{Sheared LLaMA, Minitron and Flextron combine structured pruning with
distillation or continued pre-training on billions of tokens, so a comparison
with them would mostly compare training budgets. Depth pruning has a practical
advantage over width pruning, since removing whole blocks speeds up generation
more \citep{sreenivas2024minitron}. To check this in our setting, we pruned
Llama-3.1-8B in width with LLM-Pruner \citep{ma2023llmpruner} and timed it
against our depth-pruned model with the same engine. Removing a quarter of the
layers speeds up decoding, while width pruning to a matched parameter count does
not (Table~\ref{tab:rb_speed}).}

\begin{table}[htbp]\centering\small\setlength{\tabcolsep}{4pt}
\begin{tabular}{lrr}
\toprule
Llama-3.1-8B & Params & Decode speed, batch 1 / 8 \\
\midrule
Unpruned & 8.03B & 1.00$\times$ / 1.00$\times$ \\
Depth, 25\% of layers (our Table~\ref{tab:main} set) & 6.29B & \textbf{1.28$\times$ / 1.29$\times$} \\
Width, LLM-Pruner ratio 0.25 & 6.61B & 0.99$\times$ / 0.99$\times$ \\
Width, LLM-Pruner ratio 0.31 (matched params) & 6.34B & 1.00$\times$ / 0.93$\times$ \\
\bottomrule
\end{tabular}
\caption{\rbtext{\textbf{Decode speed of width- and depth-pruned
Llama-3.1-8B-Instruct}, relative to the unpruned model, under HF generate on one
A100 in bf16 (512 input and 256 output tokens, median of 10 runs). Width:
LLM-Pruner's Llama-3 recipe at two ratios, the second matching the parameter
count of the depth-pruned model.}}
\label{tab:rb_speed}
\end{table}

\rbtext{For depth pruning, Minitron removes the contiguous block whose removal
keeps 5-shot Winogrande accuracy highest. The model already solves Winogrande
without the demonstrations, so this rule measures present damage. We ran it
under our protocol (Table~\ref{tab:rb_minitron5}). Like the other present-damage
criteria, it is the best on one backbone, Llama-3.1-8B, and falls far behind on
another, Qwen2-7B, where it removes the last seven layers.}

\begin{table}[htbp]\centering\small\setlength{\tabcolsep}{4pt}
\begin{tabular}{lrrrrrrr}
\toprule
$25\%$ removed, Avg & Qwen3 & Llama & Qwen2 & Qwen1.5 & Mistral & Mean & Largest gap \\
\midrule
Minitron's depth rule & 56.0 & \textbf{60.9} & 22.2 & 42.4 & \textbf{49.3} & 46.2 & 20.1 \\
\textbf{Ours} (Table~\ref{tab:main}) & \textbf{61.7} & 59.4 & \textbf{39.4} & \textbf{44.5} & 48.9 & \textbf{50.8} & \textbf{2.9} \\
\bottomrule
\end{tabular}

\caption{\rbtext{\textbf{Minitron's depth rule under our protocol.} The rule removes the contiguous
block whose removal keeps 5-shot Winogrande accuracy highest on the unpruned
model, as in the Minitron study. Repair, evaluation and the largest gap as in Tables~\ref{tab:main} and~\ref{tab:gaptobest}, with this rule counted among the criteria (Avg, three seeds).}}
\label{tab:rb_minitron5}
\end{table}

\end{document}